%% file: Mamba-arXiv.tex
\documentclass[preprint,12pt,nonatbib]{elsarticle}
\makeatletter
\def\ps@pprintTitle{\let\@oddhead\@empty\let\@evenhead\@empty
  \def\@oddfoot{\hfil\thepage\hfil}\let\@evenfoot\@oddfoot}
\let\c@author\relax
\makeatother
\usepackage[margin=1in]{geometry}
\usepackage{amsmath,amssymb,mathtools,amsthm}
\usepackage{bm}
\usepackage{enumitem}
\usepackage{hyperref}
\hypersetup{hidelinks}
\usepackage{xcolor}
\usepackage{caption}
\usepackage{microtype}
\usepackage{booktabs}
\usepackage{float}
\usepackage{algorithm}
\usepackage{algpseudocode}
\usepackage{placeins}
\usepackage{graphicx}
\usepackage{wrapfig}
\usepackage{tikz}
\usetikzlibrary{arrows.meta,calc,shapes.geometric}

\usepackage[
  backend=biber,
  style=numeric,
  maxbibnames=999,
  maxcitenames=2
]{biblatex}
\theoremstyle{plain}
\newtheorem{proposition}{Proposition}
\newtheorem{theorem}{Theorem}

\newtheorem{corollary}{Corollary}

\theoremstyle{definition}

\theoremstyle{remark}
\newtheorem{remark}{Remark}

\begin{document}

\begin{frontmatter}

\title{\textbf{Finite-Depth Analysis and Simple Training-Free Tangent-Step Control for Mamba}}

\author[aff1,aff2]{Andrew Cheng}
\author[aff3]{Ali Eslamian}
\author[aff4]{Jie Cheng}
\author[aff5]{Mehdi Zargham}
\author[aff3]{Qiang Cheng\corref{cor1}}

\cortext[cor1]{Corresponding author}
\ead{qiangcheng8@gmail.com}

\affiliation[aff1]{
    organization={Department of Computer Science and Technology, Tsinghua University},
    addressline={30 Shuangqing Road, Haidian District},
    city={Beijing},
    postcode={100084},
    country={China}
}

\affiliation[aff2]{
    organization={Department of Computer Science, The University of Manchester},
    addressline={Kilburn Building, Oxford Road},
    city={Manchester},
    postcode={M13 9PL},
    country={United Kingdom}
}

\affiliation[aff3]{
    organization={Department of Computer Science, University of Kentucky},
    addressline={Davis Marksbury Building, 329 Rose Street},
    city={Lexington},
    state={KY},
    postcode={40506-0633},
    country={United States}
}

\affiliation[aff4]{
    organization={Department of Computer and Information Technology, Miami University},
    addressline={Mosler Hall 301, 1601 University Blvd.},
    city={Hamilton},
    state={OH},
    postcode={45011},
    country={United States}
}

\affiliation[aff5]{
    organization={Department of Computer Science, University of Dayton},
    addressline={300 College Park},
    city={Dayton},
    state={OH},
    postcode={45469-0280},
    country={United States}
}

\begin{abstract}
Selective state-space models such as Mamba process long
sequences efficiently, but how their token representations
evolve across a finite number of layers, and how this evolution
can be controlled at extended context lengths, remain largely
open questions. We investigate token representation
dynamics using a normalized surrogate of Mamba's causal
mixing. Under suitable conditions on the interaction matrix and
step size, we show that each layer preserves or increases a
token's alignment with its current preceding context, and that
limiting the directional part of the update limits this
increase. We also establish finite-depth bounds
on first-token attraction and on causal transport from other
tokens, and characterize multi-hop propagation. This
analysis motivates controlling changes in token directions. Building on this
insight, we introduce \textit{delayed tangent-step control
(D-tan)}, a simple, training-free inference-time method
that limits large normalized tangent updates beyond a
fixed prefix, without modifying the selective scan or
pretrained parameters. In separate confirmatory evaluations
on 200 held-out 32K-token documents per corpus, D-tan
reduces perplexity by 91.04\%--99.59\% across three
Mamba-1 checkpoints on 2025 Federal Register documents
and by 5.30\%--75.52\% across three Mamba-2 checkpoints
on 2026 SEC Form 10-K filings, while preserving the
respective 2,048- and 8,192-token prefixes. A prespecified
comparison with Mamba Modulation reveals architecture-dependent
trade-offs, while an ablation at nearly matched intervention
strength shows a modest advantage for tangent-step capping
over total-step capping on the evaluated checkpoints. These findings
demonstrate the practical potential of geometric
residual-step control for improving long-context language
modeling.
\end{abstract}


\end{frontmatter}

\section{Introduction}
\label{sec:introduction}

Efficient modeling of long sequences remains a central challenge in
machine learning. The computational cost of conventional
self-attention grows quadratically with sequence length. Selective
state-space models (SSMs) such as Mamba combine recurrent state
propagation with input-dependent selection to process sequences
in linear time~\cite{gu2024mamba}. Mamba-2 further improves
computational efficiency through structured state-space
duality~\cite{dao2024transformers}. Applications of SSMs span
computer vision~\cite{nguyen2022s4nd}, audio generation~\cite{goel2022s},
graph learning~\cite{behrouz2024graph}, time-series
modeling~\cite{ahamed2024timemachine,ahamed2025tscmamba},
tabular learning~\cite{ahamed2024mambatab}, and
biomedicine~\cite{shui2025bima}. As these models process longer
sequences, two questions arise. How does the preceding context
shape the direction of a token's representation across a finite
number of layers? Can controlling these directional changes improve
long-context prediction in pretrained Mamba models?

Causal mixing allows earlier tokens to influence later ones.
Repeated mixing can also make token representations increasingly
similar. Related phenomena, including clustering and rank collapse,
have been studied in attention-based
models~\cite{dong2021attention,geshkovski2023emergence,karagodin2024clustering}.
In selective SSMs, the effective interactions can be matrix-valued
and have entries of either sign~\cite{ali2025hidden,nguyen2026first}.
Even when a token becomes more closely aligned with its preceding
context as a whole, its alignment with a particular predecessor,
such as the first token, need not increase.

Vo et al.\ characterized the asymptotic behavior of Mamba dynamics
in the continuous-depth limit~\cite{vo2025demystifying}.
Nguyen et al.\ studied token trajectories in a spherical formulation
and established exponential convergence toward first-token directions
under specified assumptions~\cite{nguyen2026first}.
These asymptotic results leave open how much a single discrete
update can change a token's alignment with its current context.
At finite depth, we also seek to quantify how token position,
state decay, and sequence length affect the paths through which
earlier tokens influence later ones.

A residual update can change both the norm and the direction of a
token representation. In pre-normalized Mamba, the next block reads
the residual stream through RMSNorm, which is invariant to positive
rescaling up to a small stabilizing constant. This makes the
direction of the residual stream particularly relevant. We define
the \emph{normalized tangent-step magnitude} as the norm of the
update component orthogonal to the current representation divided
by the norm of that representation. The actual rotation also
depends on the parallel component. We hypothesize that unusually
large tangent steps relative to those observed in short contexts
can impair long-context prediction. We therefore test whether
limiting these steps improves prediction while leaving smaller
updates and a designated prefix unchanged.

Our central theoretical result, Theorem~\ref{thm:context_alignment},
relates the size of a directional update to context alignment in a
normalized spherical surrogate of Mamba. Each token has its own
\emph{context matrix}, a second-moment matrix of preceding token
directions weighted by selection and state decay. A scalar
\emph{gate} between zero and one scales the projected update.
We vary this gate while holding the input token and its context
matrix fixed. Suppose the interaction matrix is symmetric
positive semidefinite. For an admissible step size, the update
preserves or increases alignment in the geometry induced by the
matrix, whenever this alignment is defined. A smaller gate cannot produce a larger one-step increase, even
when individual interactions have different signs.

For an arbitrary interaction matrix, Theorem~\ref{thm:context_alignment}(ii)
bounds the absolute change in a separate Euclidean score, the
weighted sum of squared cosines with preceding token directions.
The bound depends on the normalized tangent-step magnitude and
the spectral spread of the context matrix. Capping the step thus
limits how much this score can change in either direction.
Both comparisons concern one layer. The context itself evolves
across layers, so the theorem gives no ordering of alignment
scores across entire networks.

We also study when a particular token can dominate the dynamics.
In the spherical surrogate, the first token has no predecessors
and tangent projection removes its self-interaction, so its
direction remains fixed. Under a positivity condition on
sign-adjusted interactions, we derive finite-depth bounds on
attraction toward the first-token direction or its negative.
The bounds allow layer-dependent, nonsymmetric interaction
matrices and account for indirect paths through intermediate tokens.
When the multi-hop assumptions hold along the gated trajectory,
capping the tangent step beyond a protected prefix retains a
first-token attraction bound that may be weaker than its uncapped
counterpart (Theorem~\ref{thm:dtan_surrogate}).

We translate the one-layer geometry into \emph{delayed tangent-step
control} (D-tan), a training-free intervention for pretrained
Mamba models. We calibrate a threshold for each layer on short
contexts. Beyond a protected prefix, D-tan scales down the entire
mixing-branch output only when the normalized tangent step exceeds
that threshold. The selective scan and pretrained parameters remain
unchanged. Proposition~\ref{prop:dtan_real}(iv) extends the geometric
bound of Theorem~\ref{thm:context_alignment}(ii) to the residual
stream if the component of the updated representation along
its original direction stays above a positive fraction of its
original norm. This bound requires no first-token attraction.

We evaluate D-tan in two confirmatory studies, each using
32K-token windows from 200 held-out documents. On 2025 Federal
Register documents, D-tan reduces perplexity by 91.04\%--99.59\%
relative to the unmodified Mamba-1 checkpoints (130M, 370M,
and 1.4B). On 2026 SEC Form 10-K filings, the corresponding
reductions range from 5.30\% to 75.52\% across three Mamba-2
checkpoints (130M, 370M, and 1.3B). The original logits are bitwise unchanged
through positions 2,048 and 8,192, respectively. Immediately
after activation, perplexity increases by up to 1.81\% over
2K--4K on Mamba-1 and decreases over 8K--16K on Mamba-2.
On all three Mamba-1 checkpoints, D-tan clips a larger fraction
of updates in the final 1,024 positions than in the first 1,024
positions after activation (Section~\ref{subsec:exp_dtan_diagnostics}).
This pattern is consistent with our hypothesis, although it does not
establish the mechanism underlying the observed perplexity improvements. Across the eight study--checkpoint configurations in
Table~\ref{tab:dtan_consistency}, a post hoc analysis finds lower
32K perplexity in 1,597 of 1,600 model--document evaluations.

In a prespecified comparison on the same SEC filings, the 32K
configuration of Mamba Modulation (MM)~\cite{lu2025mambamodulation}
increases short-context perplexity on both 370M checkpoints.
At 32K, MM achieves lower perplexity than D-tan on Mamba-2.
D-tan achieves lower perplexity on Mamba-1, where the single
MM calibration run had not stabilized. At nearly matched
intervention strength, D-tan also lowers 32K perplexity by
2.5\%--3.0\% relative to total-step capping. In a separate
study on Mamba-2 370M, neither the 16K nor the 32K comparison
established a gain in associative retrieval accuracy over the
unmodified model. Overall, these results demonstrate that controlling
tangent steps without retraining can substantially improve
long-context language modeling across the evaluated Mamba
architectures and text domains.

The main contributions of this paper are as follows:
\begin{itemize}
\item \textbf{Context alignment and gating.}
For a fixed context and under stated conditions, we show that a
layer preserves or increases a token's alignment with its context,
and that a smaller gate never produces a larger increase. We further
show that the step-size condition for this monotonicity is sharp. For
arbitrary interaction matrices, we bound the change in Euclidean
context alignment.

\item \textbf{Finite-depth attraction.}
We derive an exact recurrence for two tokens and bound
first-token attraction through multi-hop paths as a function of
token position. We also bound spectral concentration. Under
additional uniform conditions including positive state decay,
a depth linear in sequence length suffices for fixed alignment
accuracy.

\item \textbf{Causal transport and delayed capping.}
We bound the cumulative weight of paths originating at
intermediate token positions. We show that delayed capping
bounds rotations beyond the prefix while retaining a positive
gate lower bound under the multi-hop assumptions.

\item \textbf{Residual control and evaluation.}
We establish D-tan's tangent-step cap, conditional rotation
and alignment bounds, and causal-prefix preservation under
the same deterministic causal computations in exact arithmetic.
We evaluate long-context prediction across six checkpoints
and test whether the gains extend to associative retrieval on
Mamba-2 370M.
\end{itemize}

The remainder of the paper reviews related work, develops the
finite-depth theory and the D-tan method, and evaluates their
implications for token dynamics and long-context language modeling.

\section{Related Work}
\label{sec:related_work}

\subsection{Selective State-Space Models and Their Theoretical Foundations}
\label{sec:related_ssm}
Structured state-space models provide an efficient framework for sequence modeling through recurrent state transitions. Mamba introduces input-dependent selective parameters that regulate information retention and propagation while maintaining linear-time sequence processing~\cite{gu2024mamba}. Building on structured state-space duality, Mamba-2 exploits connections to structured
semiseparable matrices to improve the efficiency of selective SSM
computation~\cite{dao2024transformers}. These developments
motivate examining how selective interactions accumulate across
token positions and network depth.

Several studies have investigated the theoretical foundations and internal mechanisms of selective SSMs. Muca Cirone et al.\ used rough path theory to characterize the expressive role of input-controlled state transitions~\cite{mucacirone2024theoretical}. Ali et al.\ showed that Mamba's recurrent computation admits a hidden-attention interpretation, revealing effective interactions
between token positions~\cite{ali2025hidden}. These studies provide insights into the expressive properties and interaction structure of selective SSMs, but do not directly establish finite-depth bounds on token attraction and multi-hop propagation across stacked layers.

\subsection{Token Dynamics, First-Token Attraction, and Representation Collapse}
\label{sec:related_dynamics}

Dynamical-systems analyses provide a complementary perspective on
representation formation in deep sequence models. For Transformers,
Geshkovski et al.\ characterized clustering phenomena in
self-attention dynamics, while Karagodin et al.\ extended this
analysis to causally masked attention
\cite{geshkovski2023emergence,karagodin2024clustering}.
Altafini related self-attention dynamics to a multiagent Oja flow
and showed that consensus and bipartite consensus equilibria
align with eigenvectors of the value matrix~\cite{altafini2026multistability}.
Dong et al.\ further showed that pure attention networks,
without residual connections or multilayer perceptrons,
can exhibit rapid rank collapse with increasing depth
\cite{dong2021attention}. These findings connect repeated
token mixing to clustering and loss of representational
distinction, although the nonnegativity of softmax attention
weights differs from the potentially signed, matrix-valued
interactions of selective SSMs.

For Mamba, Vo et al.\ investigated continuous-depth token dynamics, characterized asymptotic behavior, and proposed architectural refinements motivated by their analysis \cite{vo2025demystifying}. More recently, Nguyen et al.\ used an invariant-box and exit-time framework to characterize possible limiting configurations and establish exponential first-token attraction under specified assumptions \cite{nguyen2026first}. Their analysis also extends to time-dependent parameters and establishes convergence results for generic initializations under additional symmetry, positive-definiteness, and parameter-convergence assumptions. Silvestre et al.\ proved local exponential stability of token-consensus equilibria for a continuous-depth model of selective SSM dynamics \cite{silvestre2026attention}.

In a complementary direction, Arangath Joseph et al.\ extended
the theory of rank collapse from Transformers to SSMs
\cite{arangath2025lambdaskip}. For a finite number of layers,
they derived a lower bound on the deviation of the token
representations from their mean in architectures with scaled
skip connections, together with upper bounds that imply
collapse when skip connections are removed. These bounds
concern the overall spread of the token representations,
rather than attraction toward the first token or its
dependence on token position, which we study here.
Hoang et al.\ found that Mamba and Mamba-2 models lose much of
their token diversity in the late layers, and constructed a
Mamba-2 block whose repeated application drives initially small
token differences toward zero~\cite{hoang2025contextual}. They
do not analyze alignment with the preceding context or
first-token attraction.

The related phenomenon of \emph{attention sinks} has been studied in Transformers. Xiao et al.\ demonstrated that retaining initial tokens supports stable streaming inference, while Gu et al.\ investigated the emergence of attention sinks during language-model training \cite{xiao2024streaming,gu2025sink}.
Barbero et al.\ further argued that first-token attention sinks can help prevent excessive mixing \cite{barbero2025why}. These findings suggest that first-token effects need not be detrimental. However, concentration of attention weights, geometric alignment of token representations, and causal influence are distinct quantities.

\subsection{Long-Context Robustness and Dynamics-Guided Mamba Improvements}
\label{sec:related_improvements}
Beyond analyses of token dynamics, recent work has investigated approaches to mitigating over-smoothing, improving memory-update stability, and addressing long-context retrieval limitations in selective SSMs. Wang et al.\ analyzed recency bias and over-smoothing in SSMs and proposed polarizing channels of the state-transition matrices to mitigate both~\cite{wang2025understanding}. Kim et al.\ identified a low-pass filtering bias in Mamba-2 and proposed high-frequency enhancement to alleviate over-smoothing~\cite{kim2025oversmoothing}. Shin et al.\ introduced HADES, an adaptive filter-bank architecture combining shared low-pass and expert high-pass filters through selective delta modulation~\cite{shin2026hades}. MuonSSM addresses the conditioning of recurrent memory updates using momentum and orthogonalization-based transformations to improve stability and long-horizon information propagation~\cite{nguyen2026muonssm}. Yarden et al.\ further identified a depth-wise mismatch between the emergence of token relevance and the ability of selection gates to exploit that information as a potential cause of retrieval failures in Mamba~\cite{yarden2026retrieval}.

Several methods directly address Mamba's limited generalization beyond its training context. DeciMamba extends the effective receptive field through filtering within the selective SSM layer~\cite{benkish2025decimamba}. MambaExtend calibrates layer-wise discretization scaling factors without full-model fine-tuning~\cite{azizi2025mambaextend}, while LongMamba enlarges the effective receptive field by selectively filtering tokens in global channels~\cite{ye2025longmamba}. Mamba Modulation instead adjusts the spectrum of the state-transition matrices in pretrained models~\cite{lu2025mambamodulation}. From a complementary perspective, Buitrago and Gu relate failures of length generalization in recurrent models to insufficient exposure to attainable recurrent states during training and investigate short post-training interventions~\cite{buitrago2025length}.

\subsection{Summary and Positioning}
\label{sec:related_work_summary}

Our work complements continuous-depth analyses of selective
SSMs~\cite{vo2025demystifying,nguyen2026first,silvestre2026attention}
by studying token dynamics in a normalized, discrete-depth
surrogate of Mamba. We characterize how tangent-step gating
affects a token's alignment with its preceding context within
a single layer. Under separate assumptions, we derive
position-dependent finite-depth bounds on first-token
attraction through direct and multi-hop causal paths.
The one-layer geometric analysis motivates D-tan. Beyond a
protected prefix, D-tan caps normalized tangent steps by
rescaling the entire mixing-branch output, without filtering
tokens, modifying the selective scan, or changing pretrained
parameters.

\section{Methodology}
\label{sec:method}

\subsection{Problem Setup and Notation}
\label{sec:problem_setup}

We study the evolution of token representations across network
depth in a normalized surrogate of Mamba dynamics, focusing on
finite-depth causal mixing and the resulting changes in token
representation geometry, including alignment with the preceding
context and first-token attraction.
Consider a sequence of $L$ tokens, each represented in a
$D$-dimensional embedding space. Let
\[
X^{(k)}
=
[x_1^{(k)},\ldots,x_L^{(k)}]
\in\mathbb{R}^{D\times L}
\]
denote the token-representation matrix at layer $k$,
where $k=0,\ldots,K$, $K$ is the network depth, and $k=0$ denotes the input representations before the first Mamba block.

\paragraph{Selective state-space interactions}
The selective state-space mechanism in Mamba propagates
information along a sequence through input-dependent state
transitions. As shown by Ali et al.~\cite{ali2025hidden},
unrolling the core selective SSM recurrence with zero initial
state reveals an implicit causal attention-like representation,
in which the SSM output at token position $i$ can be expressed as
\begin{equation}
\label{eq:setup_ssm}
y_i^{(k)}
=
\sum_{j=1}^{i}
A_{ij}^{(k)}x_j^{(k)},
\end{equation}
where $A_{ij}^{(k)}\in\mathbb{R}^{D\times D}$ describes the
effective interaction from token $j$ to token $i$ at layer $k$.
The matrices $A_{ij}^{(k)}$ depend on the input $X^{(k)}$; we
omit this dependence from the notation for brevity.
Causality restricts these interactions to positions $j\leq i$.

In the channelwise selective SSM formulation, the effective
interaction matrices are input-dependent and diagonal, with
entries that may vary across channels. For analytical
tractability, we impose a channel-shared specialization, similar
to that studied by Nguyen et al.~\cite{nguyen2026first}, in which
the selective step-size function and state-decay coefficient are
shared across channels. With shared state-input and state-output
feature projections, the resulting effective interaction matrices
take the scalar form $A_{ij}^{(k)}=w_{ij}^{(k)}I_D$.

Let $S_B^{(k)},S_C^{(k)}\in\mathbb{R}^{N\times D}$ denote the
linear maps generating the state-input and state-output features,
where $N$ is the state dimension, and define
\[
S^{(k)}=(S_C^{(k)})^\top S_B^{(k)}
\in\mathbb{R}^{D\times D}.
\]
Following the unrolled causal interaction structure
in~\cite{ali2025hidden,nguyen2026first}, we define, for $j<i$,
\begin{equation}
\label{eq:setup_interaction}
w_{ij}^{(k)}
=
\bigl(x_i^{(k)}\bigr)^\top
S^{(k)}x_j^{(k)}
\,
\Delta_j^{(k)}
\exp\left(
-a_k\sum_{r=j+1}^{i}\Delta_r^{(k)}
\right),
\end{equation}
where $a_k\geq0$ controls state decay and
$\Delta_j^{(k)}>0$ is the selective step size of token $j$
at layer $k$. The corresponding self-interaction is
$w_{ii}^{(k)}
=(x_i^{(k)})^\top S^{(k)}x_i^{(k)}
\Delta_i^{(k)}$; its contribution vanishes under the
tangent projection introduced below.

Following the softplus step-size parameterization of
Nguyen et al.~\cite{nguyen2026first}, we define
\begin{equation}
\label{eq:setup_step_size}
\Delta_j^{(k)}
=
\operatorname{softplus}
\left(
(\alpha^{(k)})^\top x_j^{(k)}
\right),
\end{equation}
where $\alpha^{(k)}\in\mathbb{R}^D$ is a learnable parameter
vector shared across channels at layer $k$. Unlike the
time-dependent extension of Nguyen et al., which assumes
exponential convergence of model parameters toward limiting
values, our discrete-depth analysis allows layer-dependent
$S^{(k)}$, $\alpha^{(k)}$, and $a_k$ subject to the bounds
specified below, without requiring their convergence across
depth. In particular, $S^{(k)}$ need not be symmetric.

The scalar interaction structure is also related to Mamba-2,
whose per-head scalar state transitions yield causal kernels
that factorize into state-decay and bilinear read/write
terms~\cite{dao2024transformers}. This relationship is
structural rather than an exact equivalence: our channel-shared
formulation adopts a more restrictive parameterization, and
the normalized projected residual update introduced below
is an analytical surrogate rather than an exact model of
either Mamba-1 or Mamba-2.

\paragraph{Discrete-depth token dynamics}
Motivated by the continuous-depth interpretation
of residual networks and the spherical formulation
of Mamba token dynamics~\cite{nguyen2026first},
we study a discrete dynamical system on the unit
sphere $\mathbb{S}^{D-1}$.
In the pre-normalized Mamba architecture, each block reads
the residual stream through RMSNorm, so its input depends on
the direction of each token representation rather than its
norm, apart from a small stabilizing constant. Modeling the
representations on the unit sphere therefore retains the
directional information that each block receives and lets us
study how tokens align with their preceding context and with
the first token. The residual-stream norm, which also influences
the effect of later updates, is not modeled in the surrogate.

Let $x_i^{(0)}\in\mathbb{S}^{D-1}$, and let
$x_i^{(k)}\in\mathbb{S}^{D-1}$ denote the
unit-norm surrogate representation of token $i$
at layer $k$.
Define
\[
P_x=I_D-xx^\top,
\qquad
\mathcal{N}(z)=\frac{z}{\|z\|_2},
\]
where $P_x$ projects onto the tangent space
of the sphere at $x\in\mathbb{S}^{D-1}$,
and $\mathcal{N}$ denotes Euclidean
normalization for $z\neq0$.
We consider the normalized projected residual update
\begin{equation}
\label{eq:finite_depth_update}
x_i^{(k+1)}
=
\mathcal{N}\left(
x_i^{(k)}
+
h_k P_{x_i^{(k)}}
\sum_{j=1}^{i-1}
w_{ij}^{(k)}x_j^{(k)}
\right),
\qquad i=1,\ldots,L,
\end{equation}
for $k=0,\ldots,K-1$, where $h_k>0$
is the depth discretization step
and $w_{ij}^{(k)}$ is the effective interaction
coefficient defined in
\eqref{eq:setup_interaction}. The sum is
understood to be zero when $i=1$.
Since the projected increment is orthogonal
to the current unit-norm representation,
the normalization is always well defined.

Under the shared-channel scalar-interaction
assumption, the self-interaction term is
parallel to $x_i^{(k)}$ and therefore
vanishes after tangent projection.
Since the first token has no preceding
tokens, it remains stationary:
\begin{equation}
\label{eq:setup_first_token}
x_1^{(k)}=x_1^{(0)}=:v,
\qquad k=0,\ldots,K.
\end{equation}

The normalized projected-Euler update in
\eqref{eq:finite_depth_update} retains the causal interaction
structure and selective coefficients of the channel-shared
SSM while providing a tractable spherical surrogate for
finite-depth analysis.

\paragraph{Alignment measures and analysis objectives}
We distinguish between two notions of alignment.
\emph{Context alignment} characterizes how closely a token
aligns with its selectively weighted preceding context as
a whole. We introduce the corresponding alignment measures
in Section~\ref{sec:context_alignment}.
\emph{First-token alignment} describes how closely a token
aligns with the fixed first-token direction $v$ or its
negative. An increase in context
alignment need not imply an increase in first-token alignment.
To quantify the latter, define the cosine similarity between
token $i$ and the first token at layer $k$ as
\[
c_i^{(k)}
=
\langle x_i^{(k)},v\rangle.
\]
Since alignment may occur with either $v$
or $-v$, we consider the sign-invariant
alignment error
\begin{equation}
\label{eq:setup_alignment_error}
R_i^{(k)}
=
\frac{1-(c_i^{(k)})^2}
{(c_i^{(k)})^2},
\qquad c_i^{(k)}\neq 0.
\end{equation}
Equivalently, $R_i^{(k)}$ measures the ratio
between the squared components orthogonal
and parallel to the first-token direction.

For $L\geq2$, we define the sequence-level
alignment error
\begin{equation}
\label{eq:setup_sequence_error}
E_k
=
\max_{2\leq i\leq L}
\frac{\|P_vx_i^{(k)}\|_2}
{|\langle x_i^{(k)},v\rangle|},
\end{equation}
whenever the denominators are nonzero.
By construction,
$E_k^2=\max_{2\leq i\leq L}R_i^{(k)}$.
The alignment error $R_i^{(k)}$ vanishes when
token $i$ is parallel or antiparallel to $v$,
while $E_k=0$ indicates that all downstream
tokens lie in the one-dimensional subspace
spanned by $v$.

Our analysis addresses three central questions:
\begin{enumerate}[label=(\roman*)]
\item How does a single layer change a token's alignment
with its preceding context, and how does the magnitude
of the tangent step govern this change?

\item Under what conditions does first-token attraction
develop at finite depth? How do token position, state
decay, sequence length, and multi-hop causal paths
affect the rate of attraction and cumulative causal
transport from other tokens?

\item How can tangent-step capping control directional
updates while retaining a conditional multi-hop
attraction guarantee in the spherical surrogate and
preserving the causal prefix in pretrained Mamba models?
\end{enumerate}

Section~\ref{sec:context_alignment} addresses the first
question, Sections~\ref{sec:finite_attraction}
and~\ref{sec:multihop_propagation} the second, and
Sections~\ref{sec:surrogate_capping} and~\ref{sec:dtan}
the third.

\subsection{Finite-Depth Token Dynamics}
\label{sec:finite_depth}
We begin by characterizing how a single layer changes a
token's alignment with its selectively weighted preceding
context and how tangent-step gating regulates this change.
We then investigate how causal interactions accumulate
across layers, deriving finite-depth bounds on first-token
attraction and causal transport through direct and
multi-hop paths. Finally, we analyze tangent-step capping
in the same surrogate.

\subsubsection{Context Alignment and Tangent-Step Gating}
\label{sec:context_alignment}

To characterize the collective influence of preceding
tokens, we separate the effects of selection and state
decay from the bilinear interaction between token
representations. For $j<i$, the coefficients in
\eqref{eq:setup_interaction} can be written as
$w_{ij}^{(k)}=(x_i^{(k)})^\top S^{(k)}x_j^{(k)}\,\kappa_{ij}^{(k)}$,
where
$\kappa_{ij}^{(k)}=\Delta_j^{(k)}
\exp\bigl(-a_k\sum_{r=j+1}^{i}\Delta_r^{(k)}\bigr)>0$.
Define the
\emph{context matrix} of token $i$ at layer $k$ as
\begin{equation}
\label{eq:context_matrix}
M_i^{(k)}
=\sum_{j<i}\kappa_{ij}^{(k)}\,
x_j^{(k)}\bigl(x_j^{(k)}\bigr)^\top\succeq0,
\end{equation}
the selectively weighted second-moment matrix of its preceding
tokens. The mixing term in \eqref{eq:finite_depth_update} is then
\begin{equation}
\label{eq:context_identity}
f_i^{(k)}:=\sum_{j<i}w_{ij}^{(k)}x_j^{(k)}
=M_i^{(k)}\bigl(S^{(k)}\bigr)^\top x_i^{(k)}.
\end{equation}
Thus, a token is updated through the collective geometry of its weighted context.

For a gate $g\in[0,1]$, let
\begin{equation}
\label{eq:context_gated_step}
x_i^{(k)}(g)=\mathcal N\!\left(x_i^{(k)}
+h_kg\,P_{x_i^{(k)}}f_i^{(k)}\right),
\qquad
b_i^{(k)}(g)=h_kg\,\bigl\|P_{x_i^{(k)}}f_i^{(k)}\bigr\|_2,
\end{equation}
so that $x_i^{(k)}(0)=x_i^{(k)}$ and
$x_i^{(k)}(1)=x_i^{(k+1)}$ in \eqref{eq:finite_depth_update},
and $b_i^{(k)}(g)$ is the normalized tangent step. When $S^{(k)}$
is symmetric positive semidefinite and $u^\top S^{(k)}u>0$, we
measure \emph{context alignment} by
\begin{equation}
\label{eq:context_alignment}
\mathcal A_i^{(k)}(u)
=\frac{u^\top S^{(k)}M_i^{(k)}S^{(k)}u}{u^\top S^{(k)}u}
=\sum_{j<i}\kappa_{ij}^{(k)}
\frac{\bigl((x_j^{(k)})^\top S^{(k)}u\bigr)^2}{u^\top S^{(k)}u}.
\end{equation}
If $S^{(k)}=\sigma I_D$ with $\sigma>0$ and $\|u\|_2=1$, this is
$\sigma\sum_{j<i}\kappa_{ij}^{(k)}\langle u,x_j^{(k)}\rangle^2$,
a scaled, weighted sum of squared cosines with the preceding
tokens. This isotropic case illustrates the score. Under the
factorization $S^{(k)}=(S_C^{(k)})^\top S_B^{(k)}$, we have
$\operatorname{rank}(S^{(k)})\leq N$, so a positive multiple of
$I_D$ requires $N\geq D$. Part~(i) below also covers singular
positive-semidefinite matrices whenever the denominator is positive.

\begin{theorem}[Context alignment and tangent-step gating]
\label{thm:context_alignment}
Fix a layer $k$ and a token $i\geq2$, and hold $M_i^{(k)}$ at its
value at layer $k$.

\noindent\textup{(i) Monotone context alignment.}
Suppose that $S^{(k)}$ is symmetric positive semidefinite,
$(x_i^{(k)})^\top S^{(k)}x_i^{(k)}>0$, and
$h_k\langle x_i^{(k)},f_i^{(k)}\rangle\leq1$. Then, for all
$0\leq g_1\leq g_2\leq1$,
\begin{equation}
\label{eq:context_monotone}
\mathcal A_i^{(k)}\bigl(x_i^{(k)}\bigr)
\leq\mathcal A_i^{(k)}\bigl(x_i^{(k)}(g_1)\bigr)
\leq\mathcal A_i^{(k)}\bigl(x_i^{(k)}(g_2)\bigr)
\leq\mathcal A_i^{(k)}\bigl(x_i^{(k+1)}\bigr).
\end{equation}
The middle inequality is strict if $g_1<g_2$ and
$(S^{(k)})^{1/2}x_i^{(k)}$ has nonzero components in at least two
eigenspaces of $(S^{(k)})^{1/2}M_i^{(k)}(S^{(k)})^{1/2}$.

\noindent\textup{(ii) Bounded change for arbitrary interactions.}
For any real matrix $S^{(k)}$ and any $g\in[0,1]$, the Euclidean
score $\mathcal Q_i^{(k)}(u)=u^\top M_i^{(k)}u$, defined for unit
vectors $u$, satisfies
\begin{equation}
\label{eq:context_bounded_change}
\left|\mathcal Q_i^{(k)}\bigl(x_i^{(k)}(g)\bigr)
-\mathcal Q_i^{(k)}\bigl(x_i^{(k)}\bigr)\right|
\leq
\left[\lambda_{\max}\bigl(M_i^{(k)}\bigr)
-\lambda_{\min}\bigl(M_i^{(k)}\bigr)\right]
\frac{b_i^{(k)}(g)}{\sqrt{1+b_i^{(k)}(g)^2}}.
\end{equation}
\end{theorem}

The proof is given in~\ref{app:proof_context_alignment}. Part~(i)
uses a power-method argument. In the transformed coordinates, the
update gives relatively more weight to components associated with
larger eigenvalues of $(S^{(k)})^{1/2}M_i^{(k)}(S^{(k)})^{1/2}$.
Related Oja-flow descriptions are known for
self-attention~\cite{altafini2026multistability}. Here, each token has its own causal, decay-weighted matrix, and the depth
step is finite. Part~(ii) specializes a classical perturbation bound
for Rayleigh quotients~\cite[Remark~3.10]{zhu2013bounds}.

\begin{remark}[Sharpness of the step-size condition]
\label{rem:step_size_sharp}
The constant $1$ in the step-size condition of
Theorem~\ref{thm:context_alignment}(i) cannot be replaced by a larger
one. Omitting the layer index, consider two tokens with $S=I_2$,
$x_1=e_1$, and $x_2=(e_1+e_2)/\sqrt{2}$. Then
$M_2=\kappa e_1e_1^\top$ for some $\kappa>0$. Writing
$r=h\langle x_2,f_2\rangle=h\kappa/2$, direct calculation gives
\[
\mathcal A_2\bigl(x_2(g)\bigr)
=\frac{\kappa(1+rg)^2}{2(1+r^2g^2)},
\qquad
\frac{d}{dg}\mathcal A_2\bigl(x_2(g)\bigr)
=\frac{\kappa r(1-r^2g^2)}{(1+r^2g^2)^2}.
\]
For every $r>1$, the score increases until $g=1/r$, where the updated
token points exactly along $x_1$, and strictly decreases on $[1/r,1]$
as the update overshoots this direction. The condition is therefore
sharp for monotonicity over the full gate interval $[0,1]$, uniformly
over the admissible interaction matrices and token configurations.
Individual configurations may remain monotone beyond it.
\end{remark}

Theorem~\ref{thm:context_alignment} motivates controlling the
tangent step. At a fixed input and context, part~(i) shows that each
admissible layer preserves or increases a token's alignment score
$\mathcal A_i^{(k)}$ with its own weighted context, and that a smaller
gate cannot yield a larger one-step increase. Part~(ii) concerns a
different score, $\mathcal Q_i^{(k)}$, in the original Euclidean geometry.
It also shows the effect of capping the tangent step for arbitrary
$S^{(k)}$. Let $H_k>0$ be a prescribed threshold for layer $k$. If the
gate is chosen so that the normalized tangent step satisfies
$b_i^{(k)}(g)\leq H_k$, then the magnitude of the one-step change in
$\mathcal Q_i^{(k)}$ is at most
$[\lambda_{\max}(M_i^{(k)})-\lambda_{\min}(M_i^{(k)})]
H_k/\sqrt{1+H_k^2}$. Layerwise thresholds of this kind will be
used in the design of D-tan (Section~\ref{sec:dtan}).

The result is local and has clear limits. First, part~(i) requires
$S^{(k)}$ to be symmetric positive semidefinite. This holds, for
example, when the state-input and state-output maps are tied
($S_B^{(k)}=S_C^{(k)}$), in which case the score in part~(i) is defined
whenever $S_B^{(k)}x_i^{(k)}\ne0$. It is unverified for pretrained
Mamba, where these maps are generally untied. Part~(ii) does not need
this structure. Second, the comparison in \eqref{eq:context_monotone}
is made at one layer. The context matrix changes across layers, and
gating an earlier layer changes the later trajectory, so no ordering
over the whole network follows. Third, closer alignment with the
context as a whole does not imply closer alignment with any specified
predecessor. Even when $S^{(k)}=\sigma I_D$ with $\sigma>0$, an increase
in a weighted sum of squared cosines need not increase the squared
cosine with a given predecessor when there are several. With a single
predecessor in this isotropic case, the score is proportional to
the squared cosine with the first token.

\subsubsection{Finite-Depth First-Token Attraction}
\label{sec:finite_attraction}

We now turn to a different question: under what conditions do
tokens approach the first-token direction across layers?
We begin with the simplest nontrivial setting
involving two tokens, for which the finite-depth
alignment dynamics admit an exact characterization.
Although this restricted case does not capture
the full complexity of multi-token interactions,
it provides an analytically tractable illustration
of how selective interaction strength and network
depth jointly determine the rate of first-token
attraction. We then extend the analysis to general
token sequences, where indirect causal propagation
becomes central.

\begin{proposition}[Exact finite-depth attraction for two tokens]
\label{prop:finite_two}
Consider \eqref{eq:finite_depth_update} with $L=2$
and $S^{(k)}=S$, where
$S\in\mathbb{R}^{D\times D}$ satisfies
$Sv=qv$ for some $q>0$.
Then
\[
w_{21}^{(k)}
=
\kappa_k (x_2^{(k)})^\top S v,
\qquad
\kappa_k
=
\Delta_1^{(k)}
\exp(-a_k\Delta_2^{(k)})>0.
\]

Let
\[
c_k=c_2^{(k)}=\langle x_2^{(k)},v\rangle,
\qquad
R_k=R_2^{(k)}=\frac{1-c_k^2}{c_k^2},
\]
and assume $c_0\neq 0$.
Define the effective two-token interaction
strength $\bar{\beta}_k=h_kq\kappa_k$, and suppose
$0<\bar{\beta}_k\leq1$ for all $k$.

Then the sign of $c_k$ is preserved, and the
alignment error satisfies the exact recurrence
\begin{equation}
\label{eq:two_exact_recursion}
R_{k+1}
=
R_k
\left(
\frac{1-\bar{\beta}_k c_k^2}
{1+\bar{\beta}_k(1-c_k^2)}
\right)^2.
\end{equation}
Furthermore, the alignment error
satisfies the one-step bounds
\begin{equation}
\label{eq:two_sided_one_step}
(1-\bar{\beta}_k)^2R_k
\leq R_{k+1}
\leq
(1+\bar{\beta}_k)^{-2}R_k.
\end{equation}
Consequently, for every finite depth $K\geq1$,
\begin{equation}
\label{eq:two_finite_bound}
\boxed{
R_0\prod_{k=0}^{K-1}(1-\bar{\beta}_k)^2
\leq R_K
\leq
R_0\prod_{k=0}^{K-1}(1+\bar{\beta}_k)^{-2}.
}
\end{equation}
Moreover, writing $s=\operatorname{sign}(c_0)$, we have
\begin{equation}
\label{eq:two_distance_bound}
\|x_2^{(K)}-sv\|_2
\leq
\sqrt{R_0}
\prod_{k=0}^{K-1}(1+\bar{\beta}_k)^{-1}.
\end{equation}
In particular, if $\bar{\beta}_k\geq\bar{\beta}_{\min}>0$ for all $k$, then
\begin{equation}
\label{eq:two_uniform_rate}
\|x_2^{(K)}-sv\|_2
\leq
\sqrt{R_0}(1+\bar{\beta}_{\min})^{-K}.
\end{equation}
\end{proposition}

Proposition~\ref{prop:finite_two} provides an exact recurrence and explicit finite-depth bounds for the alignment dynamics in the two-token setting. In particular, it relates the contraction rate to the effective interaction strength and network depth. Under a uniform positive lower bound on the effective interaction strength, the alignment error exhibits geometric contraction across layers. The proof follows from a decomposition into components parallel and orthogonal to the first-token direction and is provided in~\ref{app:finite_depth_proofs}.

\begin{remark}[Role of the condition $Sv=qv$]
\label{rem:two_token_eigenvector}
The condition $Sv=qv$ simplifies the interaction strength but
is not essential. For layer-dependent and possibly
nonsymmetric $S^{(k)}$, define
\[
\bar{\beta}_k
=
h_k\kappa_k
\frac{(x_2^{(k)})^\top S^{(k)}v}
{\langle x_2^{(k)},v\rangle}.
\]
If $0<\bar{\beta}_k\leq1$ for all $k$, the conclusions of
Proposition~\ref{prop:finite_two} hold with the same proof.
When $S^{(k)}v=qv$, this reduces to
$\bar{\beta}_k=h_kq\kappa_k$. The general-sequence results
below do not assume that $v$ is an eigenvector of $S^{(k)}$.
\end{remark}

While Proposition~\ref{prop:finite_two} illustrates the basic attraction mechanism, extending it to general sequences requires accounting for interactions among multiple preceding tokens. We next establish finite-depth contraction guarantees for such coupled dynamics.

\begin{proposition}[Finite-depth attraction for general token sequences]
\label{prop:finite_sequence}
Consider the discrete-depth dynamics~\eqref{eq:finite_depth_update} with $L\geq 2$,
$D\geq 2$, and coefficients given by~\eqref{eq:setup_interaction}. Suppose that, for all layers $k=0,\ldots,K-1$,
\begin{equation}
\label{eq:sequence_parameter_bounds}
\begin{aligned}
0<\Delta_{\min}
&\leq \Delta_j^{(k)}
\leq \Delta_{\max},\\
0\leq a_k&\leq a_{\max},\\
\|S^{(k)}\|_2&\leq B.
\end{aligned}
\end{equation}
The matrices $S^{(k)}$ need not be symmetric.
For each $i$, assume $\langle x_i^{(0)},v\rangle\neq 0$ and let
\[
s_i
=
\operatorname{sign}
\bigl(\langle x_i^{(0)},v\rangle\bigr),
\qquad s_1=1.
\]
Define the initial projective alignment error
\begin{equation}
\label{eq:sequence_initial_error}
E_0
=
\max_{2\leq i\leq L}
\frac{\|P_v x_i^{(0)}\|_2}
{|\langle x_i^{(0)},v\rangle|}.
\end{equation}
Let
\[
\tilde{x}_i^{(0)}=s_i x_i^{(0)},
\]
and define the conic hull of
the sign-adjusted initial tokens by
\[
\mathcal C_0
:=
\operatorname{cone}
\{\tilde{x}_1^{(0)},\ldots,\tilde{x}_L^{(0)}\}
=
\left\{
\sum_{a=1}^{L}\alpha_a\tilde{x}_a^{(0)}
:\alpha_a\geq0
\right\}.
\]
For each layer $k$, define
\begin{equation}
\label{eq:sequence_positive_interactions}
\mu_{\mathcal C,k}
=
\min_{1\leq a,b\leq L}
(\tilde{x}_a^{(0)})^\top
S^{(k)}\tilde{x}_b^{(0)}.
\end{equation}
Assume that $\mu_{\mathcal C,k}>0$ for $k=0,\ldots,K-1$.
Define
\begin{equation}
\label{eq:sequence_rate_constants}
\begin{aligned}
W&=(L-1)B\Delta_{\max},\\
\omega_{\mathcal C,k}
&=\mu_{\mathcal C,k}\Delta_{\min}
e^{-a_{\max}\Delta_{\max}(L-1)},\\
\gamma_k
&=\frac{h_k\omega_{\mathcal C,k}}
{1+h_kW}.
\end{aligned}
\end{equation}
Suppose $0<h_kW\leq1$ for all $k$. Then $0<\gamma_k<1$, and the signs of the first-token correlations are preserved for every layer:
\[
\operatorname{sign}
\bigl(\langle x_i^{(k)},v\rangle\bigr)
=s_i.
\]
Moreover, defining
\[
E_k
=
\max_{2\leq i\leq L}
\frac{\|P_v x_i^{(k)}\|_2}
{|\langle x_i^{(k)},v\rangle|},
\]
the alignment error satisfies
\begin{equation}
\label{eq:sequence_finite_contraction}
E_K
\leq
E_0
\prod_{k=0}^{K-1}(1-\gamma_k).
\end{equation}
Consequently,
\begin{equation}
\label{eq:sequence_distance_contraction}
\max_{2\leq i\leq L}
\|x_i^{(K)}-s_iv\|_2
\leq
E_0
\prod_{k=0}^{K-1}(1-\gamma_k).
\end{equation}
Furthermore, suppose $h_k=h$ and the initial interaction condition holds
uniformly over the depths under consideration, with $\mu_{\mathcal C,k}
\geq\underline\mu_{\mathcal C}>0$. Define
\[
\underline\gamma
=
\frac{
h\underline\mu_{\mathcal C}
\Delta_{\min}
e^{-a_{\max}\Delta_{\max}(L-1)}
}{
1+hW
}.
\]
Then
\[
E_K\leq E_0(1-\underline\gamma)^K.
\]
Consequently, for
$0<\varepsilon<E_0$, any depth
satisfying
\[
K\geq
\frac{\log(E_0/\varepsilon)}
{-\log(1-\underline\gamma)}
\]
is sufficient for
$E_K\leq\varepsilon$,
provided the stated uniform lower bound
holds throughout the selected depth range.

Furthermore, let
$X^{(K)}
=[x_1^{(K)},\ldots,x_L^{(K)}]
\in\mathbb{R}^{D\times L}$.
Then the singular-value tail satisfies
\begin{equation}
\label{eq:sequence_rank_collapse}
\sum_{r=2}^{\min\{D,L\}}
\sigma_r^2(X^{(K)})
\leq
(L-1)E_0^2
\prod_{k=0}^{K-1}(1-\gamma_k)^2.
\end{equation}
\end{proposition}

\noindent\textit{Proof idea.}
The positive-interaction condition on the initial
cone, together with the step-size restriction
$h_kW\leq1$, ensures that the cone generated
by the sign-adjusted initial representations
is invariant under the normalized projected
dynamics. Positivity extends from the initial
generators to their nonnegative combinations,
including the normalized representations
encountered along the trajectory.
In projective coordinates relative to $v$,
each update admits a nonnegative row-stochastic
representation whose weight on the first token
is bounded below by $\gamma_k>0$.
Since the first token has zero projective error,
this yields the finite-depth contraction bound.
The singular-value tail bound follows from a
rank-one approximation of the token-representation
matrix. The complete proof is given
in~\ref{app:proof_finite_sequence}.

The positive-interaction condition
$\mu_{\mathcal C,k}>0$ is a restrictive sufficient
condition: it requires positivity of the layer-dependent
bilinear interaction form on every pair of sign-adjusted
initial token representations.
Sign adjustment alone does not guarantee this condition.
Its satisfaction depends jointly on the geometry of the
initial token representations and the structure of
$S^{(k)}$, and may become more restrictive as the
sequence length increases.
The condition is sufficient rather than necessary for
first-token attraction, and its prevalence in pretrained
Mamba models is not established.
Proposition~\ref{prop:finite_sequence} therefore characterizes
a certified attraction regime of the surrogate dynamics
rather than a universal property of pretrained Mamba
networks.
The regime may arise at an intermediate layer $k_0$, although
Theorem~\ref{thm:context_alignment} alone does not establish
its emergence. The proposition can then be applied from $k_0$ onward,
with the signs, initial error, and constants computed at layer
$k_0$, provided its hypotheses hold for all remaining layers.
Whether such a regime emerges in pretrained Mamba models remains
an empirical question. \ref{app:round_cone} gives a simple sufficient
condition for positive interactions, and \ref{app:signed_relaxation}
shows that some negative interactions can be allowed.
In contrast, Theorem~\ref{thm:context_alignment} does not require
positive interactions, and the step-size condition assumed in
Proposition~\ref{prop:finite_sequence} implies the one in
Theorem~\ref{thm:context_alignment}(i).

The direct bound in Proposition~\ref{prop:finite_sequence} can be
conservative for long sequences. The denominator in
\eqref{eq:sequence_rate_constants} grows with $L$ for fixed
positive parameters, and a positive decay bound $a_{\max}$ also
introduces an exponentially decreasing factor in the numerator.
This motivates studying indirect paths through intermediate tokens.
Theorem~\ref{thm:context_alignment} motivates limiting large
normalized tangent steps, and the subsequent analysis shows that
such directional control is compatible with a conditional multi-hop
attraction guarantee (Theorem~\ref{thm:dtan_surrogate}), rather than
requiring indiscriminate suppression of causal mixing.
Together, these results motivate D-tan, a training-free
method for improving long-context language modeling in
pretrained Mamba models.
Importantly, the geometric guarantees of D-tan for practical
residual updates (Proposition~\ref{prop:dtan_real}) do not
require the positive-interaction condition.

\subsubsection{Multi-Hop First-Token Attraction}
\label{sec:multihop_propagation}

The preceding finite-depth bound controls every downstream token using
its direct interaction with the first token. In a selective state-space
model, however, first-token information can also propagate through
intermediate positions, for instance along the causal chain
$1\to2\to\cdots\to i$. We next quantify these multi-hop contributions.
The resulting analysis provides a position-dependent bound based on neighboring-token interactions, complementing the direct first-token bound in Proposition~\ref{prop:finite_sequence}. The relative strength of the two bounds depends on the state-decay regime and the admissible depth-step scaling.

\begin{theorem}[Multi-hop first-token attraction and finite-depth propagation]
\label{thm:multihop_attraction}

Consider the discrete spherical dynamics \eqref{eq:finite_depth_update} for
$D\geq2$ and $L\geq2$, with selective coefficients \eqref{eq:setup_interaction}
and stationary first token $x_1^{(k)}=v\in\mathbb S^{D-1}$. Suppose that, for $k=0,\ldots,K-1$ and all token positions $j$,
\begin{equation}
\label{eq:multihop_parameter_bounds}
\begin{gathered}
0<\Delta_{\min}
\leq\Delta_j^{(k)}
\leq\Delta_{\max},\\
0\leq a_{\min}\leq a_k\leq a_{\max},
\qquad
\|S^{(k)}\|_2\leq B.
\end{gathered}
\end{equation}
The matrices $S^{(k)}$ need not be symmetric. Assume that all initial first-token correlations are nonzero. Set $s_1=1$ and, for $i\geq2$,
\[
s_i=
\operatorname{sign}
\langle x_i^{(0)},v\rangle,
\qquad
\tilde{x}_i^{(0)}=s_i x_i^{(0)}.
\]
Let $E_0<\infty$ be the initial projective alignment error defined in \eqref{eq:setup_sequence_error}. Define the initial conic hull
\[
\mathcal C_0=
\operatorname{cone}
\{\tilde{x}_1^{(0)},\ldots,\tilde{x}_L^{(0)}\}.
\]
For every relevant layer, suppose that
\begin{equation}
\label{eq:multihop_cone_condition}
\mu_{\mathcal C,k}
:=
\min_{1\leq a,b\leq L}
(\tilde{x}_a^{(0)})^\top
S^{(k)}\tilde{x}_b^{(0)}
>0.
\end{equation}
The minimum is over all ordered pairs,
including diagonal pairs. Define
\begin{equation}
\label{eq:multihop_constants}
\begin{aligned}
c_*&=(1+E_0^2)^{-1/2},\\
W_L&=
B\Delta_{\max}
\sum_{r=1}^{L-1}
e^{-a_{\min}\Delta_{\min}r},\\
p_k&=
\frac{
h_k\mu_{\mathcal C,k}
\Delta_{\min}
e^{-a_{\max}\Delta_{\max}}
}{
(1+h_kW_L)\sqrt{1+E_0^2}
}.
\end{aligned}
\end{equation}
Assume $0<h_kW_L\leq1$ for all $k$. Under these assumptions,
\[
0<p_k
\leq\frac{h_kW_L}{1+h_kW_L}
\leq\frac12.
\]
Thus the auxiliary Bernoulli variables introduced below are well-defined. Let
\[
Z_K=\sum_{k=0}^{K-1}\chi_k,
\qquad
\chi_k\sim\operatorname{Bernoulli}(p_k),
\]
where the $\chi_k$ are independent. The variable $Z_K$ is auxiliary to
the probabilistic coupling argument; it does not imply stochastic token
transitions in the underlying dynamics.

Then, for every $i=2,\ldots,L$, the initial signs are preserved and
\begin{equation}
\label{eq:multihop_position_bound}
\|x_i^{(K)}-s_iv\|_2
\leq
E_0\,\mathbb P(Z_K\leq i-2).
\end{equation}
In particular,
\begin{equation}
\label{eq:multihop_global_bound}
E_K\leq
E_0\,\mathbb P(Z_K\leq L-2).
\end{equation}
Writing $\Lambda_K=\sum_{k=0}^{K-1}p_k$, if $\Lambda_K\geq2(L-1)$, then
\begin{equation}
\label{eq:multihop_chernoff_bound}
\max_{2\leq i\leq L}
\|x_i^{(K)}-s_iv\|_2
\leq E_0e^{-\Lambda_K/8}.
\end{equation}

For the constant-step case $h_k=h$, suppose additionally that a constant
$\underline\mu_{\mathcal C}>0$ satisfies $\mu_{\mathcal C,k}\geq
\underline\mu_{\mathcal C}$
uniformly over the layers under consideration. Define
\begin{equation}
\label{eq:multihop_constant_p}
\underline p=
\frac{
h\underline\mu_{\mathcal C}
\Delta_{\min}
e^{-a_{\max}\Delta_{\max}}
}{
(1+hW_L)\sqrt{1+E_0^2}
}.
\end{equation}
Then $p_k\geq\underline p>0$. For $0<\varepsilon<E_0$, a sufficient depth for
$\max_{i\geq2} \|x_i^{(K)}-s_iv\|_2 \leq\varepsilon$ is
\begin{equation}
\label{eq:multihop_depth_bound}
K\geq
\max\left\{
\frac{2(L-1)}{\underline p},
\frac{8}{\underline p}
\log\frac{E_0}{\varepsilon}
\right\},
\end{equation}
provided the uniform interaction lower bound holds throughout these $K$ layers. For an individual position $i$, the same guarantee holds with $L-1$ replaced by $i-1$ in the first term.

If $a_{\min}>0$, the parameter bounds and $h$ are independent of $L$, and
\[
hW_\infty\leq1,
\qquad
W_\infty=
\frac{B\Delta_{\max}}
{e^{a_{\min}\Delta_{\min}}-1},
\]
then $W_L\leq W_\infty$. If, in addition, $\underline\mu_{\mathcal C}$ is bounded away from zero and $E_0$ is bounded above uniformly over the sequence lengths under
consideration, then $\underline p$ admits a positive length-independent lower bound. Consequently, the sufficient depth scales as $O(L+\log(E_0/\varepsilon))$.

Finally, with $X^{(K)}= [x_1^{(K)},\ldots,x_L^{(K)}]$, 
\begin{equation}
\label{eq:multihop_rank_bound}
\sum_{r=2}^{\min\{D,L\}}
\sigma_r^2(X^{(K)})
\leq
E_0^2
\sum_{i=2}^{L}
\mathbb P(Z_K\leq i-2)^2.
\end{equation}
\end{theorem}

\noindent\textit{Proof idea.}
The initial positive-interaction condition ensures that the bilinear interactions remain positive between unit-norm representations in the cone generated by the sign-adjusted initial tokens. Under the decay-aware step-size condition, this cone is invariant, and the projective dynamics admit an exact lower-triangular, row-stochastic representation. The product of the resulting trajectory-dependent stochastic matrices captures multi-hop causal paths across layers. Each adjacent-token transition has a weight bounded below by $p_k>0$, permitting a coupling
with independent Bernoulli trials. Reaching the first token requires at most
$i-1$ such successful transitions from position $i$, yielding the position-dependent attraction bound. The spectral rank estimate then follows from the Eckart--Young--Mirsky theorem. The complete proof is given in~\ref{app:proof_multihop_attraction}.

Theorem~\ref{thm:multihop_attraction} identifies an important distinction between
direct and indirect attraction. Although the direct coefficient from position $1$ to position $i$ contains an exponential state-decay factor over distance $i-1$, information may reach position $i$ through multiple short causal hops across layers. Under the stated uniform positivity and decay assumptions, these relays
yield a sufficient depth growing only linearly with sequence length. The adjacent-token transition weights, for which $p_k$ provides a conservative lower bound, offer a theoretical basis for monitoring or regulating local causal mixing in a dynamics-guided Mamba architecture. The bound does not, by itself, establish that changing the mixing strength improves downstream task performance.

\begin{corollary}[Combined direct and multi-hop attraction bounds]
\label{cor:combined_attraction}
Suppose that the assumptions of both Proposition~\ref{prop:finite_sequence} and Theorem~\ref{thm:multihop_attraction} hold. Let $\gamma_k$ be defined by \eqref{eq:sequence_rate_constants}, and let $Z_K$ denote the auxiliary Poisson--binomial variable defined in Theorem~\ref{thm:multihop_attraction}. Then, for every $i=2,\ldots,L$, \begin{equation} \label{eq:combined_position_attraction}
\|x_i^{(K)}-s_iv\|_2
\leq E_0
\min\left\{
\prod_{k=0}^{K-1}(1-\gamma_k),
\mathbb P(Z_K\leq i-2)
\right\}.
\end{equation}
Consequently, the global projective alignment error satisfies
\begin{equation}
\label{eq:combined_global_attraction}
E_K\leq E_0
\min\left\{
\prod_{k=0}^{K-1}(1-\gamma_k),
\mathbb P(Z_K\leq L-2)
\right\}.
\end{equation}
\end{corollary}

\begin{proof}
The first term in the minimum follows
from Proposition~\ref{prop:finite_sequence},
while the second follows from
Theorem~\ref{thm:multihop_attraction}.
Both bounds hold under the stated
common assumptions, so their minimum
is also an upper bound.
\end{proof}

\paragraph{Dependence on state decay and sequence length}

The direct and multi-hop bounds provide
complementary attraction guarantees: neither
is tighter in all settings. Which one is
stronger depends on the state decay, the
sequence length, and the network depth.
For depth steps
that are constant across layers, their
respective guarantees are governed by the
direct contraction factor $\underline\gamma$
and the adjacent-token transition lower
bound $\underline p$.

When state decay vanishes, $a_k=0$, we have
$a_{\min}=a_{\max}=0$ and
\[
W_L=W=(L-1)B\Delta_{\max}.
\]
With $h=\Theta(1/L)$ satisfying $hW\leq1$
and uniform positive interaction bounds,
both $\underline\gamma$ and $\underline p$
are $\Theta(1/L)$, provided $E_0$ and the
remaining parameter bounds are uniform
in $L$. The direct bound then gives a
sufficient depth of
$O(L\log(E_0/\varepsilon))$, whereas the
Chernoff-based multi-hop certificate gives
$O(L^2+L\log(E_0/\varepsilon))$.

When $a_{\min}>0$ and the parameter bounds
are independent of $L$, the decay-aware
envelope $W_L$ is bounded independently
of sequence length. If a fixed depth step
satisfies $hW_\infty\leq1$, and both
$\underline\mu_{\mathcal C}$ and
$(1+E_0^2)^{-1/2}$ remain bounded below
uniformly over sequence lengths and layers,
then $\underline p=\Omega(1)$.
The resulting sufficient multi-hop depth
is $O(L+\log(E_0/\varepsilon))$.

In contrast, the direct bound as stated
uses the more conservative envelope
$W=(L-1)B\Delta_{\max}$ and requires
$hW\leq1$, which does not permit a fixed
positive $h$ as $L$ grows without bound.
Although a decay-aware envelope could
also relax this restriction for direct
attraction, the guaranteed direct
interaction strength still decreases
exponentially with causal distance.
The favorable length scaling of the
multi-hop certificate therefore reflects
the contribution of short-range causal
relays under positive state decay and
uniform interaction positivity. It is
not a universal consequence of the
generalized initial-configuration
condition alone.

\paragraph{Causal transport from other tokens}
First-token attraction and causal information
propagation are related but distinct phenomena.
The multi-hop analysis in
Theorem~\ref{thm:multihop_attraction}
characterizes the accumulation of first-token
influence, whereas useful causal processing may
also require interactions among non-first tokens.

Under the initial positive-interaction condition and step-size assumptions of Theorem~\ref{thm:multihop_attraction}, consider the lower-triangular row-stochastic matrices $T^{(k)}$
constructed in \ref{app:proof_multihop_attraction} and their depth-wise product
\[
\Pi^{(K)}
=
T^{(K-1)}\cdots T^{(0)}.
\]
For $L\geq3$, we define a finite-depth measure of causal transport from other tokens as
\begin{equation}
\label{eq:nonanchor_transport}
\mathcal T_K^{\mathrm{oth}}
=
\frac{1}{L-2}
\sum_{i=3}^{L}
\sum_{j=2}^{i-1}
\Pi_{ij}^{(K)}.
\end{equation}
This quantity measures the aggregate coefficient mass associated with causal paths originating from preceding non-first tokens. It excludes the first-token
contribution and self-retention. It therefore isolates transport originating at intermediate positions.

The matrices $T^{(k)}$ and $\Pi^{(K)}$
are state-dependent and arise from the
projective representation of the normalized
spherical dynamics. Consequently,
$\mathcal T_K^{\mathrm{oth}}$
is a surrogate causal-transport measure,
rather than a Jacobian-based measure of
information sensitivity in a complete
Mamba architecture.

\begin{proposition}[Finite-depth upper bounds on causal transport from other tokens]
\label{prop:nonanchor_decay}
Suppose $L\geq3$ and the assumptions of
Theorem~\ref{thm:multihop_attraction} hold.
Let $\Pi^{(K)}$ be the lower-triangular
row-stochastic matrix defined above, and
let $\mathcal T_K^{\mathrm{oth}}$ be defined by
\eqref{eq:nonanchor_transport}. Then
\begin{equation}
\label{eq:nonanchor_multihop_upper}
\mathcal T_K^{\mathrm{oth}}
\leq
\frac{1}{L-2}
\sum_{i=3}^{L}
\mathbb P(Z_K\leq i-2).
\end{equation}

If, in addition, the assumptions of
Proposition~\ref{prop:finite_sequence} hold,
then
\begin{equation}
\label{eq:nonanchor_combined_upper}
\mathcal T_K^{\mathrm{oth}}
\leq
\frac{1}{L-2}
\sum_{i=3}^{L}
\min\left\{
\prod_{k=0}^{K-1}(1-\gamma_k),
\mathbb P(Z_K\leq i-2)
\right\}.
\end{equation}
\end{proposition}

The proof is provided in~\ref{app:proof_nonanchor_decay}.
The proposition shows that positive
single-layer causal transport does not
necessarily imply persistent influence
of other tokens across depth. Under the
attraction assumptions, the cumulative
coefficient mass on other tokens is bounded
by the probability that the auxiliary
backward causal process has not reached
the first token. This bound
decreases as sufficient first-token
absorption accumulates, although the
transport measure itself
need not decrease monotonically
at every layer.

Thus, local causal interactions can remain positive while the
cumulative contribution of the other initial tokens becomes
increasingly limited. The bound concerns surrogate coefficient mass;
it does not, by itself, establish the preservation or loss of useful
causal information transport.

\subsubsection{Tangent-Step Capping in the Spherical Surrogate}
\label{sec:surrogate_capping}
In the surrogate \eqref{eq:finite_depth_update}, each layer
changes the direction of token $i$ only through the tangent
component $h_kP_{x_i^{(k)}}f_i^{(k)}$ of its residual update,
where $f_i^{(k)}=\sum_{j<i}w_{ij}^{(k)}x_j^{(k)}$;
normalization then retains only the direction.
Under the selective-parameter bounds of
Theorem~\ref{thm:multihop_attraction}, the coefficient
envelope gives
$\|P_{x_i^{(k)}}f_i^{(k)}\|_2\leq W_L$,
so the tangent-step magnitude is at most $h_kW_L$.
This envelope can grow with sequence length when state
decay is weak or absent, but remains bounded independently
of $L$ when $a_{\min}>0$ and the other parameter bounds
are fixed. We now examine the effect of capping the
tangent step directly, token by token, beyond a fixed
position $L_0$. This is the surrogate counterpart of
the practical controller introduced in
Section~\ref{sec:dtan}.

\begin{theorem}[Delayed tangent-step capping in the spherical surrogate]
\label{thm:dtan_surrogate}
Assume the selective-parameter bounds, initial positive-interaction
condition, and initial nonzero first-token correlations of
Theorem~\ref{thm:multihop_attraction}, including
$0<h_kW_L\leq1$ for $k=0,\ldots,K-1$, where $W_L$ is defined in
\eqref{eq:multihop_constants}. Consider the \emph{gated} spherical
update, in place of \eqref{eq:finite_depth_update},
\begin{equation}
\label{eq:dtan_surrogate_update}
x_i^{(k+1)}
=\mathcal N\!\left(x_i^{(k)}+
 h_kg_i^{(k)}P_{x_i^{(k)}}f_i^{(k)}\right),\qquad
f_i^{(k)}=\sum_{j<i}w_{ij}^{(k)}x_j^{(k)},
\end{equation}
with $x_1^{(k)}=v$ and with the coefficients $w_{ij}^{(k)}$ computed
from the gated trajectory by \eqref{eq:setup_interaction}.
All selective-parameter bounds are required to hold along that
gated trajectory. For the softplus rule \eqref{eq:setup_step_size},
the required bounds on $\Delta_j^{(k)}$ hold automatically along the
gated trajectory: since every token representation is a unit vector,
$|(\alpha^{(k)})^\top x_j^{(k)}|\leq\|\alpha^{(k)}\|_2$, so the bounds
hold with any
\[
\Delta_{\min}\leq\min_{0\leq k\leq K-1}
\operatorname{softplus}\bigl(-\|\alpha^{(k)}\|_2\bigr),
\qquad
\Delta_{\max}\geq\max_{0\leq k\leq K-1}
\operatorname{softplus}\bigl(\|\alpha^{(k)}\|_2\bigr).
\]
Fix $L_0\in\{1,\ldots,L\}$ and layerwise thresholds $H_k>0$.
Set $g_1^{(k)}=1$. For $i\geq2$, define the ungated tangent-step
magnitude, which equals $b_i^{(k)}(1)$ in \eqref{eq:context_gated_step},
and its gate by
\begin{equation}
\label{eq:dtan_surrogate_bgate}
b_i^{(k)}=h_k\|P_{x_i^{(k)}}f_i^{(k)}\|_2,
\qquad
g_i^{(k)}=
\begin{cases}
1,&i\leq L_0,\\
\min\{1,H_k/b_i^{(k)}\},&i>L_0,\ b_i^{(k)}>0,\\
1,&i>L_0,\ b_i^{(k)}=0.
\end{cases}
\end{equation}
Define
\begin{equation}
\label{eq:dtan_surrogate_lambda}
\lambda_k=\min\!\left\{1,\frac{H_k}{h_kW_L}\right\}>0.
\end{equation}
Here $W_L>0$, because $\mu_{\mathcal C,k}>0$ and
$\mu_{\mathcal C,k}\leq\|S^{(k)}\|_2\leq B$ force $B>0$.
Then the following properties hold.

\noindent\textup{(i) Positive gate floor and bounded active rotation.}
For every $i\geq2$,
$\lambda_k\leq g_i^{(k)}\leq1$.
For $i>L_0$, the angle between $x_i^{(k)}$ and $x_i^{(k+1)}$
satisfies
\begin{equation}
\label{eq:dtan_surrogate_angle}
\theta_i^{(k)}
=\arctan\bigl(g_i^{(k)}b_i^{(k)}\bigr)
\leq\arctan H_k.
\end{equation}
For $i\leq L_0$, the update is uncapped and obeys only
$\theta_i^{(k)}\leq\arctan(h_kW_L)$.

\noindent\textup{(ii) Conditional preservation of multi-hop propagation.}
The sign-adjusted invariant cone and the initial signs of the
first-token correlations are preserved. Let
\begin{equation}
\label{eq:dtan_surrogate_p}
p_k^{\mathrm{tan}}=
\frac{h_k\lambda_k\mu_{\mathcal C,k}\Delta_{\min}
 e^{-a_{\max}\Delta_{\max}}}
{(1+h_k\lambda_kW_L)\sqrt{1+E_0^2}}>0.
\end{equation}
If $p_k$ is the ungated Bernoulli lower bound in
Theorem~\ref{thm:multihop_attraction}, computed with the same
parameter envelopes, then
\begin{equation}
\label{eq:dtan_surrogate_p_comparison}
0<\lambda_k p_k\le p_k^{\mathrm{tan}}\le p_k\le\tfrac12.
\end{equation}
Let $Z_K^{\mathrm{tan}}=\sum_{k=0}^{K-1}\chi_k$, where
$\chi_k\sim\operatorname{Bernoulli}(p_k^{\mathrm{tan}})$ are
independent auxiliary variables. Then
\begin{equation}
\label{eq:dtan_surrogate_multihop}
\|x_i^{(K)}-s_iv\|_2
\leq E_0\,\mathbb P(Z_K^{\mathrm{tan}}\leq i-2)
\quad(2\leq i\leq L),\qquad
E_K\leq E_0\,\mathbb P(Z_K^{\mathrm{tan}}\leq L-2).
\end{equation}
If $H_k\geq h_kW_L$ for every layer, the cap does not bind,
$g_i^{(k)}=1$ everywhere, and the original Theorem~\ref{thm:multihop_attraction}
is recovered.
\end{theorem}

The proof is given in~\ref{app:proof_dtan_surrogate}.

Theorem~\ref{thm:dtan_surrogate} shows that delayed
tangent-step capping is compatible with the finite-depth
structure established above. At active positions, the cap
bounds each token's per-layer rotation by $\arctan H_k$,
whereas the uncapped dynamics guarantee the bound
$\arctan(h_kW_L)$. Because $b_i^{(k)}\leq h_kW_L$, the
gate never falls below $\lambda_k$, so the invariant cone,
sign preservation, and multi-hop certificate all persist.
The certified adjacent-token transition lower bound remains
positive and is at least $\lambda_k$ times its uncapped
counterpart. This comparison does not establish a
corresponding change in the actual attraction rate:
the certificate may weaken even when the cap does not
slow attraction along a particular trajectory.
When state decay is weak, $W_L$ can grow with sequence
length, potentially reducing $\lambda_k$ and weakening
the certificate, depending on how $h_k$ and $H_k$ scale
with $L$. The theorem concerns the surrogate only.
It does not show that capping reduces first-token
attraction in pretrained models or improves predictive
performance.

\paragraph{Scope and conservativeness of the guarantees}
The preceding results provide sufficient
finite-depth guarantees for the normalized
projected-Euler surrogate, rather than
uniform predictions of token dynamics in
complete Mamba networks.

The attraction bounds in Proposition~\ref{prop:finite_sequence}
and Theorems~\ref{thm:multihop_attraction} and~\ref{thm:dtan_surrogate}
use positive interactions on the cone generated by the sign-adjusted
initial tokens, together with admissible step sizes.
Proposition~\ref{prop:signed_relaxation} gives a separate
condition along the trajectory that permits some negative interactions.
Cone positivity can hold for configurations with diverse initial token orientations, although it may remain restrictive for long sequences or strongly sign-indefinite interaction operators. In particular, the interaction constant \(\mu_{\mathcal C,k}\) is defined as the minimum over all \(L^2\) ordered pairs of initial tokens. For a fixed interaction matrix and nested initial sequences, this minimum cannot increase as additional tokens are included, making uniform positivity potentially more difficult to maintain for longer sequences. The convergence rates also deteriorate when the minimum positive interaction becomes small. The results therefore characterize a certified attraction regime under the initial positive-interaction condition, but do not establish convergence from arbitrary initial token configurations.

The multi-hop certificate is also conservative. Under the
assumptions of Theorem~\ref{thm:multihop_attraction}, the
guaranteed transition probabilities satisfy
\[
p_k
\leq
\frac{h_kW_L}{1+h_kW_L}
\leq\frac12.
\]
Consequently, the sufficient condition
$\sum_k p_k\geq2(L-1)$ used in the Chernoff
estimate can hold only if $K\geq4(L-1)$.
This is a restriction of the certificate, not a
necessary depth for actual attraction.
Furthermore, the position-dependent bound provides
no contraction improvement for $K<i-1$, since
the auxiliary Bernoulli count satisfies
$Z_K\leq K<i-1$. This does not exclude faster
attraction through longer-range causal transitions,
which are not captured by the adjacent-step
coupling certificate.

Theorem~\ref{thm:dtan_surrogate} inherits these assumptions
and their conservativeness. These restrictions reflect uniform
interaction bounds, initial-cone positive-interaction assumptions,
and worst-case matrix-norm estimates. We examine the numerical
conservativeness of the finite-depth attraction and multi-hop
bounds in Section~\ref{subsec:exp_surrogate}.

\subsection{Training-Free Delayed Tangent-Step Control}
\label{sec:dtan}

In the normalized spherical surrogate, the tangent component
of the residual update determines the change in token direction.
Under its assumptions, Theorem~\ref{thm:context_alignment}(i) shows that
a smaller tangent step limits the one-step increase in context
alignment. Theorem~\ref{thm:dtan_surrogate} shows that capping this
component beyond a fixed position bounds per-layer rotations
while maintaining a positive gate floor and a conditional
multi-hop attraction certificate. Motivated by this geometric
perspective, we introduce \emph{delayed tangent-step control}
(D-tan), a training-free, inference-time controller for
pretrained Mamba models. D-tan computes the normalized
tangent-step magnitude of the ungated candidate residual
update and, when it exceeds a layer-wise threshold calibrated
on short-context data, rescales the complete Mamba
mixing-branch output. The controller operates only at
positions beyond a fixed activation threshold $L_0$,
without modifying the pretrained parameters or the internal
selective scan, and leaves computations at positions
$i\leq L_0$ unchanged in exact arithmetic.
The surrogate analysis motivates, but does not certify,
this intervention in pretrained Mamba models: the results
below characterize the geometry of individual residual
updates and exact causal-prefix preservation, while
D-tan's effect on predictive performance is evaluated
empirically in Section~\ref{sec:experiments}.

\begin{figure}[!htb]
\centering
\resizebox{\linewidth}{!}{\input{D_tan_overview_figure}}
\caption{\textbf{Overview of delayed tangent-step control
(D-tan).}
Compared with a standard Mamba layer (left), D-tan adds a
training-free controller that rescales the output of the
complete Mamba mixing branch before residual addition;
the internal selective scan and pretrained parameters
are unchanged. At each layer $k$ and position $i$, the
controller computes the normalized tangent-step magnitude
$b_i^{(k)}$ of the ungated candidate update on the
current residual stream and caps it at a layer-wise
threshold $H_k$. The thresholds are calibrated once per
checkpoint as quantiles of $b^{(k)}$ on short calibration
windows of length at most $L_0$. Since $g_i^{(k)}\leq1$,
D-tan never amplifies the mixing-branch output.
Positions $i\leq L_0$ are not gated, so the residual
stream and logits at these positions coincide with
those of the pretrained model in exact arithmetic,
under the same causal computations.
Bottom: Theorems~\ref{thm:context_alignment},
\ref{thm:multihop_attraction}, and~\ref{thm:dtan_surrogate}
characterize the normalized spherical surrogate and motivate
the controller. Proposition~\ref{prop:dtan_real}
establishes the geometric properties and exact
causal-prefix preservation of practical D-tan.}
\label{fig:dtan_architecture}
\end{figure}
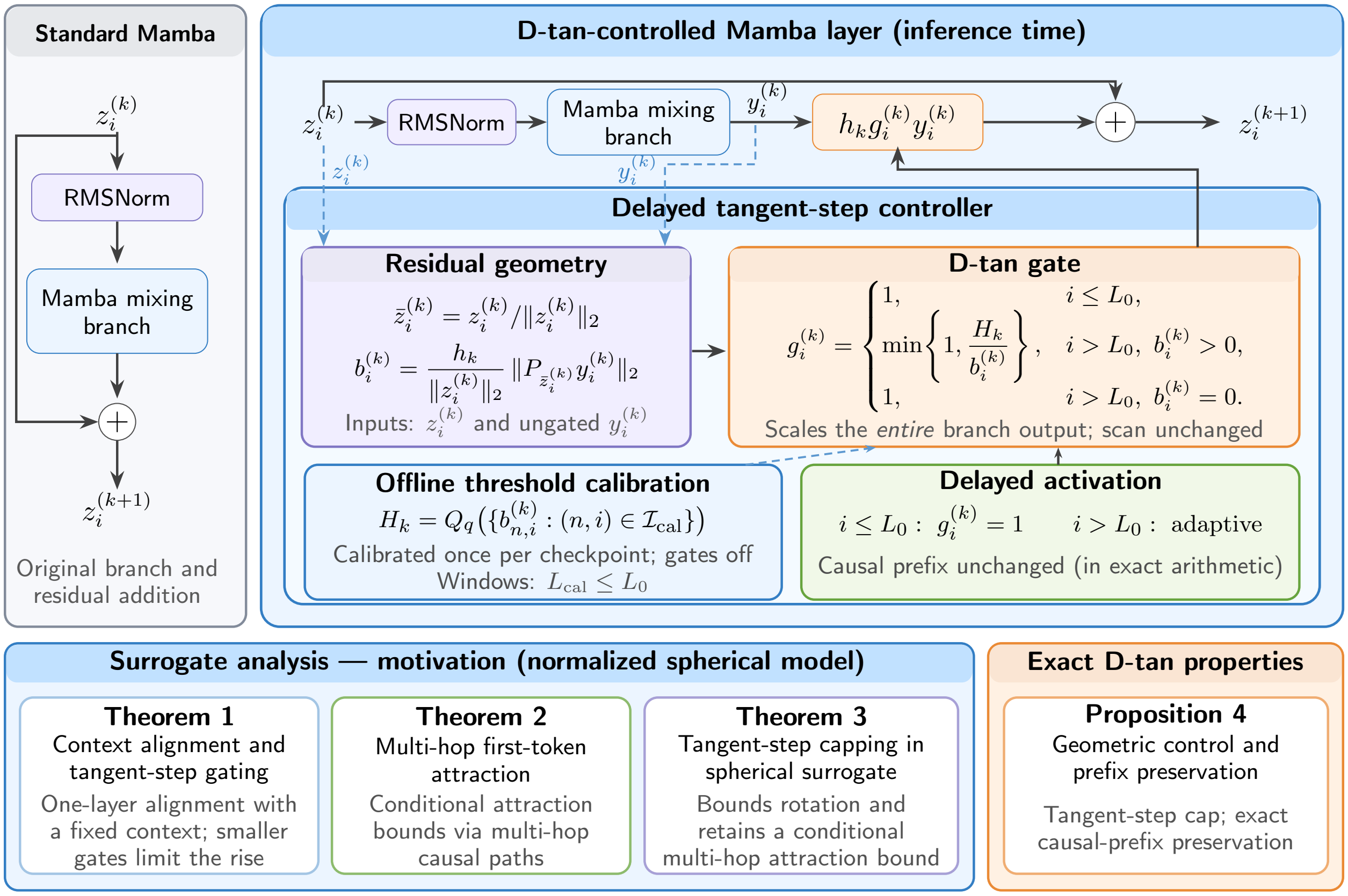

Figure~\ref{fig:dtan_architecture} illustrates the proposed
architecture and highlights the new controller components.

\subsubsection{Residual-Stream Formulation}
\label{sec:dtan_residual}

Let $Z^{(k)}=[z_1^{(k)},\ldots,z_L^{(k)}]$ denote the unnormalized
residual stream at layer $k$, distinct from the unit-sphere
representations $X^{(k)}$ used in the theoretical analysis. Let
$\operatorname{Mamba}_k$ denote the causal mixing branch of the $k$-th
Mamba block, including its internal projections, causal convolution,
selective scan, and output projection, but excluding the outer
normalization and residual addition. The controlled residual update is
\begin{equation}
\label{eq:dtan_real_update}
z_i^{(k+1)}=z_i^{(k)}+h_kg_i^{(k)}y_i^{(k)},\qquad
Y^{(k)}=[y_1^{(k)},\ldots,y_L^{(k)}]
=\operatorname{Mamba}_k
\bigl(\operatorname{RMSNorm}_k(Z^{(k)})\bigr),
\end{equation}
where $h_k>0$ is the residual scale ($h_k=1$ in standard Mamba blocks)
and $g_i^{(k)}\in(0,1]$ is the D-tan gate defined in
Section~\ref{sec:dtan_calibration}. With the original residual scale and $g_i^{(k)}=1$ everywhere, the update recovers the pretrained model. Unlike the selective SSM output in \eqref{eq:setup_ssm}, $Y^{(k)}$ is the output of the complete mixing
branch. The gate is applied to this output before its addition to the
residual stream, without altering the internal recurrence; any
additional feed-forward sublayer, if present, is left unchanged. Unlike
the spherical surrogate, the residual stream is not normalized between
layers, the first token is not stationary, and the mixing branch
includes channel-dependent selectivity, convolution, and gating.

For $z_i^{(k)}\neq0$, define the normalized residual direction
and the parallel and tangent components of the ungated
candidate update on the current controlled trajectory,
measured relative to the current residual norm:
\begin{equation}
\label{eq:dtan_real_ab}
\bar z_i^{(k)}=\frac{z_i^{(k)}}{\|z_i^{(k)}\|_2},\quad
\varrho_i^{(k)}=\frac{h_k\langle \bar z_i^{(k)},y_i^{(k)}\rangle}
{\|z_i^{(k)}\|_2},\quad
b_i^{(k)}=\frac{h_k\|P_{\bar z_i^{(k)}}y_i^{(k)}\|_2}
{\|z_i^{(k)}\|_2}.
\end{equation}
The gated update then decomposes orthogonally as
\begin{equation}
\label{eq:dtan_decomposition}
\frac{z_i^{(k+1)}}{\|z_i^{(k)}\|_2}
=\bigl(1+g_i^{(k)}\varrho_i^{(k)}\bigr)\bar z_i^{(k)}
+\frac{h_kg_i^{(k)}}{\|z_i^{(k)}\|_2}
P_{\bar z_i^{(k)}}y_i^{(k)},
\end{equation}
whose second term has norm $g_i^{(k)}b_i^{(k)}$. 
The tangent component is orthogonal to the current residual
direction, while the parallel component affects the updated
residual norm. Together, these components determine the
resulting rotation angle. A sufficiently negative parallel
component may produce a large rotation or even a reversal
of direction.
\begin{remark}[Why the normalized tangent component]
\label{rem:dtan_prenorm}
In the pre-normalized Mamba architecture, each block reads
the residual stream through tokenwise normalization, and the
output head receives the final normalized representation.
Specifically,
$\operatorname{RMSNorm}_k(z)
=\boldsymbol{\xi}_k\odot z/
(\|z\|_2^2/D+\epsilon)^{1/2}$,
where $\boldsymbol{\xi}_k\in\mathbb R^D$ is a learned
scale vector. Apart from the small stabilizer $\epsilon$,
this normalization is invariant to positive rescaling
of $z$. Consequently, changes in residual-stream direction
are particularly relevant to the input of the next block.
By \eqref{eq:dtan_decomposition}, the resulting rotation
angle is determined by the normalized parallel and tangent
components $(\varrho_i^{(k)},b_i^{(k)})$ together with
the gate $g_i^{(k)}$, while the direction of rotation
also depends on the tangent vector itself.
The quantity $b_i^{(k)}$ is therefore a natural measure
of the direction-changing contribution of an update;
unlike the raw norm $\|y_i^{(k)}\|_2$, it is unchanged
when $z_i^{(k)}$ and $y_i^{(k)}$ are rescaled jointly
by the same positive factor. The norm
$\|z_i^{(k+1)}\|_2$ affects how strongly subsequent
updates can redirect the residual stream, which is
why $b_i^{(k)}$ is evaluated afresh at every layer
from the current residual stream. The quantity
$b_i^{(k)}$ is the practical counterpart of the
surrogate tangent step in
\eqref{eq:dtan_surrogate_bgate}.
\end{remark}

\subsubsection{Calibration and Delayed Activation}
\label{sec:dtan_calibration}

Given an activation threshold $L_0\geq1$ and layer-wise
thresholds $H_k>0$, the D-tan gate is
\begin{equation}
\label{eq:dtan_real_gate}
g_i^{(k)}=
\begin{cases}
1,&i\leq L_0,\\
\min\{1,H_k/b_i^{(k)}\},&i>L_0,\ b_i^{(k)}>0,\\
1,&i>L_0,\ b_i^{(k)}=0.
\end{cases}
\end{equation}
Because $g_i^{(k)}\in(0,1]$, D-tan never amplifies
the candidate mixing-branch output. When the cap binds,
it rescales the entire branch output so that the
normalized tangent step equals $H_k$; the parallel
component is rescaled by the same factor.
D-tan is therefore a magnitude rescaling triggered
by the tangent component, not a projection that
removes the parallel part.

\paragraph{Layer-wise thresholds}
The thresholds are calibrated once per checkpoint,
without gradients, using the pretrained model and
a separate calibration dataset.
Let $\mathcal D_{\rm cal}$ be a set of $N_{\rm cal}$
calibration windows of length $L_{\rm cal}\leq L_0$
drawn from a generic text corpus disjoint from the
evaluation data, and let $\mathcal I_{\rm cal}$
denote the set of calibration positions $(n,i)$,
where $n$ indexes windows. With all gates equal
to one, we compute $b_{n,i}^{(k)}$ from
\eqref{eq:dtan_real_ab} for every layer and
every calibration position, and set
\begin{equation}
\label{eq:dtan_threshold}
H_k=Q_q\Bigl(
\bigl\{b_{n,i}^{(k)}:
(n,i)\in\mathcal I_{\rm cal}\bigr\}
\Bigr),
\end{equation}
where $Q_q$ denotes the empirical $q$-quantile.
Thus, $H_k$ is a threshold for normalized
tangent-step magnitudes observed at layer $k$
in short calibration contexts, with approximately
a fraction $1-q$ of the calibration observations
exceeding this threshold. The thresholds are fixed
after calibration and do not depend on the
evaluation sequence. In our experiments,
$q=0.95$, and $\mathcal D_{\rm cal}$ consists of
$N_{\rm cal}=64$ windows of $L_{\rm cal}=2048$
tokens from WikiText-103
(Section~\ref{sec:experiments}).

\paragraph{Delayed activation}
D-tan acts only at positions $i>L_0$, where
$L_0$ is fixed before evaluation. When the
pretraining sequence length of a checkpoint is
reliably documented, we may choose $L_0$ to
coincide with that length. Otherwise, $L_0$
is treated as a prespecified activation threshold,
without identifying it with the training length.
In either case, delayed activation preserves the
model's computations at positions $i\leq L_0$
in exact arithmetic under the same deterministic
causal computations. Section~\ref{sec:experiments}
reports the setting used for each model.

Beyond $L_0$, the gates are computed online from
the controlled run's own residual stream and
mixing-branch outputs, so the cap responds to
the trajectory actually taken by the controlled
model. Delayed activation confines all changes
to positions beyond $L_0$, as established in
Proposition~\ref{prop:dtan_real}(iii).

\subsubsection{Geometric Properties and Prefix Preservation}
\label{sec:dtan_properties}

The following proposition states exactly what D-tan controls in the
actual pre-normalized residual stream.

\begin{proposition}[Geometric control and prefix preservation in D-tan]
\label{prop:dtan_real}
Consider a deterministic causal pre-normalized Mamba model with
tokenwise input embeddings, normalization, and output head, and
a causal mixing branch (including its convolution and selective
scan), controlled by the residual update \eqref{eq:dtan_real_update}
with the quantities \eqref{eq:dtan_real_ab} and the gate
\eqref{eq:dtan_real_gate}, where $L_0\geq1$, $H_k>0$, $h_k>0$, and
$z_i^{(k)}\neq0$ at the positions under discussion.
Then the following hold.

\noindent\textup{(i) Normalized tangent-step bound.}
At every active position $i>L_0$,
\begin{equation}
\label{eq:dtan_real_bound}
\frac{\|P_{\bar z_i^{(k)}}(z_i^{(k+1)}-z_i^{(k)})\|_2}
{\|z_i^{(k)}\|_2}
=g_i^{(k)}b_i^{(k)}\leq H_k.
\end{equation}

\noindent\textup{(ii) Exact angle formula and conditional bound.}
If $z_i^{(k+1)}\neq0$, the angle
$\theta_i^{(k)}\in[0,\pi]$ between $z_i^{(k)}$ and
$z_i^{(k+1)}$ is
\begin{equation}
\label{eq:dtan_real_angle}
\theta_i^{(k)}
=\operatorname{atan2}\!\left(g_i^{(k)}b_i^{(k)},
1+g_i^{(k)}\varrho_i^{(k)}\right).
\end{equation}
If $1+g_i^{(k)}\varrho_i^{(k)}\geq\delta>0$ at an active position,
then $\theta_i^{(k)}\leq\arctan(H_k/\delta)$. In particular,
if $\varrho_i^{(k)}>-1$, the explicit choice
$\delta=1+\min\{\varrho_i^{(k)},0\}>0$ is valid and gives
\begin{equation}
\label{eq:dtan_real_angle_rho}
\theta_i^{(k)}\leq\arctan\!\left(
\frac{H_k}{1+\min\{\varrho_i^{(k)},0\}}\right).
\end{equation}
If $\varrho_i^{(k)}\geq0$, this simplifies to
$\theta_i^{(k)}\leq\arctan H_k$.
Without a condition on the parallel component,
\eqref{eq:dtan_real_bound} does not imply a nontrivial upper bound
on $\theta_i^{(k)}$.

\noindent\textup{(iii) Exact causal-prefix preservation.}
If the capped and uncapped models have identical initial residual
streams and parameters and are evaluated under the same deterministic
causal computations, then their residual streams are identical in exact arithmetic at every position $i\leq L_0$
throughout all layers, and their output logits are identical at those positions.

\noindent\textup{(iv) Bounded change in context alignment.}
Let $M$ be any fixed symmetric matrix, for example a weighted
second-moment matrix of the preceding directions
$\bar z_j^{(k)}$, $j<i$. If
$1+g_i^{(k)}\varrho_i^{(k)}\geq\delta>0$ at an active position, then
\begin{equation}
\label{eq:dtan_real_context}
\left|\bigl(\bar z_i^{(k+1)}\bigr)^\top M\bar z_i^{(k+1)}
-\bigl(\bar z_i^{(k)}\bigr)^\top M\bar z_i^{(k)}\right|
\leq
\bigl[\lambda_{\max}(M)-\lambda_{\min}(M)\bigr]
\frac{H_k}{\sqrt{H_k^2+\delta^2}}.
\end{equation}
\end{proposition}
The proof follows from the orthogonal decomposition
\eqref{eq:dtan_decomposition}, an induction on network
depth using the causality of the Mamba mixing branch, and,
for part~(iv), the angle bound in part~(ii).
The proof of Proposition~\ref{prop:dtan_real}
is in~\ref{app:proof_dtan_real}.

\medskip
\noindent\textit{Relation between Theorem~\ref{thm:dtan_surrogate}
and Proposition~\ref{prop:dtan_real}.}
The one-step angular geometry of the spherical surrogate
can be recovered as a special case of the residual-step
decomposition. Specifically, consider a unit-norm
representation $z_i^{(k)}=x_i^{(k)}$ and replace the
mixing-branch output by the projected surrogate
interaction $y_i^{(k)}=P_{x_i^{(k)}}f_i^{(k)}$,
followed by spherical normalization. Then
$\varrho_i^{(k)}=0$, the normalized tangent-step
magnitude agrees with $b_i^{(k)}$ in
Theorem~\ref{thm:dtan_surrogate}, and
$\theta_i^{(k)}=\arctan(g_i^{(k)}b_i^{(k)})$.
This is a one-step geometric identification, not
an equivalence between the unnormalized residual
stream and spherical trajectories. In particular,
it neither equates the complete Mamba mixing
branch with the projected surrogate nor transfers
the surrogate's attraction certificate to
pretrained Mamba models.

\medskip
\noindent\textit{Context alignment in the practical residual stream.}
Part~(iv) carries the bound in
Theorem~\ref{thm:context_alignment}(ii) over to the practical residual
stream, because that argument uses only the angle between a token's
directions before and after an update. The matrix $M$ measures
alignment and need not describe the model's mixing operation. The bound
controls the magnitude of the change in this score, in either direction.

Proposition~\ref{prop:dtan_real} characterizes the geometry of the
controlled residual updates and establishes exact causal-prefix
preservation. It does not establish that bounding normalized tangent
steps improves long-context prediction; that question is addressed
empirically in Section~\ref{sec:experiments}.

\subsubsection{Algorithm and Computational Complexity}
\label{sec:dtan_algorithm}

Algorithm~\ref{alg:dtan_calibration} computes the layer-wise
thresholds from short calibration windows, and
Algorithm~\ref{alg:dtan_forward} applies D-tan during inference.
The calibration procedure uses the unmodified pretrained model,
whereas the inference-time gates are computed from the current
controlled residual stream.

\begin{algorithm}[H]
\caption{D-tan calibration}
\label{alg:dtan_calibration}
\begin{algorithmic}[1]
\Require Pretrained $K$-layer Mamba model; residual scales
    $\{h_k\}$; calibration windows $\mathcal D_{\rm cal}$
    of length $L_{\rm cal}\leq L_0$;
    calibration-position set $\mathcal I_{\rm cal}$;
    quantile $q\in(0,1)$
\Ensure Layer-wise thresholds $\{H_k\}_{k=0}^{K-1}$

\For{$n=1,\ldots,N_{\rm cal}$}
  \State Initialize $Z_n^{(0)}$ from calibration window $n$
  \For{$k=0,\ldots,K-1$}
    \State $Y_n^{(k)}\gets
      \operatorname{Mamba}_k
      \bigl(\operatorname{RMSNorm}_k(Z_n^{(k)})\bigr)$
    \For{each $i$ such that $(n,i)\in\mathcal I_{\rm cal}$}
      \State $\bar z\gets
        z_{n,i}^{(k)}/\|z_{n,i}^{(k)}\|_2$
      \State $u\gets y_{n,i}^{(k)}
        -\langle\bar z,y_{n,i}^{(k)}\rangle\bar z$
      \State $b_{n,i}^{(k)}\gets
        h_k\|u\|_2/\|z_{n,i}^{(k)}\|_2$
    \EndFor
    \State $Z_n^{(k+1)}\gets
      Z_n^{(k)}+h_kY_n^{(k)}$
      \Comment{Uncapped update}
  \EndFor
\EndFor

\For{$k=0,\ldots,K-1$}
  \State $H_k\gets Q_q\Bigl(
    \bigl\{b_{n,i}^{(k)}:
    (n,i)\in\mathcal I_{\rm cal}\bigr\}\Bigr)$
\EndFor
\State \Return $\{H_k\}_{k=0}^{K-1}$
\end{algorithmic}
\end{algorithm}

\begin{algorithm}[H]
\caption{D-tan forward pass}
\label{alg:dtan_forward}
\begin{algorithmic}[1]
\Require Input embeddings $Z^{(0)}$; pretrained Mamba blocks;
    residual scales $\{h_k\}$; calibrated thresholds
    $\{H_k\}$; activation threshold $L_0$
\Ensure Output logits

\For{$k=0,\ldots,K-1$}
  \State $Y^{(k)}\gets
    \operatorname{Mamba}_k
    \bigl(\operatorname{RMSNorm}_k(Z^{(k)})\bigr)$
  \For{$i=1,\ldots,L$}
    \If{$i\leq L_0$}
      \State $g_i^{(k)}\gets1$
    \Else
      \State $\bar z\gets
        z_i^{(k)}/\|z_i^{(k)}\|_2$
      \State $u\gets y_i^{(k)}
        -\langle\bar z,y_i^{(k)}\rangle\bar z$
      \State $b\gets
        h_k\|u\|_2/\|z_i^{(k)}\|_2$
      \If{$b>0$}
        \State $g_i^{(k)}\gets\min\{1,H_k/b\}$
      \Else
        \State $g_i^{(k)}\gets1$
      \EndIf
    \EndIf
    \State $z_i^{(k+1)}\gets
      z_i^{(k)}+h_kg_i^{(k)}y_i^{(k)}$
  \EndFor
\EndFor

\State \Return logits from the final normalization
    and output head applied to $Z^{(K)}$
\end{algorithmic}
\end{algorithm}

\paragraph{Computational and causal properties}
At each position and layer, computing the D-tan gate
requires the current residual norm, the projection of
the mixing-branch output onto the tangent space, and
the norm of that projection, all requiring $O(D)$
arithmetic operations. D-tan therefore introduces
$O(KLD)$ additional arithmetic operations over a
sequence of length $L$, which is lower order in $D$
than the dense projection computations in standard
Mamba blocks. Actual runtime overhead, however,
depends on implementation details, including kernel
fusion and memory access, and cannot be determined
from arithmetic complexity alone. D-tan introduces
no trainable parameters and requires only the $K$
layer-wise thresholds $H_k$ as persistent controller
parameters. Calibration involves one gradient-free
forward sweep over the $N_{\rm cal}$ calibration
windows, followed by the computation of layer-wise
empirical quantiles.

The gate at position $i$ depends only on
$z_i^{(k)}$, $y_i^{(k)}$, and the position index.
D-tan is therefore causal and compatible with
recurrent token-by-token decoding, requiring no
additional recurrent state beyond the ordinary
Mamba state and a position counter. The position
counter must remain consistent across cached
decoding steps. For fixed model dimensions and
depth, D-tan preserves linear computational
complexity in sequence length. By
Proposition~\ref{prop:dtan_real}(iii), the prefix
of length $L_0$ is preserved in exact arithmetic
under deterministic causal computation. Bitwise
identity in floating-point execution additionally
depends on the numerical implementation; we verify
it empirically using the same execution path in
Section~\ref{sec:experiments}.

\FloatBarrier

\section{Experimental Results}
\label{sec:experiments}
We examine three complementary questions. First, do the context-alignment
result and the finite-depth attraction and causal-transport bounds hold
for the spherical dynamics under their stated assumptions? Second, do pretrained Mamba models
exhibit first-token-specific alignment beyond generic representation
anisotropy? Third, can the training-free D-tan intervention improve
long-context language modeling while preserving the uncapped model's
behavior on a specified prefix? The first question validates the
theoretical bounds numerically; the second examines their empirical
relevance to pretrained models; and the third evaluates the practical
intervention. The surrogate guarantees are not assumed to hold for
the pretrained networks.

\subsection{Experimental Protocol}
\label{subsec:exp_protocol}
\paragraph{Surrogate validation}
We simulate the normalized projected update
\eqref{eq:finite_depth_update} directly in double precision.
We use $D=64$, 20 random instances per configuration,
and an initial projective alignment error $E_0=0.2$,
with random initial correlation signs. Layerwise
interaction matrices take the form
$S^{(k)}=I_D+0.1N_k$, where $N_k$ is nonsymmetric
and normalized to spectral norm one. We use layerwise
selective step-size vectors $\alpha^{(k)}$ with
$\|\alpha^{(k)}\|_2=0.5$, and examine zero state decay
($a_k=0$) and positive state decay ($a_k=0.5$).
Each bound is evaluated only when its own positivity
and step-size assumptions hold; otherwise it is
recorded as not applicable. A separate one-layer experiment
with symmetric positive-semidefinite interaction matrices
examines Theorem~\ref{thm:context_alignment}(i)
(Section~\ref{subsec:exp_surrogate}).

\paragraph{Pretrained-model diagnostics}
To assess the connection between the surrogate and pretrained
networks, we use Mamba-1 130M and 370M and Mamba-2 130M
on 200 PG-19 passages drawn from 145 books.
Representations are measured at the inputs of successive
Mamba blocks, using prefixes of 128, 512, and 2,048 tokens
from the same passages. We compare squared cosine alignment
with the first token against alignment with a random earlier
token and with the first token of an unrelated passage.
The latter control helps distinguish first-token-specific
alignment from global representation anisotropy.
These diagnostic measurements are separate from the
long-context performance evaluations of Mamba-1 and Mamba-2.

\paragraph{Long-context language modeling}
Our long-context evaluation comprises three studies,
conducted in sequence: (i) the \emph{Mamba-1 confirmation},
on Federal Register documents from 2025; (ii) the
\emph{Mamba-2 confirmation}, on SEC Form 10-K filings
from 2026; and (iii) a comparison with Mamba Modulation,
on the same documents as the Mamba-2 confirmation
(Section~\ref{subsec:exp_dtan_c5}). The protocol of each
study was fixed before the corresponding evaluation.
Each of the first two studies also includes one checkpoint
of the other architecture for secondary or descriptive
analysis.

\paragraph{Mamba-1 confirmation on Federal Register documents}
Our Mamba-1 confirmatory evaluation compares frozen
checkpoints with and without D-tan at 130M, 370M, and
1.4B parameters. For each checkpoint, the layer-wise
thresholds are calibrated using 64 separate 2,048-token
WikiText-103 windows with quantile $q=0.95$, as specified
in Section~\ref{sec:dtan_calibration}. The activation
threshold is $L_0=2{,}048$; no model weights are updated.
The held-out evaluation uses 200 distinct Federal
Register documents published in 2025, spanning 29
federal agencies, with 32,768-token windows. Documents
were screened for overlap with the previously used
Federal Register 2024 corpus.

An earlier confirmatory evaluation of a non-delayed
angular cap (X-ang) on 200 Federal Register documents
from 2024 showed large improvements in long-context
perplexity but did not satisfy its combined short- and
long-context criterion: over the first 2,048 tokens,
perplexity increased by more than the 2\% margin for
the 130M and 370M checkpoints. This trade-off motivated
delayed activation. D-tan was then selected, before the
2025 confirmatory evaluation, by a prespecified rule
applied to the same 2024 documents.
We compare D-tan against the uncapped checkpoint,
with additional descriptive comparisons against
X-ang and its delayed counterpart (D-ang).
Unlike D-tan, these angular interventions directly
target the per-layer rotation angle. For a
nondegenerate update with $b_i^{(k)}>0$, let
\[
\theta_i^{(k)}(g)
=\operatorname{atan2}\left(
gb_i^{(k)},1+g\varrho_i^{(k)}\right).
\]
The angular gate equals one when
$\theta_i^{(k)}(1)\leq\phi_k$; otherwise, it is
determined by the threshold-crossing equation
$\theta_i^{(k)}(g)=\phi_k$, which gives
\[
g_i^{(k)}
=\frac{\sin\phi_k}
{b_i^{(k)}\cos\phi_k
-\varrho_i^{(k)}\sin\phi_k}
\]
when $b_i^{(k)}>0$ and
$\theta_i^{(k)}(1)>\phi_k$.
The threshold $\phi_k$ is the empirical
$q$-quantile of uncapped per-layer rotation
angles on the same calibration windows.
X-ang applies the cap throughout the sequence,
whereas D-ang activates it only beyond $L_0$.

A separate descriptive comparison with DeciMamba
uses the final 100 scored target positions of
the same 32K documents for Mamba-1 1.4B, with
all methods evaluated on matching targets.
Mamba-2 130M was also evaluated on the held-out
2025 corpus as a prespecified secondary model,
using the same calibration procedure and
$L_0=2{,}048$.\footnote{The pretraining sequence
length of the released Mamba-2 checkpoints has
not been definitively established. The Mamba-2
paper~\cite{dao2024transformers} provides indirect
evidence for 8,192 tokens, and \cite{chen2024stuffed} reports 8,192 tokens for the 130M, 370M, and 780M checkpoints, whereas \cite{buitrago2025length}
reports 2,048 tokens. Our inquiry through the official
Mamba GitHub repository
(\url{https://github.com/state-spaces/mamba/issues/1094})
received no definitive clarification by
9 December 2026. Accordingly, the Mamba-2
activation thresholds of $L_0=2{,}048$ in
this evaluation and $L_0=8{,}192$ in the
subsequent evaluation are prespecified
experimental settings, not verified
pretraining lengths.}
This secondary model was analyzed separately and
played no role in the primary Mamba-1 decision criteria.

\paragraph{Mamba-2 confirmation on SEC filings}
To evaluate generalization across architectures and
text domains, we conduct a separate prespecified
confirmatory study using frozen Mamba-2 checkpoints
at 130M, 370M, and 1.3B parameters. The held-out
corpus comprises 200 distinct 32,768-token windows
from original SEC Form 10-K filings submitted between
January and September 2026, selected after
issuer-group and near-duplicate screening.
The primary comparison evaluates D-tan against
each uncapped checkpoint with a fixed, prespecified
activation threshold of $L_0=8{,}192$, without
assuming this value equals the pretraining
sequence length. The D-tan calibration procedure
is unchanged, using 64 separate 2,048-token
WikiText-103 windows per checkpoint with $q=0.95$.
No model weights are updated.

The prespecified confirmatory criteria require
each Mamba-2 checkpoint to preserve bitwise-identical
outputs through $L_0$, demonstrate statistically
significant and at least 2\% improvement in 32K
perplexity, and satisfy a 2\% non-inferiority
margin over target positions 8,193--16,384.
Uncertainty is assessed using 10,000 paired
bootstrap resamples of the 200 documents.
The primary decision requires all three Mamba-2
checkpoints to meet these criteria.
We also evaluate Mamba-1 370M with
$L_0=2{,}048$ as a descriptive cross-domain
anchor and Mamba-2 with $L_0=2{,}048$ as a
descriptive earlier-activation comparison.
Neither comparison contributes to the primary
confirmatory decision.

\paragraph{Metrics and uncertainty}
For document $d$ and scored target set $\mathcal J$, let
$\overline\ell_{m,d}(\mathcal J)$ be the mean per-token negative
log-likelihood of method $m$. For each checkpoint and evaluation
corpus, we report the equally weighted across-document difference
\begin{equation}
\label{eq:exp_delta_nll}
\Delta_{\mathcal J}
=\frac{1}{N}\sum_{d=1}^{N}
\left[\overline\ell_{\mathrm{D\text{-}tan},d}(\mathcal J)
-\overline\ell_{\mathrm{base},d}(\mathcal J)\right],
\end{equation}
and express the corresponding relative perplexity change as
$\exp(\Delta_{\mathcal J})-1$. In particular,
$\Delta_{32\mathrm K}$ covers all scored targets in a 32K window.
The transition-region measures are
$\Delta_{2\text{--}4\mathrm K}$ for the Mamba-1 confirmation
(target positions 2,049--4,096) and
$\Delta_{8\text{--}16\mathrm K}$ for the Mamba-2 confirmation
(target positions 8,193--16,384), each computed within the
same 32K forward pass as the corresponding
$\Delta_{32\mathrm K}$. Because target $L_0+1$ is predicted
from the unchanged logit at position $L_0$, the first target
that the cap can affect is $L_0+2$.

We compute 95\% percentile confidence intervals
from 10,000 paired bootstrap resamples of the
200 documents in each study, using the same resampled
document indices for all methods. Prefix identity is checked
using full-vocabulary logits at positions
$1,\ldots,L_0$ on the same numerical execution path.

For the Mamba-1 confirmation, the prespecified
primary evaluation requires all three criteria to
hold for each checkpoint:
(i) bitwise identity with the uncapped model at
every protected-prefix position in every document;
(ii) $\Delta_{32\mathrm K}\leq\log(0.9)$, with
the upper endpoint of its 95\% confidence interval
below zero; and
(iii) the upper endpoint of the 95\% confidence
interval for $\Delta_{2\text{--}4\mathrm K}$
at most $\log(1.02)$.

For the Mamba-2 confirmation, the prespecified
primary evaluation requires all four criteria to
hold for each checkpoint:
(i) bitwise identity through $L_0=8{,}192$;
(ii) the upper endpoint of the 95\% confidence
interval for $\Delta_{32\mathrm K}$ below zero;
(iii) the same upper endpoint at most $\log(0.98)$,
establishing a perplexity reduction of at least 2\%;
and (iv) the upper endpoint of the 95\% confidence
interval for $\Delta_{8\text{--}16\mathrm K}$
at most $\log(1.02)$.
The last criterion specifies a 2\% non-inferiority
margin over the transition window. Confirmation
requires all criteria to hold across all three
checkpoints in the respective study.

The endpoint definitions and decision thresholds
were fixed before each held-out evaluation.
We additionally examine sensitivity to resampling
by federal agency for the Mamba-1 confirmation and by
industry group for the Mamba-2 confirmation, and report subgroup analyses.

\subsection{Finite-Depth Dynamics in the Spherical Surrogate}
\label{subsec:exp_surrogate}

\paragraph{One-layer context alignment}
We illustrate Theorem~\ref{thm:context_alignment}(i) with 5,000
independent sequences of 32 random unit vectors in $\mathbb R^{64}$.
We use the same sequences for $S=I_{64}$ and for the orthogonal
projection onto the first 16 coordinates, which is singular. Only the
last token is updated, with its context held fixed, at gates
$0,0.25,0.5,0.75$, and $1$
(Table~\ref{tab:surrogate_simulation_setup}). In every sequence, the
last token has both positive and negative interactions with its
predecessors. With the step size
$h=(\sum_{j<32}\kappa_{32,j})^{-1}$, which satisfies the condition of
the theorem, the context-alignment score never decreases between
successive gates in 20,000 comparisons for each matrix.

Closer alignment with the context need not bring a token closer to the
first token. For $S=I_{64}$, moving from gate zero to gate one increases
the context-alignment score but decreases the squared cosine with the
first token in 1,876 of the 5,000 sequences. This proportion depends on
the simulation settings. Larger steps can break monotonicity in the
gate, as Remark~\ref{rem:step_size_sharp} shows. With
$h\langle x_{32},f_{32}\rangle=3$ and $S=I_{64}$, the score decreases in
9,880 of 20,000 comparisons, although it still ends above its initial
value at gate one in every sequence. These synthetic one-layer results
do not show that the assumptions of the theorem hold in pretrained models.

\paragraph{Finite-depth attraction and causal transport}
The double-precision simulations reproduce the exact two-token
alignment-error recurrence of Proposition~\ref{prop:finite_two}
with relative error below $1.3\times10^{-15}$. For the simulated
configurations satisfying the respective assumptions, the
finite-depth attraction and multi-hop bounds, and the bounds on causal
transport from other tokens, are respected. The corresponding projective transition
matrices are nonnegative, lower triangular, and row-stochastic,
and the projective update identity is verified to numerical
tolerance $10^{-10}$. These experiments numerically confirm
the predicted properties of the spherical surrogate under the
tested configurations, rather than establishing that pretrained
Mamba models operate in the certified attraction regime.

The numerical bounds are generally conservative. In the
evaluated zero-decay setting with $L=32$, the direct-attraction
certificate gives a sufficient depth approximately twice the
observed median depth needed to reach the target alignment
distance of $10^{-3}E_0$, whereas the multi-hop certificate
is substantially looser. Under positive state decay, direct
first-token interactions are strongly attenuated with causal
distance, while propagation through shorter multi-hop paths
can remain effective. Accordingly, the multi-hop certificate
remains informative in the evaluated configurations, although
still conservative. The two certificates thus characterize
complementary regimes, consistent with the theoretical
comparison in Section~\ref{sec:finite_depth}. These surrogate
experiments do not directly establish D-tan's predictive
effectiveness in pretrained Mamba models.

\subsection{First-Token Alignment in Pretrained Mamba}
\label{subsec:exp_pretrained_diagnostics}

The pretrained-model diagnostics do not reveal a clear
first-token-specific attraction effect in the examined models.
For Mamba-1 130M, the mean squared cosine alignment with
the first token is 0.034, compared with 0.032 for the first
token of an unrelated passage and 0.077 for a random earlier
token in the same passage. The corresponding values for
Mamba-2 130M are 0.054, 0.052, and 0.106, respectively.
Mamba-1 370M exhibits the same qualitative pattern.
Mean-centering substantially reduces the observed alignment,
consistent with a contribution from global representation
anisotropy rather than a pronounced first-token-specific
attraction effect. The larger alignment with earlier tokens of the
same passage is compatible with a role for the token's own context,
as in Theorem~\ref{thm:context_alignment}, but these diagnostics
do not test that mechanism.

These observations help delimit the interpretation of the
theoretical results. For general token sequences, the initial
positive-interaction and admissible step-size conditions yield
cone invariance and finite-depth attraction guarantees for the
spherical surrogate, but these sufficient conditions do not
establish that first-token attraction causes long-context
degradation in pretrained Mamba models. The practical
evaluation below therefore investigates whether controlling
the realized directional residual updates improves
long-context behavior, without assuming that D-tan operates
by preventing first-token attraction.

\subsection{Long-Context Effectiveness of D-tan}
\label{subsec:exp_dtan_main}

Table~\ref{tab:dtan_mamba1} reports the held-out 32K
results for the Mamba-1 confirmation.
Across all three Mamba-1 sizes, D-tan substantially reduces
the mean negative log-likelihood relative to the uncapped
checkpoint. The corresponding relative perplexity reductions
are 92.75\%, 99.59\%, and 91.04\% for 130M, 370M, and
1.4B, respectively. For each model, the point estimate of
the 32K NLL difference is below $\log(0.9)$, and the upper
95\% confidence limit is below zero, satisfying the
prespecified long-context criterion. In fact, all upper
confidence limits are below $\log(0.9)$, supporting a
perplexity reduction of at least 10\% at the reported
confidence level. These improvements concern long-context
language modeling in the evaluated setting and do not,
by themselves, establish accurate long-distance retrieval, which
Section~\ref{subsec:t1_binding} tests separately.

\begin{table}[H]
\centering
\caption{D-tan versus uncapped Mamba-1 on 200 held-out
32K-token Federal Register 2025 documents. Entries are
relative perplexity changes, $100[\exp(\Delta)-1]$, with
paired-document bootstrap 95\% confidence intervals.
Lower values are better ($\downarrow$), and negative values
indicate improvements. Prefix identity
is evaluated over the full vocabulary at every position
$1,\ldots,2{,}048$.}
\label{tab:dtan_mamba1}
\small
\setlength{\tabcolsep}{4pt}
\begin{tabular}{lccc}
\toprule
Model & 32K change $\downarrow$ (95\% CI) & 2K--4K change $\downarrow$ (95\% CI)
& Prefix identity \\
\midrule
Mamba-1 130M & $-92.75\%\;[-93.57,-91.88]$ &
$+1.18\%\;[+1.10,+1.27]$ & 200/200 \\
Mamba-1 370M & $-99.59\%\;[-99.68,-99.48]$ &
$+1.81\%\;[+1.65,+1.99]$ & 200/200 \\
Mamba-1 1.4B & $-91.04\%\;[-91.67,-90.45]$ &
$+0.69\%\;[+0.59,+0.79]$ & 200/200 \\
\bottomrule
\end{tabular}
\end{table}

In absolute terms, the 32K perplexity decreases from
202.3 to 14.67 for Mamba-1 130M, from 3,335 to 13.71
for 370M, and from 109.7 to 9.84 for 1.4B.

As established by Proposition~\ref{prop:dtan_real}(iii),
the capped and uncapped models produce identical prefix
computations in exact arithmetic under deterministic
causal execution. In the evaluated implementation, the
final hidden states and full-vocabulary logits are
bitwise identical through position 2,048 in all 600
model--document comparisons. This provides an
implementation-level verification of the delayed
activation rule, without implying that representations
at later positions remain unchanged.

Immediately beyond the protected prefix, D-tan incurs
modest perplexity costs. Over the 2K--4K target window,
the relative changes are +1.18\%, +1.81\%, and +0.69\%
for 130M, 370M, and 1.4B, respectively. All three
models satisfy the prespecified +2\% upper-confidence-limit
criterion under the paired document bootstrap. The 370M
case, however, is borderline: its upper confidence limit
is +1.99\%, while an agency-cluster bootstrap gives an
upper limit of +2.10\%, and a final-rule subgroup analysis
gives +2.15\%. Thus, the non-inferiority conclusion for
370M holds under the prespecified document-level analysis
but is not robust to these alternative analyses. In
contrast, the 32K perplexity improvements remain
substantial under agency-level clustering.

The 2K--4K criterion does not establish negligible
cost in other target windows or at other context lengths.
For Mamba-1 130M, a small perplexity increase persists
over the 4K--8K target window (+0.17\%, 95\% CI
[+0.01\%, +0.30\%]).

\paragraph{Secondary Mamba-2 evaluation on Federal Register documents}
For the prespecified secondary Mamba-2 130M checkpoint,
evaluated on the same 200 Federal Register 2025 documents,
D-tan reduces 32K perplexity by 9.03\% (95\% CI
[8.31\%, 9.75\%] in reduction magnitude), while
preserving bitwise-identical prefix logits through
position 2,048 in all documents.
The relative perplexity changes are +1.34\% over the
2K--4K target window, $-2.70\%$ over 4K--8K, and
$-12.55\%$ over the final 2,048 positions. On this
corpus, the improvement is considerably smaller than
those observed for the Mamba-1 checkpoints.

As noted in the Experimental Protocol, $L_0=2{,}048$
is a prespecified activation threshold rather than
a verified pretraining sequence length for Mamba-2.
These secondary results are descriptive and do not
contribute to the primary decision of the Mamba-1
confirmation.

\subsection{Directional-Step Diagnostics and Method Comparisons}
\label{subsec:exp_dtan_diagnostics}

For the Mamba-1 checkpoints on the Federal Register
documents, the fraction of
token-layer updates clipped by D-tan is higher at
later sequence positions. Averaged across layers,
the clipped fractions over positions 2,049--3,072 are
6.7\%, 6.8\%, and 6.7\% for the 130M, 370M, and 1.4B
models, respectively. In the final 1,024-token bin of
the 32K context, these fractions increase to 17.6\%,
23.3\%, and 15.3\%. Thus, D-tan clips updates more
frequently toward the end of the sequence, consistent
with its design to constrain unusually large normalized
tangent steps. This diagnostic does not, however,
establish a unique causal mechanism for the observed
perplexity improvements.

Delayed activation eliminates the prefix changes
introduced by the previously studied non-delayed
angular cap (X-ang). Over target positions 2--2,048,
D-tan has zero perplexity difference from the uncapped
baseline, whereas X-ang incurs increases of +2.50\%,
+4.69\%, and +1.84\% for the three models, respectively.
At 32K, D-tan retains substantial long-context
effectiveness: its mean NLL differences relative to
X-ang (D-tan minus X-ang) are +0.0239, +0.0597,
and $-0.0310$ nats per token for 130M, 370M, and
1.4B, respectively. This comparison reflects
differences in both the activation schedule and
the capping rule. The delayed angular cap (D-ang)
also preserves the prefix but uses a different
capping rule. For 370M, D-ang incurs a +3.20\%
perplexity increase over 2K--4K (95\% CI
[+2.68\%, +4.07\%]), exceeding the prespecified
2\% non-inferiority margin used in the Mamba-1
confirmation.
These secondary comparisons characterize the
trade-offs among the evaluated capped variants,
rather than establishing superiority over existing
length-extrapolation methods in general.

In a separate descriptive comparison using the last
100 scored targets of each 32K window for Mamba-1
1.4B, DeciMamba achieves perplexity 14.21, compared
with 16.79 for D-tan and 2,912 for the uncapped
model. D-tan's perplexity is 18.2\% higher than
DeciMamba's (paired 95\% CI [+11.9\%, +24.9\%]).
Thus, DeciMamba performs better on this particular
endpoint, although the two methods intervene at
different points in the architecture: DeciMamba
modifies token processing through decimation,
whereas D-tan rescales the complete Mamba
mixing-branch output. This comparison is limited
to the specified model, corpus, and evaluation
positions and does not establish a general
performance ordering.

A separate, prespecified comparison against Mamba
Modulation, together with an ablation of the tangent-step
criterion, is reported in
Section~\ref{subsec:exp_dtan_c5}.

\subsection{Mamba-2 Confirmation on SEC Filings}
\label{subsec:exp_dtan_mamba2}

To assess generalization beyond Mamba-1 and Federal Register
text, the separately prespecified Mamba-2 confirmation evaluates D-tan
on Mamba-2 130M, 370M, and 1.3B using 200 held-out
32K-token SEC Form 10-K filings from 2026. The primary
intervention uses the fixed activation threshold
$L_0=8{,}192$, without assuming that it equals the
checkpoints' pretraining sequence length. The D-tan method
and calibration procedure are unchanged from the preceding
evaluation.

Table~\ref{tab:dtan_mamba2} summarizes the primary
results. D-tan reduces 32K perplexity by 5.30\%, 39.17\%,
and 75.52\% for the three checkpoint sizes, respectively.
All three satisfy the prespecified criteria for long-context
improvement and a reduction of at least 2\% at the reported
95\% confidence level. The final hidden states and
full-vocabulary logits are bitwise identical to the uncapped
model through position 8,192 in all 200 documents per
checkpoint. The 8K--16K transition-window changes are
also negative for all three models, satisfying the
prespecified +2\% non-inferiority margin. The primary
conclusions are unchanged under the reported SIC-group
cluster-bootstrap and leave-one-major-group-out sensitivity
analyses.

\begin{table}[H]
\centering
\caption{D-tan versus uncapped Mamba-2 on 200 held-out
32K-token SEC Form 10-K filings from 2026. Entries
are relative perplexity changes, $100[\exp(\Delta)-1]$,
with paired-document bootstrap 95\% confidence intervals.
Lower values are better ($\downarrow$), and negative values
indicate improvements. The primary cap
activates beyond the fixed threshold $L_0=8{,}192$.
Prefix identity refers to full-vocabulary logits at
positions $1,\ldots,8{,}192$.}
\label{tab:dtan_mamba2}
\small
\setlength{\tabcolsep}{3pt}
\begin{tabular}{lccc}
\toprule
Model & \shortstack{32K change $\downarrow$\\(95\% CI)}
& \shortstack{8K--16K change $\downarrow$\\(95\% CI)}
& \shortstack{Prefix\\identity} \\
\midrule
Mamba-2 130M & $-5.30\%\;[-5.71,-4.93]$
& $-6.92\%\;[-7.57,-6.29]$ & 200/200 \\
Mamba-2 370M & $-39.17\%\;[-40.24,-38.14]$
& $-46.09\%\;[-47.67,-44.46]$ & 200/200 \\
Mamba-2 1.3B & $-75.52\%\;[-76.57,-74.48]$
& $-76.95\%\;[-78.24,-75.63]$ & 200/200 \\
\bottomrule
\end{tabular}
\end{table}

\begin{figure}[t]
\centering
\includegraphics[width=\linewidth]{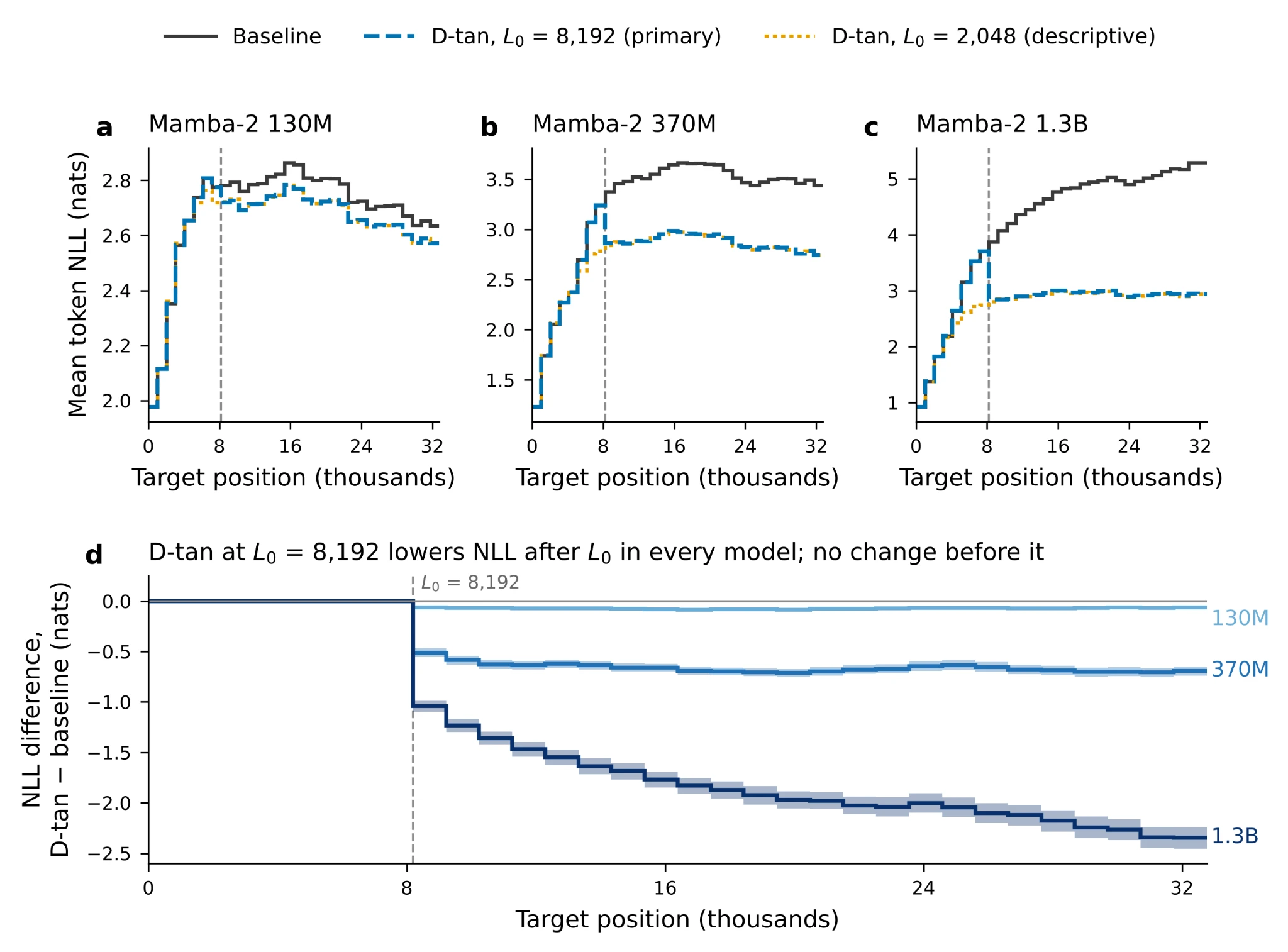}
\caption{Position-dependent effect of D-tan on Mamba-2
using 200 held-out SEC Form 10-K filings from 2026.
(a--c) Mean token negative log-likelihood (NLL) in
1,024-target-position bins for the uncapped baseline,
D-tan at the fixed, prespecified threshold
$L_0=8{,}192$ (primary), and D-tan at
$L_0=2{,}048$ (descriptive). (d) Paired NLL difference
between primary D-tan and baseline, with pointwise 95\%
document-bootstrap intervals for each bin. Prefix logits
are bitwise identical through $L_0$; the first potentially
affected scored target is $L_0+2$. The binwise intervals
are descriptive and do not replace the prespecified
region-level confirmatory analysis. The Mamba-2
pretraining sequence lengths are not established.}
\label{fig:dtan_mamba2_profiles}
\end{figure}

The position profiles in
Figure~\ref{fig:dtan_mamba2_profiles} qualify the
transition-window result. On this corpus, the uncapped
370M and 1.3B checkpoints exhibit increasing perplexity
even before $L_0$, when the primary D-tan cap is inactive.
For example, the uncapped 1.3B perplexity rises from
7.47 over 2K--4K targets to 25.96 over 4K--8K and
153.05 over 16K--32K, compared with 15.39 for
the uncapped 130M model over the latter window. Document
content also varies with position, so this pattern does
not by itself identify its cause. In the 8K--16K window, D-tan substantially
improves the already deteriorating baseline rather than
merely incurring a small cost. Thus, although the
non-inferiority criterion is satisfied, it does not
establish negligible intervention cost in an otherwise
stable region. The checkpoints' actual pretraining
sequence lengths remain unverified.

Two prespecified secondary analyses provide additional
context. First, the Mamba-1 370M cross-domain anchor,
using its own baseline and $L_0=2{,}048$, achieves a
62.14\% reduction in 32K perplexity (95\% CI
[59.04\%, 65.18\%] in reduction magnitude), with a
+1.07\% change over 2K--4K (95\% CI [+0.97\%, +1.19\%]).
This supports transfer of the Mamba-1 finding to SEC
filings, although the comparison with Mamba-2 is not
matched in activation threshold. Second, for Mamba-2,
activating D-tan at $L_0=2{,}048$ instead of 8,192
produces additional 32K perplexity reductions of
0.29\%, 2.65\%, and 7.97\% for 130M, 370M, and 1.3B,
respectively, relative to the primary 8K arm. Over
4K--8K, the corresponding reductions are 2.85\%,
19.69\%, and 46.69\%. This earlier-activation comparison
is descriptive and was not used to select or change the
primary setting of the Mamba-2 confirmation.

In the instrumented, unfused implementation, median
evaluation time per 32K window increases from 1.01 to
1.12 seconds (130M), 2.50 to 2.64 seconds (370M), and
7.96 to 8.21 seconds (1.3B) under primary D-tan,
corresponding to increases of roughly 11\%, 6\%, and 3\%.
These timings include prefix-identity comparisons and
mechanism statistics; they do not establish the runtime
overhead of an optimized implementation. Overall, the
Mamba-2 confirmation supports the effectiveness of the fixed-threshold D-tan
intervention for the three evaluated Mamba-2 checkpoints
on SEC filings, without establishing its causal mechanism
or performance on other tasks and domains.

\subsection{Consistency of Improvements Across Documents}
\label{subsec:exp_dtan_consistency}

To assess whether the average improvements in the two
confirmatory studies are shared by individual documents, we conducted an
additional descriptive analysis of the completed
evaluations. This analysis is post hoc: it was not
prespecified and plays no role in the confirmatory
decisions. For document $d$, the relative perplexity
change is
$100\bigl[\exp\bigl(\overline\ell_{\mathrm{D\text{-}tan},d}
-\overline\ell_{\mathrm{base},d}\bigr)-1\bigr]$, computed over
all scored targets in the 32K window. As in
Tables~\ref{tab:dtan_mamba1} and~\ref{tab:dtan_mamba2},
negative values indicate improvements.

Table~\ref{tab:dtan_consistency} reports the eight
study--checkpoint configurations. D-tan reduces full-32K
perplexity in 1,597 of 1,600 model--document evaluations
(99.81\%), including every document in seven of the eight
configurations. The three exceptions occur in the secondary
evaluation of Mamba-2 130M on Federal Register documents, where the largest increase
for an individual document is 1.34\%. The size of the
improvement varies widely across checkpoints, with median
reductions from 4.59\% to 99.51\%. In seven of the eight
configurations, the median document-level reduction is
within 1.5 percentage points of the corresponding aggregate
reduction. The exception is Mamba-1 370M on SEC filings
(54.14\% versus 62.14\%). The aggregate is based on the
geometric mean of the document-level perplexity ratios, so
documents with especially large reductions raise it above
the median. The observed
improvements are therefore broadly distributed across
documents rather than driven solely by a small subset with
severe degradation.

\begin{table}[!t]
\centering
\caption{Document-level consistency of D-tan's full-32K
perplexity changes relative to the uncapped model in
the Mamba-1 confirmation (Federal Register 2025) and the
Mamba-2 confirmation (SEC Form 10-K 2026),
with 200 held-out documents per row (post-hoc descriptive
analysis). Role refers to the original study; the two secondary
evaluations are descriptive and played no role in the primary
decisions. Entries are relative perplexity changes computed
for each document: the least favorable of the 200 changes
(worst document) and their median. Lower values are better
($\downarrow$), and negative values indicate improvements.
Checkpoints within a study are evaluated on the
same documents, so the rows are not independent. The two
Mamba-2 130M rows differ in both corpus and activation
threshold $L_0$. The descriptive comparison with
$L_0=2{,}048$ for Mamba-2 on SEC filings is not included.}
\label{tab:dtan_consistency}
\small
\setlength{\tabcolsep}{4pt}
\begin{tabular}{llcccc}
\toprule
Model & Role & $L_0$
& \shortstack{Documents\\improved}
& \shortstack{Worst-document\\change $\downarrow$}
& \shortstack{Median\\change $\downarrow$} \\
\midrule
\multicolumn{6}{l}{\emph{Mamba-1 confirmation (Federal Register 2025)}} \\
Mamba-1 130M & Primary & 2,048 & 200/200 & $-60.19\%$ & $-91.52\%$ \\
Mamba-1 370M & Primary & 2,048 & 200/200 & $-82.14\%$ & $-99.51\%$ \\
Mamba-1 1.4B & Primary & 2,048 & 200/200 & $-83.31\%$ & $-90.00\%$ \\
Mamba-2 130M & Secondary & 2,048 & 197/200 & $+1.34\%$ & $-8.48\%$ \\
\midrule
\multicolumn{6}{l}{\emph{Mamba-2 confirmation (SEC Form 10-K 2026)}} \\
Mamba-2 130M & Primary & 8,192 & 200/200 & $-0.69\%$ & $-4.59\%$ \\
Mamba-2 370M & Primary & 8,192 & 200/200 & $-16.24\%$ & $-37.78\%$ \\
Mamba-2 1.3B & Primary & 8,192 & 200/200 & $-57.16\%$ & $-74.24\%$ \\
Mamba-1 370M & Secondary & 2,048 & 200/200 & $-26.41\%$ & $-54.14\%$ \\
\bottomrule
\end{tabular}
\end{table}

\subsection{Comparison with Mamba Modulation and a Total-Step Ablation}
\label{subsec:exp_dtan_c5}

\paragraph{Setup}
This separately prespecified study compares
the frozen D-tan intervention with Mamba Modulation
(MM)~\cite{lu2025mambamodulation}, a training-free method
that rescales the state-transition matrix of each layer
using per-layer scales calibrated for a target length.
The comparison uses Mamba-1 370M ($L_0=2{,}048$) and
Mamba-2 370M ($L_0=8{,}192$) on the same 200 held-out
32K-token SEC Form 10-K windows as the Mamba-2 confirmation
(Section~\ref{subsec:exp_dtan_mamba2}). D-tan's results
on these windows were therefore already known. We retained
the D-tan configurations from the two confirmatory studies.
No baseline was calibrated or tuned using these documents.
MM used its authors' calibration procedure and calibration
data, with its deployment configuration calibrated at 32K.
We made four documented adaptations to the released
calibration code: candidate scale vectors are scored on
the calibration samples rather than on evaluation samples,
the random generator is seeded, model forward computations
and scoring use fp32 rather than the released bfloat16
setting, and a single calibration seed is used. With all scales equal to one, MM's code path
agreed with our unmodified models within
$2.1\times10^{-5}$ nats per document, so the two methods
are scored on a common basis.

The study has two co-primary outcomes, fixed before any
baseline was run. \emph{Short-context preservation} is the
change in perplexity over the first 2,048 tokens, run as
a separate pass, relative to each method's own unmodified
model. \emph{Long-context gain} is the paired difference
$\delta=\mathrm{NLL}(\text{D-tan})-\mathrm{NLL}(\text{MM})$
over the full 32K window ($\delta_{32}$) and after
activation ($\delta_{\rm post}$, targets
$L_0+1,\ldots,32{,}768$). The first target in this region
is predicted from the last protected logit for D-tan.
Negative $\delta$ favours D-tan.
The prespecified rules use 95\% intervals $[L,U]$ for
differences in NLL. MM has an established short-context cost of at
least 1\% if $L\geq\ln 1.01$ for MM minus its unmodified model.
D-tan has lower perplexity than MM if $U_\delta<0$ and is
non-inferior within 2\% if $U_\delta\leq\ln1.02$.
MM has lower perplexity if $L_\delta>0$. If
$L_\delta>\ln1.02$, D-tan's perplexity exceeds MM's by more
than 2\% relative to MM. The combined statements
that may be made from these findings were also fixed
in advance. Intervals are 95\%
paired-document bootstrap percentile intervals with
10,000 resamples; they are per comparison and not
adjusted for multiplicity. All 200 documents were finite
in every arm, and no finding lies within the
numerical-resolution tolerance of its threshold.

\begin{table}[H]
\centering
\caption{Frozen D-tan versus Mamba Modulation (MM) in its
32K deployment configuration on 200 held-out 32K-token
SEC Form 10-K windows from 2026. Short-context
change is MM's relative perplexity change over the first
2,048 tokens against its own unmodified model; D-tan's
change is exactly zero (bitwise identical logits) for
both models. The full-window and post-activation columns
report $100[\exp(\delta)-1]$ in percent for the respective
NLL differences $\delta_{32}$ and $\delta_{\rm post}$.
MM is the denominator in both columns. Negative values favour D-tan. Brackets are
paired-document bootstrap 95\% confidence intervals.
The Mamba-1 MM configuration comes from one seeded
calibration run whose objective had not stabilized by
its final iteration (see text).}
\label{tab:dtan_c5_primary}
\small
\setlength{\tabcolsep}{2.5pt}
\begin{tabular}{@{}lccc l@{}}
\toprule
Model
& \shortstack{MM short-context\\change (95\% CI)}
& \shortstack{Full 32K\\(95\% CI)}
& \shortstack{After $L_0$\\(95\% CI)}
& Interpretation \\
\midrule
\shortstack[l]{Mamba-2 370M\\($L_0=8{,}192$)}
& \shortstack{$+3.38\%$\\$[+3.23,+3.53]$}
& \shortstack{$+78.1\%$\\$[+74.1,+82.6]$}
& \shortstack{$+99.2\%$\\$[+94.0,+104.9]$}
& \shortstack[l]{MM: established $\geq$1\%\\
cost at 2K; MM lower than\\
D-tan after $L_0$ (by $>$2\%)} \\
\addlinespace[3pt]
\shortstack[l]{Mamba-1 370M\\($L_0=2{,}048$)}
& \shortstack{$+566.7\%$\\$[+555.1,+578.5]$}
& \shortstack{$-69.0\%$\\$[-69.5,-68.6]$}
& \shortstack{$-67.5\%$\\$[-68.0,-67.0]$}
& \shortstack[l]{MM: established $\geq$1\%\\
cost at 2K; D-tan lower\\
than MM after $L_0$} \\
\midrule
\multicolumn{5}{@{}l}{\emph{Perplexity (base / D-tan / MM)}} \\
\addlinespace[2pt]
& \multicolumn{2}{c}{First 2,048 tokens}
& \multicolumn{2}{c}{Full 32K window} \\
\cmidrule(lr){2-3}\cmidrule(l){4-5}
Mamba-2 370M
& \multicolumn{2}{c}{4.42 / 4.42 / 4.57}
& \multicolumn{2}{c}{25.41 / 15.46 / 8.68} \\
Mamba-1 370M
& \multicolumn{2}{c}{4.33 / 4.33 / 28.88}
& \multicolumn{2}{c}{32.55 / 12.32 / 39.75} \\
\bottomrule
\end{tabular}
\end{table}

\paragraph{Short context}
D-tan leaves predictions on inputs of up to 2,048 tokens
bitwise unchanged for both models, by construction and as
verified on all 200 documents. For Mamba-2, its
prefix-preservation guarantee extends to $L_0=8{,}192$;
identity through this position was verified within all
200 full-length 32K windows. MM's 32K deployment configuration
has an established short-context cost of at least 1\% for
both models (Table~\ref{tab:dtan_c5_primary}).

\paragraph{Long context: Mamba-2 370M}
MM has lower perplexity than D-tan over the full window
and after activation, with a demonstrated advantage of
more than 2\% in both ranges. MM already lowers Mamba-2
perplexity over targets 2--8,192 of the 32K windows
($-21.5\%$ against its own unmodified model), where D-tan
is inactive by design. The prespecified combined statement
is: \emph{``Trade-off: MM has lower perplexity after
activation; D-tan avoids MM's established short-context
cost.''}

\begin{figure}[t]
\centering
\includegraphics[width=\linewidth]{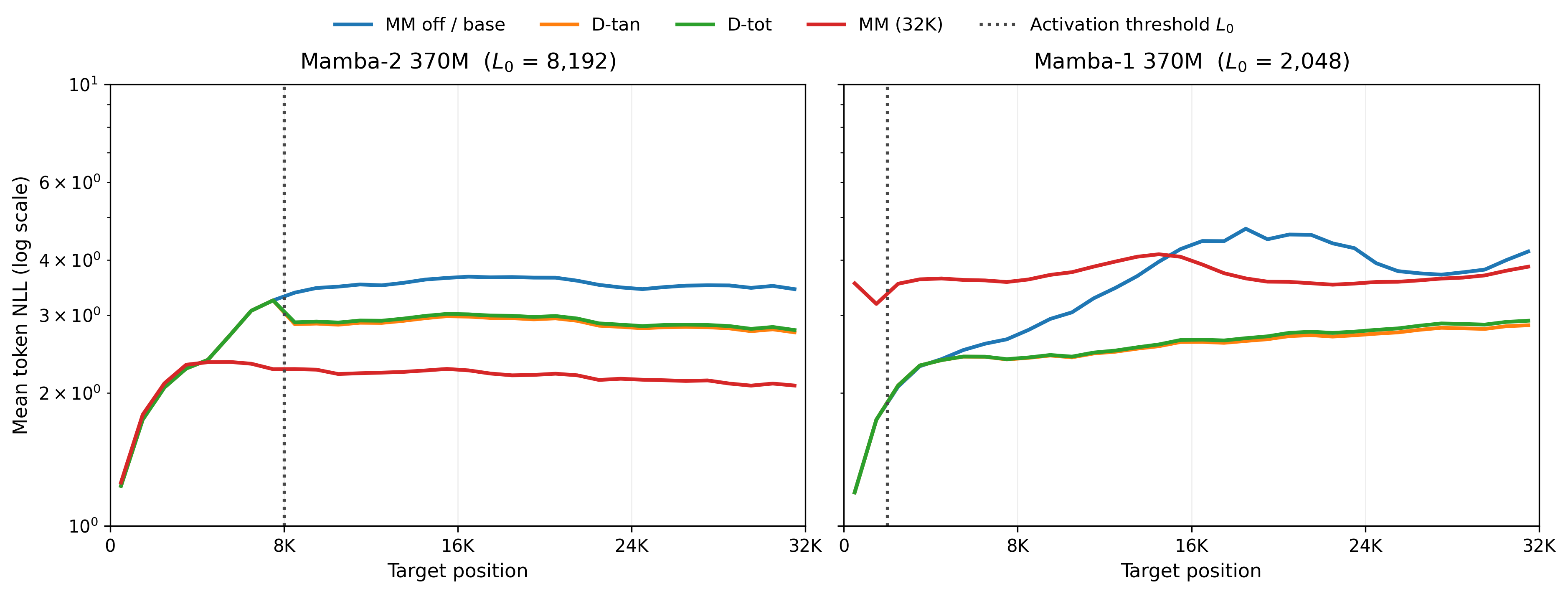}
\caption{Mean per-token NLL (log scale) in 1,024-position
bins over the first 32,768 tokens of 200 held-out SEC
Form 10-K windows from 2026, for Mamba-2 370M (left) and
Mamba-1 370M (right). The dotted line marks D-tan's
activation threshold $L_0$. D-tan and D-tot coincide with
the unmodified model up to $L_0$. The unmodified model is
hidden under MM's disabled path, which matches it within
$2.1\times10^{-5}$ nats per document. MM is shown in its
32K deployment configuration. The bins are descriptive and
do not replace the prespecified region-level analysis.}
\label{fig:dtan_c5_bins}
\end{figure}

\paragraph{Long context: Mamba-1 370M}
D-tan has lower perplexity than MM over the full window
and after activation. The prespecified combined statement
is: \emph{``After activation, D-tan is superior to MM,
while preserving short-context predictions; MM shows an
established short-context cost.''} This statement concerns
the evaluated MM configuration. That configuration comes
from one seeded run of MM's calibration procedure, whose
objective had not stabilized by the final iteration. After
falling from 83.43 at iteration 0 to 26.25 at iteration 1,
calibration-sample perplexity fluctuated between 22.3 and
38.2, and the deployed final iterate, which is what the
released procedure returns, scored 32.14, 44\% above the
best recorded iterate (22.30). A read-only audit found no
implementation or configuration error, and the
run-to-run variability of MM's calibration is unknown.
The Mamba-1 result is therefore a comparison with this
prespecified configuration, not with the best result MM's
rescaling could achieve. Over the full 32K window, this MM
configuration is also worse than the unmodified Mamba-1
model ($+22.1\%$, 95\% CI [$+12.3\%$, $+32.3\%$]): it
raises perplexity over targets 2,049--16,384 ($+117.1\%$)
and lowers it only beyond 16K ($-40.3\%$;
Figure~\ref{fig:dtan_c5_bins}). On four
WikiText-103 development windows, the same configuration
had improved on the unmodified model at 32K (mean NLL
6.716 to 4.240). A possible explanation is that the
unmodified Mamba-1 model degrades far less at 32K on SEC
filings (perplexity 32.6) than on those development
windows, so that MM's rescaling cost at shorter positions
outweighs its long-range benefit; our experiments do not
test this explanation.

The two models support different prespecified combined
statements, so no single comparative conclusion
establishes an overall advantage of either D-tan or MM
across both architectures. Both models share the findings
that D-tan preserves the prefix and improves on the
unmodified model at 32K.

\paragraph{Length-matched MM}
As a secondary analysis, MM was also calibrated at 2K and
evaluated on the first 2,048 tokens. This reduces, but
does not remove, its short-context cost: $+2.36\%$
[$+2.26$, $+2.47$] for Mamba-2 and $+7.87\%$
[$+7.72$, $+8.02$] for Mamba-1. This variant requires the
input length to be known in advance and one configuration
per length. Switching MM off for short inputs is another
length-aware option, which we did not evaluate.

\paragraph{Ablation: tangent versus total step}
To assess the contribution of the tangent criterion, the
total-step cap D-tot replaces the normalized tangent step
$b_i^{(k)}$ in \eqref{eq:dtan_real_ab} with the normalized
total step $b_{{\rm tot},i}^{(k)}=h_k\|y_i^{(k)}\|_2/
\|z_i^{(k)}\|_2$ in the gate \eqref{eq:dtan_real_gate}.
For D-tot, the layer-wise thresholds are calibrated
separately as the $q=0.95$ quantiles of the normalized
total-step magnitudes, as in \eqref{eq:dtan_threshold},
using the same calibration windows and positions as D-tan.
Thus the quantile, the calibration data, and the activation
threshold $L_0$ are matched, but the numerical cap
thresholds need not be equal. Because equal quantiles need not give
equal intervention strength, the realised strength was
recorded: the clip fractions after $L_0$ differ by at most
0.3 percentage points and the mean gates by at most 0.002
(Table~\ref{tab:dtan_c5_dtot}). At this nearly matched
strength, D-tan has lower perplexity than D-tot for both
models, by 2.5--3.0\% over the full window and by
3.2--3.3\% after activation; both arms are bitwise
identical to the unmodified model on short inputs. In a
post hoc descriptive check, D-tan also has lower perplexity
than D-tot over the full window on every one of the 200
documents for both models. The
difference is small compared with either arm's gain over
the unmodified model ($-37.6\%$ to $-62.1\%$ over 32K).
The tangent criterion therefore gives a modest but
consistent improvement over capping the whole update for
these two checkpoints; it does not establish that tangent
capping is superior under every calibration or
strength-matching procedure.

\begin{table}[H]
\centering
\caption{Ablation of the tangent criterion (secondary analysis).
D-tot caps the normalized total step instead of its
tangent component, with the same activation threshold,
quantile, and calibration windows as D-tan. Entries are
relative perplexity differences of D-tan against D-tot,
$100[\exp(\Delta)-1]$, with paired-document bootstrap
95\% confidence intervals; negative values favour D-tan.
Clip fractions and mean gates are token-weighted over
layers and positions after $L_0$ on the 32K windows.}
\label{tab:dtan_c5_dtot}
\small
\setlength{\tabcolsep}{3pt}
\begin{tabular}{lcccc}
\toprule
Model & \shortstack{D-tan $-$ D-tot,\\32K (95\% CI)}
& \shortstack{D-tan $-$ D-tot,\\after $L_0$ (95\% CI)}
& \shortstack{Clip fraction\\D-tan / D-tot}
& \shortstack{Mean gate\\D-tan / D-tot} \\
\midrule
Mamba-2 370M & $-2.51\%\;[-2.60,-2.43]$
& $-3.34\%\;[-3.45,-3.23]$ & 0.1136 / 0.1153 & 0.9743 / 0.9751 \\
Mamba-1 370M & $-2.95\%\;[-3.09,-2.82]$
& $-3.15\%\;[-3.29,-3.00]$ & 0.1212 / 0.1186 & 0.9638 / 0.9653 \\
\bottomrule
\end{tabular}
\end{table}

\paragraph{Cost, sensitivity, and scope}
D-tan required no new calibration for this comparison; its thresholds
come from the earlier one-time, forward-only calibration
on 64 WikiText-103 windows of 2,048 tokens per checkpoint,
which needs no target-length data. MM's 32K calibration
took 1.29 (Mamba-2) and 1.17 (Mamba-1) V100 GPU-hours and
requires calibration data at the target length, repeated
for each target length. In the instrumented implementation,
the median evaluation time per 32K window relative to the
unmodified model was $1.14\times$ and $1.06\times$ for
D-tan and $1.00\times$ and $0.91\times$ for MM (Mamba-2
and Mamba-1, respectively); MM's Mamba-1 timings use its
own official code path, so they are not directly comparable
with ours. No finding changes under an SIC major-group
cluster bootstrap or when any of the five largest industry
groups is left out. D-tan's 32K improvements over the
unmodified models reproduce the results obtained on the
same documents in the Mamba-2 confirmation ($-39.17\%$
for Mamba-2 and $-62.14\%$ for Mamba-1). Because this study
reuses those documents, these comparisons
serve as an additional method comparison rather than an
independent confirmation of D-tan. These results cover two
370M checkpoints, one domain, one external baseline, and
the configurations described. MambaExtend, the D-tan +
MM combination, intermediate evaluation lengths, DeciMamba,
and RRI were not run. D-tan's prefix guarantee extends to
$L_0$, not beyond, and the Mamba-2 threshold
$L_0=8{,}192$ is a fixed prespecified value rather than a
verified pretraining length.

\subsection{Associative Retrieval on Held-Out Documents}
\label{subsec:t1_binding}

Lower perplexity does not by itself show that a model can retrieve a
specific association from a long context. We therefore tested
retrieval directly. Each prompt contains five distinct name--value
pairs inserted into a document, and the model is asked to complete a
repeated name. The primary measure, R5, is the percentage of prompts
for which the correct single-token value ranks strictly above the
other four inserted values, so uniform choice gives 20\%. Eligibility
was decided on development documents, after one revision of the prompt
format. Mamba-1 370M scored 30.0\% at 2K, below the prespecified 40\%
threshold, so only Mamba-2 370M advanced to the held-out evaluation.

The held-out evaluation uses 100 Federal Register documents from 2026,
with three target depths (0.1, 0.5, and 0.9) at each of four lengths.
The two primary comparisons are between D-tan and the unmodified model
at 16K and 32K. We average the paired R5 differences across depths
within each document and obtain 95\% percentile intervals from 10,000
bootstrap resamples of the documents. Table~\ref{tab:t1_retrieval}
reports the results.

\begin{table}[H]
\centering
\caption{Associative retrieval with Mamba-2 370M on 100 held-out
Federal Register documents from 2026 (300 prompts per length).
Entries are percentages, and higher is better. R5: the correct value
ranks above the other four inserted values (uniform choice gives
20\%). Exact answer: the generated answer is correct. Valid format:
the generated answer has the required form. MM is calibrated at 32K,
and its scales are applied throughout decoding. At 2K and 8K, D-tan is
inactive and its results are identical to those of the unmodified
model (Base).}
\label{tab:t1_retrieval}
\small
\setlength{\tabcolsep}{4.5pt}
\begin{tabular}{@{}l ccc ccc ccc@{}}
\toprule
& \multicolumn{3}{c}{R5} & \multicolumn{3}{c}{Exact answer} & \multicolumn{3}{c}{Valid format} \\
\cmidrule(lr){2-4}\cmidrule(lr){5-7}\cmidrule(l){8-10}
Length & Base & D-tan & MM & Base & D-tan & MM & Base & D-tan & MM \\
\midrule
2K  & 54.7 & 54.7 & 30.0 & 51.3 & 51.3 & 25.3 & 94.7 & 94.7 & 81.3 \\
8K  & 25.7 & 25.7 & 26.0 & 0.3 & 0.3 & 17.0 & 0.7 & 0.7 & 37.7 \\
16K & 22.3 & 24.3 & 15.0 & 0.0 & 0.0 & 2.3 & 0.0 & 0.3 & 24.7 \\
32K & 21.3 & 20.0 & 11.0 & 0.0 & 0.0 & 0.0 & 0.0 & 0.7 & 13.7 \\
\bottomrule
\end{tabular}
\end{table}

No improvement over the unmodified model was established. The R5
difference is $+2.0$ percentage points at 16K (95\% CI $[-4.3,8.7]$)
and $-1.3$ points at 32K (95\% CI $[-7.0,4.7]$). Only the 16K interval
satisfies the prespecified non-inferiority margin of $-5$ points. The
unmodified model's R5 had already fallen from 54.7\% at 2K to 25.7\%
at 8K, where D-tan is inactive, and both models scored close to
uniform choice at 16K and 32K. These lengths therefore leave little
retrieval accuracy for the intervention to preserve.

The comparison with MM is mixed. At 2K, MM lowers R5 to 30.0\% with
its 32K calibration and to 39.0\% with a 2K calibration, whereas D-tan
leaves the unmodified model's 54.7\% unchanged. D-tan exceeds the
32K-calibrated MM on R5 by 9.3 points at 16K (95\% CI $[3.3,15.7]$)
and by 9.0 points at 32K (95\% CI $[3.7,14.7]$), but the difference is
inconclusive at both lengths when five absent values are added to the
candidates. In contrast, MM generates more exact answers at 8K and
16K, and more answers in a valid format at 8K, 16K, and 32K. Since R5
is near or below uniform choice for all methods at 16K and 32K, the
higher R5 of D-tan relative to MM does not establish effective
long-context retrieval.

\subsection{Implementation and Reproducibility}
\label{subsec:exp_reproducibility}

D-tan uses the pretrained Mamba parameters and applies
its per-token gate to the output of the complete Mamba
mixing branch, without retraining or modifying the
selective scan. Each checkpoint uses its own fixed
layer-wise thresholds, calibrated on separate short-context
data. Beyond the protected prefix, the gates are computed
from the controlled model's own residual-stream trajectory
and mixing-branch outputs.

Before the held-out evaluations, we performed several
implementation checks on separate validation data.
Setting $L_0=0$ reproduces the corresponding non-delayed
tangent cap (X-tan), with bitwise-identical gates and
logits, whereas setting $L_0$ at or beyond the evaluated
sequence length reproduces the uncapped model. We also
verified that the gates satisfy the prescribed tangent-step
capping rule and that full-vocabulary prefix logits match
the uncapped model on the same numerical execution path.
For the Mamba-2 confirmation, additional checks verified deterministic execution,
reproduction of earlier validation results, 32K inference
feasibility, and finite losses. All applicable checks passed.

The two confirmatory evaluations used FP32
computation on NVIDIA V100 GPUs.
The D-tan implementation, calibration procedure,
checkpoint revisions, and data-selection procedures
were fixed before the respective held-out evaluations.
In the Mamba-2 confirmation, the previously frozen D-tan implementation
was retained, with the prespecified $L_0=8{,}192$
activation threshold for the primary Mamba-2 evaluation.
The additional corpus-processing and evaluation code
was committed before the held-out SEC 2026 evaluation.
Code and calibration hashes, dataset selection records,
and evaluation configurations were recorded for
reproducibility. No method tuning was performed on
either held-out corpus.

\FloatBarrier

\section{Discussion and Conclusion}
\label{sec:discussion}

\paragraph{Theory and its scope}
Theorem~\ref{thm:context_alignment} distinguishes two ways in which
a tangent step affects alignment with a token's preceding context.
For a fixed input and context, a symmetric positive-semidefinite
interaction matrix, and an admissible step size, the alignment
score in part~(i) is nondecreasing in the gate whenever the score
is defined. Individual token interactions may have either sign.
The step-size constant is sharp for monotonicity over the full
gate interval (Remark~\ref{rem:step_size_sharp}). For arbitrary
interaction matrices, part~(ii) bounds the magnitude of the
change in a separate Euclidean alignment score. The context
changes across layers, so neither result orders alignment scores
along an entire trajectory.

The one-layer simulations illustrate why context alignment and
first-token attraction require separate analysis. A token can
become more closely aligned with its weighted context even as
its squared cosine with the first token decreases. The exact
two-token recurrence and the direct and multi-hop bounds
characterize how first-token attraction depends on depth, position,
sequence length, state decay, and interaction strength. The
attraction guarantees in Proposition~\ref{prop:finite_sequence}
and Theorems~\ref{thm:multihop_attraction} and~\ref{thm:dtan_surrogate}
require positive interactions on the sign-adjusted initial cone
and additional step-size and parameter conditions. Under the
stated conditions along the gated trajectory, delayed capping
limits per-layer rotation while retaining a positive gate lower
bound and a conditional multi-hop attraction guarantee.
The simulations illustrate that the attraction and transport
bounds can be conservative. They do not establish that pretrained
models satisfy the surrogate assumptions.

\paragraph{From the surrogate to pretrained models}
The geometric bound in Theorem~\ref{thm:context_alignment}(ii)
provides a direct link to D-tan. In the residual stream, D-tan
caps the normalized tangent step beyond the protected prefix and
preserves the prefix exactly under the stated causal assumptions.
If the updated representation retains a sufficiently large positive
component along its original direction, the cap also bounds both
the rotation angle and the change in a fixed Euclidean context
score (Proposition~\ref{prop:dtan_real}). These guarantees require
neither first-token attraction nor monotone context alignment.

Our diagnostics show no clear first-token-specific geometric
alignment in the examined Mamba-1 and Mamba-2 checkpoints.
Nguyen et al.~\cite{nguyen2026first} report first-token
concentration and attention-sink behavior in Falcon-Mamba-7B.
The studies examine different models and measure distinct
properties. Concentrated interaction weights alone do not
establish geometric alignment or causal influence. Our results
therefore provide no basis for attributing D-tan's perplexity
gains to suppression of first-token attraction.

\paragraph{Observed behavior and remaining limitations}
In the Mamba-1 diagnostics, the fraction of updates
clipped by D-tan is higher toward the end of the sequence
than immediately after activation, indicating that more
realized tangent steps exceed the thresholds calibrated
from short-context data. The Mamba-2 position profiles further
show substantial reductions in negative log-likelihood
after the fixed 8K activation threshold, particularly
for the larger Mamba-2 checkpoints. However, their
uncapped baselines already exhibit substantial degradation
before 8K, where the primary intervention is inactive.
These observations characterize the intervention's behavior
but do not establish why it improves long-context perplexity.
The descriptive Mamba-2 comparison with activation at 2K suggests
that earlier intervention can mitigate some of the degradation
before 8K, but does not justify changing the prespecified
primary threshold. The Mamba-2 pretraining sequence lengths
remain unverified.

The confirmatory evidence spans two held-out text
domains: three Mamba-1 checkpoints on Federal Register 2025
documents and three Mamba-2 checkpoints on SEC Form
10-K filings from 2026, with an additional descriptive
Mamba-1 370M cross-domain anchor. These results support
D-tan's effectiveness across the evaluated architectures
and domains, but do not establish comparable performance
for every checkpoint on both domains or generalization
to other tasks. In particular, the retrieval test
(Section~\ref{subsec:t1_binding}) established no improvement over the
unmodified model at 16K or 32K. It covered one checkpoint and one task
format, and accuracy was already low at 8K, before D-tan becomes active.
In the Mamba-1 confirmation, D-tan incurs modest perplexity costs beyond the
protected prefix, with the Mamba-1 370M non-inferiority
result sensitive to the resampling unit. In the Mamba-2 confirmation, the
8K--16K transition window instead shows substantial
improvements over deteriorating baselines, so satisfying
the non-inferiority criterion does not establish negligible
intervention cost in an otherwise stable region.
The measured runtime increases for Mamba-2 are approximately
11\%, 6\%, and 3\% for 130M, 370M, and 1.3B, respectively,
in the instrumented, unfused implementation; overhead under
optimized implementations remains to be established.
Finally, in the descriptive comparison on the last 100
target positions for Mamba-1 1.4B, DeciMamba achieves
lower perplexity than D-tan.
In the prespecified comparison on the 370M checkpoints,
Mamba Modulation attains lower long-context perplexity than
D-tan on Mamba-2, although its 32K configuration changes
short-context predictions; on Mamba-1, D-tan has lower
perplexity, but this comparison concerns a single Mamba
Modulation calibration whose objective had not stabilized.
This comparison reuses the documents of the Mamba-2
confirmation, and the advantage
of tangent over total-step capping that it shows is modest
(2.5\%--3.0\% over 32K).

\paragraph{Future directions}
An important direction is to investigate the interaction
between D-tan and complementary length-extrapolation
methods. In particular, D-tan regulates residual-stream
updates, whereas DeciMamba and Mamba Modulation act within
the selective SSM layer, through token filtering and
spectral scaling of the state-transition matrices,
respectively. Their different
intervention points, and the trade-off observed in the comparison with Mamba Modulation,
motivate studying whether they can be combined
effectively, although complementary designs do not
necessarily imply additive improvements. Further work
should evaluate additional model configurations and text
domains, additional long-context tasks, and the
computational overhead of optimized or fused implementations.
It would also be useful to examine how the choice of
activation threshold relates to the checkpoints' training
context lengths and observed long-context behavior.
On the theoretical side, an important objective is to derive
sharper finite-depth bounds under weaker interaction
conditions and to better understand the relationship between
directional residual updates and long-context prediction.

\paragraph{Conclusion}
Our central result relates the size of a tangent step to a
token's alignment with its preceding context in a normalized
surrogate of Mamba. With the input and context held fixed,
we give conditions under which alignment is nondecreasing
in the gate. For arbitrary interaction matrices, we bound the
change in a separate Euclidean alignment score in terms of the
tangent-step magnitude. Under
separate assumptions, we quantify first-token attraction
through direct and multi-hop paths at finite depth.

This one-layer geometry motivates D-tan, a training-free
method that caps normalized tangent steps beyond a protected
prefix. D-tan preserved prefix logits and reduced 32K
perplexity relative to the unmodified model on all six
checkpoints in the two confirmatory studies. The comparison
with Mamba Modulation showed architecture-dependent trade-offs,
and tangent-step capping had a modest advantage over total-step
capping at nearly matched intervention strength. The separate
associative retrieval study on Mamba-2 370M established no gain
over the unmodified model at 16K or 32K. Whether controlling
directional updates improves the use of distant information
remains an open question.

\section*{Acknowledgment}
We thank the University of Kentucky Center for Computational Sciences and Information Technology Services Research Computing for their support and use of the Lipscomb Compute Cluster and associated research computing resources. We also acknowledge and thank those who created, cleaned, and curated the datasets used in this study.
This research is supported in part by the NSF under Grant IIS 2327113 and ITE 2433190, the NIH under Grant P30AG072946, and the National Artificial Intelligence Research Resource (NAIRR) Pilot NSF OAC 240219, and Jetstream2, Bridges2, and Neocortex 
resources.

\section*{Declaration of competing interest}
The authors declare no competing financial or personal interests that could have influenced the work reported in this article.

\section*{Data availability}
The datasets used in this study are publicly accessible:
WikiText-103 (threshold calibration), PG-19
(pretrained-model diagnostics), 2024 Federal Register
documents (earlier X-ang evaluation and selection of D-tan),
2025 Federal Register documents (Mamba-1 confirmation),
2026 Federal Register documents (associative retrieval),
and 2026 SEC Form 10-K filings (Mamba-2 confirmation and
comparison with Mamba Modulation). Mamba Modulation used the publicly distributed
calibration samples associated with the MambaExtend-based
implementation, following an adapted version of the authors'
calibration procedure as documented in
Section~\ref{subsec:exp_dtan_c5}.
The data-selection procedures are summarized in
Section~\ref{subsec:exp_protocol}.

\appendix

\numberwithin{equation}{section}
\numberwithin{figure}{section}
\numberwithin{table}{section}
\renewcommand{\theequation}{\Alph{section}.\arabic{equation}}
\renewcommand{\thefigure}{\Alph{section}.\arabic{figure}}
\renewcommand{\thetable}{\Alph{section}.\arabic{table}}

\section{Proofs of Finite-Depth Theoretical Results}
\label{app:finite_depth_proofs}

\subsection{Proof of Theorem~\ref{thm:context_alignment}}
\label{app:proof_context_alignment}

\begin{proof}
We omit the layer index $k$ and write $x=x_i$, $f=f_i$, $M=M_i$,
$x(g)=x_i(g)$, and $\tau=\langle x,f\rangle$.

\paragraph{Part (i)}
Let $y=S^{1/2}x\neq0$ and $G=S^{1/2}MS^{1/2}\succeq0$, with
orthonormal eigenvectors $e_\ell$ and eigenvalues
$\lambda_\ell\geq0$, and let $p_\ell=\langle y,e_\ell\rangle^2$.
For $t=hg\in[0,h]$, the vector before normalization in
\eqref{eq:context_gated_step} is
$x+tP_xf=(1-t\tau)x+tMSx$. Multiplying by $S^{1/2}$ gives
$q_t(G)y$, where $q_t(\lambda)=1+t(\lambda-\tau)$. Since
$\mathcal A_i$ is invariant to rescaling of its argument,
\begin{equation}
\label{eq:context_quotient}
\mathcal A_i\bigl(x(g)\bigr)
=\frac{\sum_\ell p_\ell\lambda_\ell\,q_t(\lambda_\ell)^2}
{\sum_\ell p_\ell\,q_t(\lambda_\ell)^2}.
\end{equation}
Because $h\tau\leq1$, we have $t\tau\leq1$ and therefore
$q_t(\lambda)\geq0$ for all $\lambda\geq0$. The denominator is
positive. Otherwise $q_t(\lambda_\ell)=0$ whenever $p_\ell>0$, which
requires $t\tau=1$ and $Gy=0$. The latter implies
$\|M^{1/2}Sx\|_2^2=y^\top Gy=0$, hence $f=MSx=0$ and $\tau=0$, a
contradiction. In particular, $x(g)^\top Sx(g)>0$.

Let $0\leq s<t\leq h$. For $\lambda>\mu\geq0$, direct expansion gives
\[
q_t(\lambda)q_s(\mu)-q_t(\mu)q_s(\lambda)
=(t-s)(\lambda-\mu)>0.
\]
Both products are nonnegative, so
$q_t(\lambda)^2q_s(\mu)^2>q_t(\mu)^2q_s(\lambda)^2$. Subtract the
quotient \eqref{eq:context_quotient} at $s$ from the quotient at $t$,
use the common denominator, and combine the terms with indices
$(\ell,j)$ and $(j,\ell)$. The numerator of the difference is
\[
\sum_{\lambda_\ell>\lambda_j}
p_\ell p_j(\lambda_\ell-\lambda_j)
\left[q_t(\lambda_\ell)^2q_s(\lambda_j)^2
-q_t(\lambda_j)^2q_s(\lambda_\ell)^2\right]\geq0,
\]
and it is positive if $p_\ell p_j>0$ for some
$\lambda_\ell>\lambda_j$. Taking $s=0$, $s=hg_1$, and $s=hg_2$ in turn
proves \eqref{eq:context_monotone} and the strictness statement.

\paragraph{Part (ii)}
Let $x'=x(g)$ and $b=hg\|P_xf\|_2$. Since $P_xf\perp x$, the angle
$\theta$ between $x$ and $x'$ satisfies $\tan\theta=b$, so
$\sin\theta=b/\sqrt{1+b^2}$. If $b=0$, the directions coincide
and the bound is immediate. Otherwise $x'x'^\top-xx^\top$ is symmetric
with zero trace, rank two, and squared Frobenius norm
$2(1-\langle x,x'\rangle^2)=2\sin^2\theta$. Its nonzero
eigenvalues are therefore $\pm\sin\theta$. With corresponding unit eigenvectors
$e_+$ and $e_-$,
\[
\begin{aligned}
\left|\mathcal Q_i(x')-\mathcal Q_i(x)\right|
&=\left|\operatorname{tr}\bigl(M(x'x'^\top-xx^\top)\bigr)\right|\\
&=\sin\theta\,\left|e_+^\top Me_+-e_-^\top Me_-\right|\\
&\leq\bigl[\lambda_{\max}(M)-\lambda_{\min}(M)\bigr]\sin\theta.
\end{aligned}
\]
This proves \eqref{eq:context_bounded_change}. The argument uses only
that $M$ is symmetric and that $\theta$ is the angle between two unit
vectors.
\end{proof}

\subsection{Proof of Proposition~\ref{prop:finite_two}}

\begin{proof}

Since $Sv=qv$, the two-token interaction coefficient satisfies
\[
w_{21}^{(k)}
=
\kappa_k(x_2^{(k)})^\top Sv
=
q\kappa_k c_k.
\]
Consequently, the two-token update becomes
\[
x_2^{(k+1)}
=
\mathcal N\left(
x_2^{(k)}
+
\bar{\beta}_k c_k
\bigl(v-c_kx_2^{(k)}\bigr)
\right),
\]
where $c_k=\langle x_2^{(k)},v\rangle$
and $\bar{\beta}_k=h_kq\kappa_k$.

For simplicity, write $x=x_2^{(k)}$, $c=c_k$, and $\beta=\bar{\beta}_k$. The vector before normalization is
\[
z
=
(1-\beta c^2)x+\beta c v.
\]

Decompose $x$ into components parallel
and orthogonal to $v$:
\[
x=cv+u,
\qquad
u=P_vx,
\qquad
\langle u,v\rangle=0.
\]
Since $\|x\|_2=1$, we have
$\|u\|_2^2=1-c^2$.

Substitution yields
\[
z
=
c\bigl(1+\beta(1-c^2)\bigr)v
+
(1-\beta c^2)u.
\]
Consequently, the parallel and orthogonal
components satisfy
\begin{align}
\langle z,v\rangle
&=
c\bigl(1+\beta(1-c^2)\bigr),
\\
P_vz
&=
(1-\beta c^2)u.
\end{align}

Because normalization scales both components
by the same positive factor,
\[
\frac{
\|P_vx_2^{(k+1)}\|_2^2
}{
\langle x_2^{(k+1)},v\rangle^2
}
=
\frac{
(1-\bar{\beta}_kc_k^2)^2(1-c_k^2)
}{
c_k^2
\bigl(1+\bar{\beta}_k(1-c_k^2)\bigr)^2
}.
\]
This gives the exact recurrence
\[
R_{k+1}
=
R_k
\left(
\frac{1-\bar{\beta}_k c_k^2}
{1+\bar{\beta}_k(1-c_k^2)}
\right)^2.
\]

Moreover,
\[
\langle z,v\rangle
=
c_k\bigl(1+\bar{\beta}_k(1-c_k^2)\bigr).
\]
Since $\bar{\beta}_k>0$, the multiplicative
factor is positive. Therefore,
$\operatorname{sign}(c_{k+1})
=\operatorname{sign}(c_k)$,
and the sign of the first-token
correlation is preserved.
To establish the two-sided bounds, define
\[
f(\beta,c)
=
\frac{1-\beta c^2}
{1+\beta(1-c^2)}.
\]
For $0<\beta\leq1$ and $0\leq c^2\leq1$,
we have
\[
f(\beta,c)-(1-\beta)
=
\frac{\beta^2(1-c^2)}
{1+\beta(1-c^2)}
\geq0.
\]
Similarly,
\[
\frac1{1+\beta}-f(\beta,c)
=
\frac{\beta^2c^2}
{(1+\beta)[1+\beta(1-c^2)]}
\geq0.
\]
Thus,
\[
1-\beta
\leq f(\beta,c)
\leq\frac1{1+\beta}.
\]

Since $R_{k+1}=R_k f(\beta,c_k)^2$,
we obtain
\[
(1-\bar{\beta}_k)^2R_k
\leq R_{k+1}
\leq
(1+\bar{\beta}_k)^{-2}R_k.
\]

Iterating the inequalities over
$k=0,\ldots,K-1$ establishes
\[
R_0\prod_{k=0}^{K-1}(1-\bar{\beta}_k)^2
\leq R_K
\leq
R_0\prod_{k=0}^{K-1}(1+\bar{\beta}_k)^{-2}.
\]

Let $s=\operatorname{sign}(c_0)$.
Since the sign is preserved,
$s c_K=|c_K|$.
Furthermore,
\[
\|x_2^{(K)}-sv\|_2^2
=
2(1-|c_K|)
\leq
\frac{1-c_K^2}{c_K^2}
=
R_K.
\]
Thus,
\[
\|x_2^{(K)}-sv\|_2
\leq
\sqrt{R_0}
\prod_{k=0}^{K-1}
(1+\bar{\beta}_k)^{-1}.
\]
If $\bar{\beta}_k\geq\bar{\beta}_{\min}>0$
for all $k$, then
\[
\|x_2^{(K)}-sv\|_2
\leq
\sqrt{R_0}
(1+\bar{\beta}_{\min})^{-K}.
\]
This completes the proof.
\end{proof}

\begin{corollary}[Sufficient depth for two-token alignment]
\label{cor:two_depth}
Assume the conditions of
Proposition~\ref{prop:finite_two}, with
$R_0>0$.
If $\bar{\beta}_k\geq\bar{\beta}_{\min}>0$
for all $k$, then, for
$0<\varepsilon<\sqrt{R_0}$,
a sufficient depth for achieving
$\|x_2^{(K)}-sv\|_2\leq\varepsilon$
is
\begin{equation}
\label{eq:two_depth_complexity}
K
\geq
\frac{\log(\sqrt{R_0}/\varepsilon)}
{\log(1+\bar{\beta}_{\min})}.
\end{equation}
\end{corollary}

\begin{proof}
Proposition~\ref{prop:finite_two} gives
\[
\|x_2^{(K)}-sv\|_2
\leq
\sqrt{R_0}
(1+\bar{\beta}_{\min})^{-K}.
\]
Solving
$\sqrt{R_0}(1+\bar{\beta}_{\min})^{-K}
\leq\varepsilon$
for $K$ gives the result.
\end{proof}

\subsection{Proof of Proposition~\ref{prop:finite_sequence}}
\label{app:proof_finite_sequence}

\begin{proof}
Let $y_i^{(k)}=s_i x_i^{(k)}$, where
$s_i$ is the sign of the initial
first-token correlation.
In particular, $y_1^{(k)}=v$.

We first establish positivity and
invariance of the initial conic hull
\[
\mathcal C_0
=\operatorname{cone}
\{y_1^{(0)},\ldots,y_L^{(0)}\}.
\]

\paragraph{Step 1: Positivity on the initial conic hull}

Let $y,y'\in\mathcal C_0$ be unit
vectors. Write
\[
y=\sum_a\alpha_a y_a^{(0)},
\qquad
y'=\sum_b\beta_b y_b^{(0)},
\]
where $\alpha_a,\beta_b\geq0$.
Since the generators and $y,y'$ have unit norm,
the triangle inequality gives
\[
1=\|y\|_2\leq\sum_a\alpha_a,
\qquad
1=\|y'\|_2\leq\sum_b\beta_b.
\]
Therefore,
\[
\begin{aligned}
y^\top S^{(k)}y'
&=\sum_{a,b}\alpha_a\beta_b
(y_a^{(0)})^\top
S^{(k)}y_b^{(0)}\\
&\geq
\mu_{\mathcal C,k}
\left(\sum_a\alpha_a\right)
\left(\sum_b\beta_b\right)\\
&\geq\mu_{\mathcal C,k}>0.
\end{aligned}
\]

Every initial generator also has
positive correlation with $v$.
Hence every nonzero vector in
$\mathcal C_0$ has positive
correlation with $v$.

\paragraph{Step 2: Invariance and
stochastic projective representation}

Suppose the sign-adjusted
representations at layer $k$
belong to
$\mathcal C_0\cap\mathbb S^{D-1}$.
Define the sign-adjusted
interaction weights
\[
\widehat w_{ij}^{(k)}
=
(y_i^{(k)})^\top
S^{(k)}y_j^{(k)}
\Delta_j^{(k)}
\exp\left(
-a_k\sum_{r=j+1}^{i}
\Delta_r^{(k)}
\right).
\]

Since $x_i^{(k)}=s_i y_i^{(k)}$,
the original selective coefficients satisfy
\[
w_{ij}^{(k)}
=s_is_j\widehat w_{ij}^{(k)}.
\]
Using $P_{x_i^{(k)}}=P_{y_i^{(k)}}$
and the oddness of normalization, the
sign-adjusted update becomes
\[
y_i^{(k+1)}
=
\mathcal N\left(
y_i^{(k)}
+h_kP_{y_i^{(k)}}
\sum_{j<i}\widehat w_{ij}^{(k)}
y_j^{(k)}
\right).
\]
By Step 1 and the parameter bounds,
\[
\widehat w_{ij}^{(k)}>0,
\qquad
\sum_{j<i}\widehat w_{ij}^{(k)}
\leq W.
\]
Also,
\[
\widehat w_{i1}^{(k)}
\geq\omega_{\mathcal C,k}.
\]

Let $z_i^{(k)}$ be the vector
before normalization. Then
\[
z_i^{(k)}
=
\eta_i^{(k)}y_i^{(k)}
+h_k\sum_{j<i}
\widehat w_{ij}^{(k)}y_j^{(k)},
\]
where
\[
\eta_i^{(k)}
=
1-h_k\sum_{j<i}
\widehat w_{ij}^{(k)}
\langle y_i^{(k)},y_j^{(k)}\rangle.
\]

Since
$\langle y_i^{(k)},y_j^{(k)}\rangle
\leq1$, we obtain
\[
\eta_i^{(k)}
\geq1-h_kW\geq0.
\]
Thus $z_i^{(k)}$ is a nonnegative
combination of vectors in $\mathcal C_0$.
For $i\geq2$, at least one preceding-token
coefficient is strictly positive, since
$h_k>0$ and $\widehat w_{i1}^{(k)}>0$.
As every nonzero vector in $\mathcal C_0$
has positive correlation with $v$, we have
$\langle z_i^{(k)},v\rangle>0$.
For $i=1$, $z_1^{(k)}=v$.
Hence normalization is well defined and
\[
y_i^{(k+1)}
=\frac{z_i^{(k)}}{\|z_i^{(k)}\|_2}
\in\mathcal C_0\cap\mathbb S^{D-1}.
\]
Define
\[
c_i^{(k)}
=\langle y_i^{(k)},v\rangle,
\qquad
u_i^{(k)}
=\frac{P_vy_i^{(k)}}{c_i^{(k)}}.
\]
Let
\[
D_i^{(k)}
=\langle z_i^{(k)},v\rangle>0.
\]

The projective update is
\[
u_i^{(k+1)}
=
\sum_{j=1}^{i}T_{ij}^{(k)}
u_j^{(k)},
\]
where
\[
T_{ij}^{(k)}=
\begin{cases}
\displaystyle
\frac{h_k\widehat w_{ij}^{(k)}
c_j^{(k)}}{D_i^{(k)}},
&j<i,\\[6pt]
\displaystyle
\frac{\eta_i^{(k)}c_i^{(k)}}
{D_i^{(k)}},
&j=i,\\[6pt]
0,&j>i.
\end{cases}
\]
The first row is $(1,0,\ldots,0)$.
Every entry is nonnegative, and
every row sums to one.

Indeed,
\[
D_i^{(k)}
=
\eta_i^{(k)}c_i^{(k)}
+
h_k\sum_{j<i}
\widehat w_{ij}^{(k)}c_j^{(k)}.
\]
Hence
\[
\sum_{j=1}^{i}T_{ij}^{(k)}=1.
\]
Together with the nonnegativity of its entries,
this establishes that $T^{(k)}$ is a
lower-triangular row-stochastic matrix.

\paragraph{Step 3: Finite-depth
contraction}

The tangent component of the
pre-normalization update is
orthogonal to $y_i^{(k)}$.
Consequently,
\[
\begin{aligned}
\|z_i^{(k)}\|_2^2
&=1+h_k^2
\left\|
P_{y_i^{(k)}}
\sum_{j<i}
\widehat w_{ij}^{(k)}y_j^{(k)}
\right\|_2^2\\
&\leq1+h_k^2W^2.
\end{aligned}
\]
It follows that
\[
0<D_i^{(k)}
\leq\sqrt{1+h_k^2W^2}
\leq1+h_kW.
\]

Since $c_1^{(k)}=1$,
\[
T_{i1}^{(k)}
=
\frac{h_k\widehat w_{i1}^{(k)}}
{D_i^{(k)}}
\geq
\frac{h_k\omega_{\mathcal C,k}}
{1+h_kW}
=\gamma_k.
\]

Writing
$E_k=\max_{i\geq2}\|u_i^{(k)}\|_2$
and using $u_1^{(k)}=0$, we obtain
\[
\begin{aligned}
\|u_i^{(k+1)}\|_2
&\leq
\sum_{j=2}^{i}
T_{ij}^{(k)}\|u_j^{(k)}\|_2\\
&\leq(1-T_{i1}^{(k)})E_k\\
&\leq(1-\gamma_k)E_k.
\end{aligned}
\]
Therefore,
\[
E_{k+1}\leq(1-\gamma_k)E_k.
\]
Induction gives
\[
E_K\leq E_0
\prod_{k=0}^{K-1}(1-\gamma_k).
\]

\paragraph{Step 4: Euclidean
and spectral bounds}

Since
\[
y_i^{(K)}
=
\frac{v+u_i^{(K)}}
{\sqrt{1+\|u_i^{(K)}\|_2^2}},
\]
we have
\[
\|x_i^{(K)}-s_iv\|_2^2
=
2\left(
1-\frac{1}
{\sqrt{1+\|u_i^{(K)}\|_2^2}}
\right)
\leq\|u_i^{(K)}\|_2^2.
\]
This proves the stated
Euclidean-distance estimate.

Finally, $vs^\top$ has rank one.
The Eckart--Young--Mirsky theorem
therefore gives
\[
\begin{aligned}
\sum_{r=2}^{\min\{D,L\}}
\sigma_r^2(X^{(K)})
&\leq\|X^{(K)}-vs^\top\|_F^2\\
&\leq(L-1)E_K^2\\
&\leq(L-1)E_0^2
\prod_{k=0}^{K-1}(1-\gamma_k)^2.
\end{aligned}
\]

If $h_k=h>0$ and
$\mu_{\mathcal C,k}\geq
\underline\mu_{\mathcal C}>0$
uniformly over $k$, then
\[
\gamma_k\geq\underline\gamma
:=
\frac{
h\underline\mu_{\mathcal C}\Delta_{\min}
\exp(-a_{\max}\Delta_{\max}(L-1))
}{
1+hW
}>0.
\]
Consequently,
\[
E_K\leq E_0(1-\underline\gamma)^K,
\]
and the corresponding Euclidean and
spectral bounds follow.
This completes the proof.
\end{proof}

\subsection{Sufficient Conditions for Positive Interactions in Proposition~\ref{prop:finite_sequence}}
\label{app:round_cone}

The following corollary gives a condition that is easier to check than
positivity on every pair of initial tokens.

\begin{corollary}[Round-cone sufficient condition]
\label{corollary:round-cone}
Suppose $\|S^{(k)}\|_2\leq B$ and $v^\top S^{(k)}v\geq q_*>0$ for every relevant layer. If
\[
q_*>
2\sqrt{B^2-q_*^2}\,E_0
+BE_0^2,
\]
then the positive-interaction condition of Proposition~\ref{prop:finite_sequence}
holds, with 
\[
\mu_{\mathcal C,k}
\geq
\frac{
q_*-2\sqrt{B^2-q_*^2}E_0
-BE_0^2
}{
1+E_0^2
}>0.
\]
\end{corollary}

\begin{proof}
Write
$q_k=v^\top S^{(k)}v\geq q_*$.
Since $\|S^{(k)}\|_2\leq B$,
\[
\begin{aligned}
\|P_vS^{(k)}v\|_2^2
&=\|S^{(k)}v\|_2^2-q_k^2\\
&\leq B^2-q_*^2.
\end{aligned}
\]
Similarly,
\[
\|P_v(S^{(k)})^\top v\|_2
\leq\sqrt{B^2-q_*^2}.
\]

For the sign-adjusted initial tokens,
write
\[
y_a^{(0)}
=\frac{v+u_a}{\sqrt{1+\|u_a\|_2^2}},
\qquad
\|u_a\|_2\leq E_0,\quad u_a\perp v.
\]
For any ordered pair $(a,b)$,
\[
\begin{aligned}
&(v+u_a)^\top S^{(k)}(v+u_b)\\
&=q_k+u_a^\top S^{(k)}v
+v^\top S^{(k)}u_b
+u_a^\top S^{(k)}u_b\\
&\geq q_*
-2\sqrt{B^2-q_*^2}E_0
-BE_0^2.
\end{aligned}
\]
The assumed condition makes
this lower bound positive.
Since
\[
\sqrt{1+\|u_a\|_2^2}
\sqrt{1+\|u_b\|_2^2}
\leq1+E_0^2,
\]
we obtain
\[
(y_a^{(0)})^\top S^{(k)}y_b^{(0)}
\geq
\frac{
q_*-2\sqrt{B^2-q_*^2}E_0
-BE_0^2
}{1+E_0^2}>0.
\]
Taking the minimum over all
ordered pairs proves the claim.
\end{proof}

When $q_*=B$, the round-cone condition
reduces to $E_0<1$, corresponding to a
double cone with a half-angle of
$45^\circ$ around the first-token
direction. Beyond round cones, if $S^{(k)}=\sigma_k I_D$ with $\sigma_k\geq\sigma>0$, then any initial configuration whose sign-adjusted token representations have strictly positive pairwise inner products satisfies the positive-interaction condition, since
\[
\mu_{\mathcal C,k}
=
\sigma_k\min_{a,b}
\langle\tilde x_a^{(0)},\tilde x_b^{(0)}\rangle
>0.
\]
Such configurations may include tokens nearly orthogonal to the first-token direction.

\begin{remark}[Interaction-dependent attraction region]
The finite-depth attraction guarantee does not
require all tokens to lie within a narrow round
cone around the first-token direction.
Instead, it suffices that the layer-dependent interaction forms are uniformly positive on pairs of unit-norm vectors in the cone generated by the sign-adjusted initial representations.
Together with the admissible step-size condition,
this ensures cone invariance and yields a
contracting stochastic representation in
projective coordinates. The round-cone condition
in Corollary~\ref{corollary:round-cone}
provides a conservative sufficient criterion,
but the guarantee does not extend to arbitrary
initial configurations. By causality, the same
guarantee applies to any initial prefix satisfying
the positive-interaction condition, with the
corresponding constants evaluated for that prefix,
regardless of whether subsequent tokens violate it.
\end{remark}

\subsection{A Signed-Interaction Relaxation of Proposition~\ref{prop:finite_sequence}}
\label{app:signed_relaxation}

\begin{remark}[Allowing some negative interactions]
\label{rem:signed_relaxation}
Pairwise positivity can be relaxed. First-token attraction persists
if, at each layer and for each downstream token, the first-token
coefficient exceeds twice the total negative mass of the other
projective coefficients, including the diagonal term, as stated in
Proposition~\ref{prop:signed_relaxation}. Individual interactions may
then be negative. This condition is imposed along the trajectory and
becomes restrictive when the direct influence of the first token is
weak, for example at distant positions under positive state decay.
\end{remark}

\begin{proposition}[First-token attraction with some negative interactions]
\label{prop:signed_relaxation}
Consider the dynamics \eqref{eq:finite_depth_update} with
$\langle x_i^{(0)},v\rangle\neq0$ for all $i$, and let $s_i$ be the sign
of $\langle x_i^{(0)},v\rangle$. In this subsection, $c_i^{(k)}$ denotes
the sign-adjusted correlation $s_i\langle x_i^{(k)},v\rangle$. At a layer
where $c_i^{(k)}>0$ for all $i$, define
\[
\zeta_{ii}^{(k)}=\bigl(1-h_k\langle x_i^{(k)},f_i^{(k)}\rangle\bigr)c_i^{(k)},
\qquad
\zeta_{ij}^{(k)}=h_ks_is_jw_{ij}^{(k)}c_j^{(k)}\quad(j<i),
\]
and define the row sum and negative mass by
\[
\Gamma_i^{(k)}=\sum_{j\leq i}\zeta_{ij}^{(k)},\qquad
n_i^{(k)}=\sum_{j=2}^{i}\max\{0,-\zeta_{ij}^{(k)}\}.
\]
Suppose that
\begin{equation}
\label{eq:signed_condition}
\zeta_{i1}^{(k)}>2n_i^{(k)},\qquad i=2,\ldots,L,
\end{equation}
holds at every layer $k=0,\ldots,K-1$. Then the initial signs are
preserved at every layer, and
\[
E_K\leq E_0\prod_{k=0}^{K-1}(1-\rho_k),
\qquad
\rho_k=\min_{2\leq i\leq L}
\frac{\zeta_{i1}^{(k)}-2n_i^{(k)}}{\Gamma_i^{(k)}}\in(0,1].
\]
\end{proposition}

\begin{proof}
We omit the layer index and mark quantities at the next layer by a
superscript $+$. Since
$\sum_{j=2}^{i}|\zeta_{ij}|=\sum_{j=2}^{i}\zeta_{ij}+2n_i$,
\[
\Gamma_i=\zeta_{i1}-2n_i+\sum_{j=2}^{i}|\zeta_{ij}|
\geq\zeta_{i1}-2n_i>0 .
\]
The sign-adjusted token before normalization is
$(1-h\langle x_i,f_i\rangle)s_ix_i+h\sum_{j<i}s_is_jw_{ij}(s_jx_j)$.
Its inner product with $v$ is $\Gamma_i$, so $c_i^+$ has the sign of
$\Gamma_i$ and is positive. Let $u_i=P_v(s_ix_i)/c_i$, so that
$\|u_i\|_2=\|P_vx_i\|_2/|\langle x_i,v\rangle|$ and $u_1=0$.
Normalization cancels in this ratio, and
\[
u_i^+=\frac{1}{\Gamma_i}\sum_{j=2}^{i}\zeta_{ij}u_j,
\qquad
\|u_i^+\|_2\leq\frac{\sum_{j=2}^{i}|\zeta_{ij}|}{\Gamma_i}\,E_k
=\left(1-\frac{\zeta_{i1}-2n_i}{\Gamma_i}\right)E_k .
\]
Taking the maximum over $i\geq2$ and iterating over the layers proves
the claim.
\end{proof}

Under the conditions of Proposition~\ref{prop:finite_sequence}, all
coefficients are nonnegative, so $n_i^{(k)}=0$ and
$\zeta_{i1}^{(k)}/\Gamma_i^{(k)}\geq\gamma_k$, which recovers the
proposition's contraction factor.

\subsection{Proof of Theorem~\ref{thm:multihop_attraction}}
\label{app:proof_multihop_attraction}

\begin{proof}
We establish an invariant conic hull
and an exact stochastic projective
representation. We then bound
multi-hop propagation using a
probabilistic coupling argument.

\paragraph{Step 1: Positive interactions on the initial cone}

Set
\[
y_i^{(k)}=s_ix_i^{(k)},\qquad
c_i^{(k)}
=\langle y_i^{(k)},v\rangle.
\]
Initially, $c_i^{(0)}>0$. Let
\[
\mathcal C_0=
\operatorname{cone}
\{y_1^{(0)},\ldots,y_L^{(0)}\},
\qquad
c_*=(1+E_0^2)^{-1/2}.
\]

We first establish two properties of the initial cone.

By the definition of the initial projective
alignment error,
\[
c_i^{(0)}
=
\frac{1}{
\sqrt{1+\|u_i^{(0)}\|_2^2}
}
\geq c_*,
\]
where
\[
u_i^{(0)}
=
\frac{P_vy_i^{(0)}}{c_i^{(0)}}.
\]

For any unit vector $y\in\mathcal C_0$, write
\[
y=\sum_{a=1}^{L}
\alpha_a y_a^{(0)},
\qquad \alpha_a\geq0.
\]
Since every generator has unit norm,
the triangle inequality gives
\[
1=\|y\|_2
\leq\sum_a\alpha_a.
\]
Furthermore,
$\langle y_a^{(0)},v\rangle
\geq c_*$ for every $a$.
Consequently,
\[
\langle y,v\rangle
=\sum_a\alpha_a
\langle y_a^{(0)},v\rangle
\geq c_*\sum_a\alpha_a
\geq c_*>0.
\]

For any two unit vectors
$y,y'\in\mathcal C_0$, write
\[
y=\sum_a\alpha_a y_a^{(0)},
\qquad
y'=\sum_b\beta_b y_b^{(0)}
\]
with nonnegative coefficients.
The generalized interaction
condition gives
\[
\begin{aligned}
y^\top S^{(k)}y'
&=
\sum_{a,b}\alpha_a\beta_b
(y_a^{(0)})^\top
S^{(k)}y_b^{(0)}\\
&\geq
\mu_{\mathcal C,k}
\left(\sum_a\alpha_a\right)
\left(\sum_b\beta_b\right)\\
&\geq\mu_{\mathcal C,k}>0.
\end{aligned}
\]

We now prove by induction that
\[
y_i^{(k)}
\in\mathcal C_0\cap\mathbb S^{D-1}.
\]
In particular, this implies
\begin{equation}
\label{eq:proof_multihop_cone}
c_i^{(k)}\geq c_*>0,
\qquad
\|u_i^{(k)}\|_2\leq E_0,
\end{equation}
where
\[
u_i^{(k)}
=\frac{P_vy_i^{(k)}}{c_i^{(k)}}.
\]
Indeed, for a unit vector with
$c_i^{(k)}>0$,
\[
\|u_i^{(k)}\|_2^2
=
\frac{1-(c_i^{(k)})^2}
{(c_i^{(k)})^2}
\leq E_0^2.
\]

The assertion holds at $k=0$.
Suppose that it holds at layer $k$.

For $j<i$, define the
sign-adjusted coefficients
\begin{equation}
\label{eq:proof_multihop_signed_weights}
\widehat w_{ij}^{(k)}
=
(y_i^{(k)})^\top
S^{(k)}y_j^{(k)}
\Delta_j^{(k)}
\exp\left(
-a_k\sum_{r=j+1}^{i}
\Delta_r^{(k)}
\right).
\end{equation}
The identity
$w_{ij}^{(k)}
=s_is_j\widehat w_{ij}^{(k)}$
shows that the sign-adjusted
dynamics retain the same projected
residual form.

The conic-hull positivity
established above yields
\[
\widehat w_{ij}^{(k)}
\geq
\mu_{\mathcal C,k}
\Delta_{\min}
e^{-a_{\max}\Delta_{\max}(i-j)}
>0.
\]

The operator-norm and decay
bounds imply
\begin{equation}
\label{eq:proof_multihop_W}
\begin{aligned}
\sum_{j<i}\widehat w_{ij}^{(k)}
&\leq
B\Delta_{\max}
\sum_{r=1}^{i-1}
e^{-a_{\min}\Delta_{\min}r}\\
&\leq W_L.
\end{aligned}
\end{equation}
In particular, for adjacent
positions,
\begin{equation}
\label{eq:proof_multihop_adjacent}
\widehat w_{i,i-1}^{(k)}
\geq
\mu_{\mathcal C,k}
\Delta_{\min}
e^{-a_{\max}\Delta_{\max}}.
\end{equation}

\paragraph{Step 2: Conic-hull invariance and exact stochastic representation}

Let $z_i^{(k)}$ be the vector
before normalization in the
sign-adjusted update.
Expanding the tangent projection,
\begin{equation}
\label{eq:proof_multihop_positive_combination}
z_i^{(k)}
=
\eta_i^{(k)}y_i^{(k)}
+h_k\sum_{j<i}
\widehat w_{ij}^{(k)}y_j^{(k)},
\end{equation}
where
\[
\eta_i^{(k)}
=
1-h_k\sum_{j<i}
\widehat w_{ij}^{(k)}
\langle y_i^{(k)},y_j^{(k)}\rangle.
\]

Since all token vectors are
unit vectors,
$\langle y_i^{(k)},y_j^{(k)}
\rangle\leq1$.
Therefore,
\[
\eta_i^{(k)}
\geq1-h_kW_L\geq0.
\]
This argument does not require
positive ordinary inner products
between different tokens.

All coefficients in
\eqref{eq:proof_multihop_positive_combination}
are nonnegative. Moreover,
all vectors in the combination
belong to $\mathcal C_0$ and
have positive correlation with $v$.
For $i\geq2$, at least one
preceding-token coefficient is
strictly positive. For $i=1$,
$z_1^{(k)}=v$.
Hence $z_i^{(k)}$ is nonzero and
belongs to $\mathcal C_0$.

Normalization preserves the cone,
so
\[
y_i^{(k+1)}
=\frac{z_i^{(k)}}{\|z_i^{(k)}\|_2}
\in\mathcal C_0\cap\mathbb S^{D-1}.
\]
This establishes cone invariance
and preservation of the initial
correlation signs.

Define
\[
D_i^{(k)}
=\langle z_i^{(k)},v\rangle>0.
\]
The projected residual update is
orthogonal to $y_i^{(k)}$.
Thus,
\[
\begin{aligned}
\|z_i^{(k)}\|_2^2
&=1+h_k^2
\left\|
P_{y_i^{(k)}}
\sum_{j<i}
\widehat w_{ij}^{(k)}
y_j^{(k)}
\right\|_2^2\\
&\leq1+h_k^2W_L^2.
\end{aligned}
\]
Consequently,
\[
0<D_i^{(k)}
\leq\|z_i^{(k)}\|_2
\leq\sqrt{1+h_k^2W_L^2}
\leq1+h_kW_L.
\]

For $i\geq2$, define the
lower-triangular matrix
$T^{(k)}\in\mathbb R^{L\times L}$
by
\begin{equation}
\label{eq:proof_multihop_T}
T_{ij}^{(k)}
=
\begin{cases}
\displaystyle
\frac{
h_k\widehat w_{ij}^{(k)}
c_j^{(k)}
}{D_i^{(k)}},
&j<i,\\[6pt]
\displaystyle
\frac{
\eta_i^{(k)}c_i^{(k)}
}{D_i^{(k)}},
&j=i,\\[6pt]
0,&j>i.
\end{cases}
\end{equation}
Set $T_{11}^{(k)}=1$ and
$T_{1j}^{(k)}=0$ for $j>1$.

Every entry is nonnegative.
Moreover, taking the inner product of
\eqref{eq:proof_multihop_positive_combination}
with $v$ gives
\[
D_i^{(k)}
=
\eta_i^{(k)}c_i^{(k)}
+
h_k\sum_{j<i}
\widehat w_{ij}^{(k)}c_j^{(k)}.
\]
Therefore, for $i\geq2$,
\[
\sum_{j=1}^{i}T_{ij}^{(k)}=1.
\]
The first row also sums to one.
Hence $T^{(k)}$ is nonnegative,
lower triangular, and row-stochastic.

Because normalization cancels
in projective coordinates,
\begin{equation}
\label{eq:proof_multihop_projective}
u_i^{(k+1)}
=
\sum_{j=1}^{i}
T_{ij}^{(k)}u_j^{(k)},
\qquad
u_1^{(k)}=0.
\end{equation}
The convex-combination identity
also gives
$\|u_i^{(k+1)}\|_2\leq E_0$.

Using
\eqref{eq:proof_multihop_adjacent},
$c_{i-1}^{(k)}\geq c_*$,
and the bound on $D_i^{(k)}$,
we obtain
\begin{equation}
\label{eq:proof_multihop_p}
\begin{aligned}
T_{i,i-1}^{(k)}
&=
\frac{
h_k\widehat w_{i,i-1}^{(k)}
c_{i-1}^{(k)}
}{D_i^{(k)}}\\
&\geq
\frac{
h_k\mu_{\mathcal C,k}
\Delta_{\min}
e^{-a_{\max}\Delta_{\max}}c_*
}{1+h_kW_L}\\
&=p_k,
\qquad i=2,\ldots,L.
\end{aligned}
\end{equation}

Moreover, the parameter bounds and
the definition of $W_L$ imply
\[
\mu_{\mathcal C,k}\Delta_{\min}
e^{-a_{\max}\Delta_{\max}}c_*
\leq
B\Delta_{\max}
e^{-a_{\min}\Delta_{\min}}
\leq W_L.
\]
Therefore,
\[
0<p_k
\leq\frac{h_kW_L}{1+h_kW_L}
\leq\frac12,
\]
so the auxiliary Bernoulli
probabilities are well defined.

\paragraph{Step 3: Summation over causal paths}

Let
\[
\Pi^{(K)}
=T^{(K-1)}\cdots T^{(0)}.
\]
Repeated application of
\eqref{eq:proof_multihop_projective}
gives
$u^{(K)}=\Pi^{(K)}u^{(0)}$,
coordinatewise in $v^\perp$.

The product $\Pi^{(K)}$ is
lower triangular and row-stochastic.
Its first-column entry has the
causal-path expansion
\begin{equation}
\label{eq:proof_multihop_paths}
\Pi_{i1}^{(K)}
=
\sum_{i=z_0\geq z_1
\geq\cdots\geq z_K=1}
\prod_{r=0}^{K-1}
T_{z_rz_{r+1}}^{(K-1-r)}.
\end{equation}

Since $u_1^{(0)}=0$ and
$\|u_j^{(0)}\|_2\leq E_0$,
\begin{equation}
\label{eq:proof_multihop_absorption}
\begin{aligned}
\|u_i^{(K)}\|_2
&\leq
E_0\sum_{j=2}^{L}
\Pi_{ij}^{(K)}\\
&=E_0(1-\Pi_{i1}^{(K)}).
\end{aligned}
\end{equation}

For a fixed terminal position $i$, interpret
the path expansion as a nonincreasing
inhomogeneous Markov chain
$(J_r)_{r=0}^{K}$, starting from $J_0=i$.
At step $r$, the chain draws $J_{r+1}$
from row $J_r$ of $T^{(K-1-r)}$.
State $1$ is absorbing.

To construct a coupling, let
$U_0,\ldots,U_{K-1}$ be independent
$\operatorname{Uniform}(0,1)$ random variables
and define
\[
B_r=\mathbf 1\{U_r\leq p_{K-1-r}\}.
\]
Then the variables $B_r$ are independent
Bernoulli trials, and
$\sum_{r=0}^{K-1}B_r$ has the same
distribution as $Z_K$.

Whenever $J_r=j>1$, the adjacent
transition probability satisfies
\[
T_{j,j-1}^{(K-1-r)}
\geq p_{K-1-r}.
\]
We may therefore assign the interval
$[0,p_{K-1-r}]$ of $U_r$ to the transition
$j\to j-1$, while using the remaining
interval to realize the residual transition
probabilities. This construction preserves
the Markov-chain transition distribution.

Before absorption, each Bernoulli success
decreases the state by one, while all other
transitions are nonincreasing. Once state
$1$ is reached, the chain remains there.
Consequently, at least $i-1$ Bernoulli
successes guarantee absorption at state $1$
by time $K$. It follows that
\[
\begin{aligned}
\Pi_{i1}^{(K)}
&=\mathbb P(J_K=1)\\
&\geq
\mathbb P\left(
\sum_{r=0}^{K-1}B_r\geq i-1
\right)\\
&=\mathbb P(Z_K\geq i-1).
\end{aligned}
\]
Combining this with
\eqref{eq:proof_multihop_absorption}
gives
\[
\|u_i^{(K)}\|_2
\leq
E_0\mathbb P(Z_K\leq i-2).
\]
Finally,
\[
\|x_i^{(K)}-s_iv\|_2
=\|y_i^{(K)}-v\|_2
\leq\|u_i^{(K)}\|_2,
\]
proving
\eqref{eq:multihop_position_bound}.

Since $\mathbb P(Z_K\leq i-2)$
is nondecreasing in $i$,
taking the maximum over positions
also gives
\eqref{eq:multihop_global_bound}.

\paragraph{Step 4: Explicit depth and rank bounds}

The Poisson--binomial variable
$Z_K$ has mean
$\Lambda_K=\sum_{k=0}^{K-1}p_k$.
A multiplicative Chernoff bound
gives
\[
\mathbb P(Z_K\leq\Lambda_K/2)
\leq e^{-\Lambda_K/8}.
\]
If $\Lambda_K\geq2(L-1)$,
then $L-2<\Lambda_K/2$, and hence
\[
\mathbb P(Z_K\leq L-2)
\leq e^{-\Lambda_K/8},
\]
which proves
\eqref{eq:multihop_chernoff_bound}.

For constant $h_k=h$ and a
uniform lower bound
$\mu_{\mathcal C,k}
\geq\underline\mu_{\mathcal C}>0$,
we have $p_k\geq\underline p$
and therefore
\[
\Lambda_K\geq K\underline p.
\]
Consequently, the two sufficient
conditions
\[
K\underline p\geq2(L-1),
\qquad
E_0e^{-K\underline p/8}
\leq\varepsilon
\]
give
\eqref{eq:multihop_depth_bound}.

If $a_{\min}>0$, the geometric
series estimate yields
\[
W_L
\leq
B\Delta_{\max}
\sum_{r=1}^{\infty}
e^{-a_{\min}\Delta_{\min}r}
=
\frac{B\Delta_{\max}}
{e^{a_{\min}\Delta_{\min}}-1}
=:W_\infty.
\]

Suppose that the parameter bounds
are independent of $L$, that a fixed
step size $h>0$ satisfies
$hW_\infty\leq1$, and that
$\mu_{\mathcal C,k}$ is uniformly
bounded below by a positive constant
while $E_0$ is uniformly bounded above
over the sequence lengths and layers
under consideration.
Then $\underline p$ is bounded below
by a positive constant independent of $L$.
Consequently, the sufficient depth scales as
$O(L+\log(E_0/\varepsilon))$
for $0<\varepsilon<E_0$.
This proves the stated
sequence-length scaling.

For the spectral rank bound,
let $s=(s_1,\ldots,s_L)^\top$.
Since $vs^\top$ has rank one,
the Eckart--Young--Mirsky
theorem gives
\[
\begin{aligned}
\sum_{r=2}^{\min\{D,L\}}
\sigma_r^2(X^{(K)})
&\leq
\|X^{(K)}-vs^\top\|_F^2\\
&=
\sum_{i=2}^{L}
\|x_i^{(K)}-s_iv\|_2^2\\
&\leq
E_0^2
\sum_{i=2}^{L}
\mathbb P(Z_K\leq i-2)^2.
\end{aligned}
\]
This proves
\eqref{eq:multihop_rank_bound}
and completes the proof.
\end{proof}

\subsection{Proof of Proposition~\ref{prop:nonanchor_decay}}
\label{app:proof_nonanchor_decay}

\begin{proof}
Because $\Pi^{(K)}$ is nonnegative,
lower triangular, and row-stochastic,
for every $i\geq3$,
\[
\begin{aligned}
\sum_{j=2}^{i-1}\Pi_{ij}^{(K)}
&=
1-\Pi_{i1}^{(K)}-\Pi_{ii}^{(K)}\\
&\leq1-\Pi_{i1}^{(K)}.
\end{aligned}
\]
The coupling argument in the proof of
Theorem~\ref{thm:multihop_attraction}
establishes
\[
\Pi_{i1}^{(K)}
\geq\mathbb P(Z_K\geq i-1),
\]
and therefore
\[
1-\Pi_{i1}^{(K)}
\leq\mathbb P(Z_K\leq i-2).
\]
Averaging over $i=3,\ldots,L$
proves \eqref{eq:nonanchor_multihop_upper}.

Under the additional assumptions of
Proposition~\ref{prop:finite_sequence},
the same projective mixing matrices satisfy
$T_{i1}^{(k)}\geq\gamma_k$ for all
$i\geq2$, while $T_{11}^{(k)}=1$.

Define
\[
\Pi^{(0)}=I_L,\qquad
\Pi^{(m)}
=T^{(m-1)}\cdots T^{(0)}
\quad(m\geq1),
\]
and let
\[
Q_m=
\max_{i\geq2}(1-\Pi_{i1}^{(m)}).
\]
Since the first row of every
$T^{(k)}$ is $(1,0,\ldots,0)$,
we have $\Pi_{11}^{(m)}=1$.
Using $\Pi^{(m+1)}=T^{(m)}\Pi^{(m)}$,
we obtain, for every $i\geq2$,
\[
\begin{aligned}
1-\Pi_{i1}^{(m+1)}
&=
\sum_{j=2}^{i}
T_{ij}^{(m)}
(1-\Pi_{j1}^{(m)})\\
&\leq
(1-T_{i1}^{(m)})Q_m\\
&\leq(1-\gamma_m)Q_m.
\end{aligned}
\]
Since $\Pi^{(0)}=I_L$, we have
$Q_0=1$. Taking the maximum over
$i\geq2$ and iterating gives
\[
Q_K
\leq
\prod_{k=0}^{K-1}(1-\gamma_k).
\]
Consequently, for every $i\geq2$,
\[
1-\Pi_{i1}^{(K)}
\leq
\prod_{k=0}^{K-1}(1-\gamma_k).
\]

Combining the direct and multi-hop
bounds, we obtain, for every $i\geq3$,
\[
\sum_{j=2}^{i-1}\Pi_{ij}^{(K)}
\leq
\min\left\{
\mathbb P(Z_K\leq i-2),
\prod_{k=0}^{K-1}(1-\gamma_k)
\right\}.
\]
Averaging over $i=3,\ldots,L$
proves \eqref{eq:nonanchor_combined_upper}.
\end{proof}

\subsection{Proof of Proposition~\ref{prop:dtan_real}}
\label{app:proof_dtan_real}

\begin{proof}
For an active token $i>L_0$, the orthogonal
decomposition of the residual update gives
\[
\frac{z_i^{(k+1)}}{\|z_i^{(k)}\|_2}
=
\bigl(1+g_i^{(k)}\varrho_i^{(k)}\bigr)
\bar z_i^{(k)}
+
\frac{h_kg_i^{(k)}}{\|z_i^{(k)}\|_2}
P_{\bar z_i^{(k)}}y_i^{(k)}.
\]
The second term is orthogonal to
$\bar z_i^{(k)}$ and has norm
$g_i^{(k)}b_i^{(k)}$.
Thus,
\[
\frac{
\|P_{\bar z_i^{(k)}}
(z_i^{(k+1)}-z_i^{(k)})\|_2
}{
\|z_i^{(k)}\|_2
}
=
g_i^{(k)}b_i^{(k)}
\leq H_k,
\]
where the inequality follows directly
from the gate definition, including
the case $b_i^{(k)}=0$.
This proves (i).

For (ii), suppose $z_i^{(k+1)}\neq0$.
The orthogonal decomposition gives
the exact angle formula
\[
\theta_i^{(k)}
=
\operatorname{atan2}\left(
g_i^{(k)}b_i^{(k)},
1+g_i^{(k)}\varrho_i^{(k)}
\right).
\]
If
\[
1+g_i^{(k)}\varrho_i^{(k)}
\geq\delta>0,
\]
then the angle lies in $[0,\pi/2)$,
and
\[
\theta_i^{(k)}
=
\arctan\left(
\frac{g_i^{(k)}b_i^{(k)}}
{1+g_i^{(k)}\varrho_i^{(k)}}
\right)
\leq
\arctan\left(\frac{H_k}{\delta}\right).
\]

Moreover, since $0<g_i^{(k)}\leq1$,
\[
1+g_i^{(k)}\varrho_i^{(k)}
\geq
1+\min\{\varrho_i^{(k)},0\}.
\]
Indeed, this follows by considering
$\varrho_i^{(k)}\geq0$ and
$\varrho_i^{(k)}<0$ separately.
Therefore, when $\varrho_i^{(k)}>-1$,
the positive choice
\[
\delta
=
1+\min\{\varrho_i^{(k)},0\}
\]
is valid, yielding
\[
\theta_i^{(k)}
\leq
\arctan\left(
\frac{H_k}{
1+\min\{\varrho_i^{(k)},0\}
}
\right).
\]
In particular, if $\varrho_i^{(k)}\geq0$,
then
\[
\theta_i^{(k)}\leq\arctan H_k.
\]

Without a lower bound on the parallel
coefficient, the tangent-step bound
alone does not guarantee a small
rotation angle. For example, if
$b_i^{(k)}=0$ and
$1+g_i^{(k)}\varrho_i^{(k)}<0$,
the updated residual points in the
opposite direction, giving
$\theta_i^{(k)}=\pi$ despite the
zero tangent step. If both quantities
are zero, the updated residual is
the zero vector and its direction
is undefined, as excluded by the
condition $z_i^{(k+1)}\neq0$.
This completes (ii).

For (iii), we proceed by induction
on the layer index $k$.
The controlled and uncapped models
have identical initial residual streams.
Suppose their residual streams agree
at all positions $i\leq L_0$
at layer $k$.

By causality and tokenwise normalization,
the mixing-branch outputs at these
positions are identical in the
controlled and uncapped models.
Since $g_i^{(k)}=1$ for $i\leq L_0$,
the corresponding residual updates
are also identical. Therefore, the
residual streams agree on the
protected prefix at layer $k+1$.

Induction establishes equality
throughout all layers. Because the
final normalization and output head
are tokenwise, the models also
produce identical prefix logits.
These identities hold in exact
arithmetic; bitwise equality in
floating-point execution additionally
depends on using the same numerical
execution path.
This proves (iii).

For (iv), the stated condition implies $z_i^{(k+1)}\neq0$.
The argument for part~(ii) in~\ref{app:proof_context_alignment}, applied
to the unit vectors $\bar z_i^{(k)}$ and $\bar z_i^{(k+1)}$, bounds the
left-hand side of \eqref{eq:dtan_real_context} by
$[\lambda_{\max}(M)-\lambda_{\min}(M)]\sin\theta_i^{(k)}$.
Part~(ii) gives $\theta_i^{(k)}\leq\arctan(H_k/\delta)<\pi/2$, and hence
$\sin\theta_i^{(k)}\leq H_k/\sqrt{H_k^2+\delta^2}$.
This proves (iv) and completes the proof.
\end{proof}

\subsection{Proof of Theorem~\ref{thm:dtan_surrogate}}
\label{app:proof_dtan_surrogate}

\begin{proof}
For unit token representations, the coefficient envelope in the
proof of Theorem~\ref{thm:multihop_attraction} yields
$\sum_{j<i}|w_{ij}^{(k)}|\leq W_L$. Thus
$0\leq b_i^{(k)}\leq h_kW_L$, which implies
$\lambda_k\leq g_i^{(k)}\leq1$ for capped positions;
the same inequalities hold at uncapped positions because $g_i^{(k)}=1$.
The tangent increment in \eqref{eq:dtan_surrogate_update} is orthogonal
to the unit vector $x_i^{(k)}$, so its normalized rotation is exactly
$\arctan(g_i^{(k)}b_i^{(k)})$. At active positions the definition of
$g_i^{(k)}$ gives $g_i^{(k)}b_i^{(k)}\leq H_k$, proving (i).

For (ii), use the sign-adjusted representations
$\widetilde x_i^{(k)}=s_ix_i^{(k)}$, and write
\[
c_j^{(k)}=\langle\widetilde x_j^{(k)},v\rangle,
\qquad
c_*=(1+E_0^2)^{-1/2}.
\]
As shown in Step~1 of the proof of
Theorem~\ref{thm:multihop_attraction}, every unit vector
$y\in\mathcal C_0$ satisfies $\langle y,v\rangle\geq c_*$, and every
pair of unit vectors $y,y'\in\mathcal C_0$ satisfies
$y^\top S^{(k)}y'\geq\mu_{\mathcal C,k}>0$.

We prove by induction on $k$ that
$\widetilde x_i^{(k)}\in\mathcal C_0\cap\mathbb S^{D-1}$ for every $i$;
in particular, $c_i^{(k)}\geq c_*>0$, so the first-token signs are
preserved. The claim holds at $k=0$. Suppose it holds at layer $k$.
Then the sign-adjusted coefficients
$\widehat w_{ij}^{(k)}=s_is_jw_{ij}^{(k)}$ are strictly positive for
every $j<i$, because the bilinear factor is at least
$\mu_{\mathcal C,k}$ and the selective steps and decay factors are
positive. The pre-normalization vector in signed coordinates is
\[
\widetilde z_{i,g}^{(k)}
=\eta_{i,g}^{(k)}\widetilde x_i^{(k)}
 +h_kg_i^{(k)}\sum_{j<i}
 \widehat w_{ij}^{(k)}\widetilde x_j^{(k)},
\quad
\eta_{i,g}^{(k)}
=1-h_kg_i^{(k)}\sum_{j<i}
\widehat w_{ij}^{(k)}\langle
\widetilde x_i^{(k)},\widetilde x_j^{(k)}\rangle.
\]
Since $\langle\widetilde x_i^{(k)},\widetilde x_j^{(k)}\rangle\leq1$
and $h_kg_i^{(k)}W_L\leq h_kW_L\leq1$,
$\eta_{i,g}^{(k)}\geq1-h_kg_i^{(k)}W_L\geq0$.
Thus $\widetilde z_{i,g}^{(k)}$ is a nonnegative combination of vectors
in $\mathcal C_0$, and its coefficient on $\widetilde x_1^{(k)}=v$,
namely $h_kg_i^{(k)}\widehat w_{i1}^{(k)}$, is strictly positive because
$g_i^{(k)}\geq\lambda_k>0$. Since every nonzero vector of
$\mathcal C_0$ has positive inner product with $v$,
\[
D_{i,g}^{(k)}:=\langle\widetilde z_{i,g}^{(k)},v\rangle>0 .
\]
Hence $\widetilde z_{i,g}^{(k)}\neq0$, and its normalization
$\widetilde x_i^{(k+1)}$ lies in $\mathcal C_0\cap\mathbb S^{D-1}$.
This completes the induction.

Because the gated increment is orthogonal to $\widetilde x_i^{(k)}$,
\[
D_{i,g}^{(k)}\leq\|\widetilde z_{i,g}^{(k)}\|_2
=\sqrt{1+\bigl(g_i^{(k)}b_i^{(k)}\bigr)^2}
\leq\sqrt{1+h_k^2\bigl(g_i^{(k)}\bigr)^2W_L^2}
\leq1+h_kg_i^{(k)}W_L .
\]
Exactly as in the proof of Theorem~\ref{thm:multihop_attraction},
dividing the components orthogonal to $v$ by $D_{i,g}^{(k)}$ gives a
nonnegative, lower-triangular, row-stochastic transport matrix
$T_g^{(k)}$ in projective coordinates relative to $v$, with
\[
\begin{aligned}
(T_g^{(k)})_{i,i-1}
&=\frac{h_kg_i^{(k)}\widehat w_{i,i-1}^{(k)}
 c_{i-1}^{(k)}}{D_{i,g}^{(k)}}\\
&\geq\frac{h_kg_i^{(k)}\mu_{\mathcal C,k}\Delta_{\min}
 e^{-a_{\max}\Delta_{\max}}}
{(1+h_kg_i^{(k)}W_L)\sqrt{1+E_0^2}}\\
&\geq p_k^{\mathrm{tan}},
\end{aligned}
\]
where we used $\widehat w_{i,i-1}^{(k)}\geq\mu_{\mathcal C,k}
\Delta_{\min}e^{-a_{\max}\Delta_{\max}}$, $c_{i-1}^{(k)}\geq c_*$,
$g_i^{(k)}\geq\lambda_k$, and the monotonicity of
$t/(1+h_kW_Lt)$ for $t\geq0$.

For the comparison with the ungated bound, write $t_k=h_kW_L$. Then
\[
\frac{p_k^{\mathrm{tan}}}{p_k}
=\frac{\lambda_k(1+t_k)}{1+\lambda_k t_k}
\in[\lambda_k,1],
\]
since $0<\lambda_k\leq1$. Moreover,
$\mu_{\mathcal C,k}\leq B$, $\Delta_{\min}\leq\Delta_{\max}$,
$e^{-a_{\max}\Delta_{\max}}\leq e^{-a_{\min}\Delta_{\min}}$, and
$c_*\leq1$. Writing $p_k=h_k\mu_{\mathcal C,k}\Delta_{\min}
e^{-a_{\max}\Delta_{\max}}c_*/(1+t_k)$, the numerator is therefore at
most $h_kB\Delta_{\max}e^{-a_{\min}\Delta_{\min}}$, which is the first
term of the sum defining $h_kW_L$ and hence at most $t_k$. Thus
$p_k\leq t_k/(1+t_k)\leq1/2$, as stated in
Theorem~\ref{thm:multihop_attraction}.
This proves \eqref{eq:dtan_surrogate_p_comparison} and ensures that
the auxiliary Bernoulli variables are well defined.
The same Bernoulli coupling of adjacent causal transitions as in the
proof of Theorem~\ref{thm:multihop_attraction} proves
\eqref{eq:dtan_surrogate_multihop}. If $H_k\geq h_kW_L$, then
$b_i^{(k)}\leq H_k$ and all gates are one, giving the stated special case.
\end{proof}

\section{Numerical Simulation Settings for the Spherical Surrogate}
\label{app:surrogate_simulations}
\begin{table}[H]
\centering
\small
\setlength{\tabcolsep}{5pt}
\renewcommand{\arraystretch}{1.12}
\caption{Configuration of the numerical experiments for the normalized
spherical surrogate. Each certificate is evaluated only when its own
interaction-positivity and step-size conditions are satisfied. The
one-layer experiment in the last row uses its own settings.}
\label{tab:surrogate_simulation_setup}
\begin{tabular}{@{}p{0.29\linewidth}p{0.65\linewidth}@{}}
\toprule
\textbf{Component} & \textbf{Configuration} \\
\midrule
Numerical update & Equation~\eqref{eq:finite_depth_update}, evaluated in double precision (FP64). \\
Dimension and replications & $D=64$; $20$ independently generated instances per configuration. \\
First token & $v=x_1^{(0)}$ is a random unit vector. \\
Other initial tokens & $x_i^{(0)}=s_i(v+u_i)/\|v+u_i\|_2$ for $i\ge2$, with $u_i\perp v$, $\|u_i\|_2=r_i E_0$, $r_i\sim\mathrm{Unif}(0.3,1)$, and one $r_i=1$; $E_0=0.2$ and random $s_i\in\{-1,1\}$. \\
Interaction matrices & $S^{(k)}=I_D+0.1N_k$; $N_k$ is a nonsymmetric Gaussian matrix, independently redrawn per layer and rescaled to $\|N_k\|_2=1$. These full-rank matrices are specified directly and correspond to a state dimension of at least $D$. \\
Selective step sizes & $\alpha^{(k)}$ drawn from a Gaussian distribution and rescaled to $\|\alpha^{(k)}\|_2=0.5$; $\Delta_i^{(k)}=\operatorname{softplus}((\alpha^{(k)})^\top x_i^{(k)})$. \\
State decay & Two settings: $a_k=0$ and $a_k=0.5$ at every layer. \\
\addlinespace[2pt]
Attraction-bound comparison & $L=32$; $h_k=h=\min\{1/W,1/(6W_L)\}$; maximum depth $K_{\max}=20{,}000$; stop upon $E_K<10^{-8}E_0$ or at the depth limit. \\
Sequence-length study & $L\in\{16,32,64,128\}$; target distance $\varepsilon=10^{-3}E_0$; maximum depth $20{,}000$. For $a_k=0$, $h=1/W$; for $a_k=0.5$, a fixed $h$ satisfying $hW_\infty\le1$. \\
Transport from other tokens & $L=32$, $a_k=0.5$; $h=\min\{1/W,1/W_L\}$; compute the product of the projective transition matrices. \\
Error and depth metrics & $E_K$ is the maximum projective alignment error; $D_K=\max_{i\ge2}\|x_i^{(K)}-s_iv\|_2$. Observed depth-to-target is the first $K$ with $D_K\le\varepsilon$; runs not reaching the target by $K_{\max}$ are censored. \\
Reported summaries & Median across instances and 10th--90th percentile band; inapplicable certificates are marked not applicable. \\
\addlinespace[2pt]
One-layer context alignment & $5{,}000$ sequences of $L=32$ independent, uniformly distributed unit vectors with $D=64$; only token 32 is updated, with its context fixed. $S=I_{64}$ or the projection onto the first 16 coordinates; $\|\alpha\|_2=0.5$, $a=0.1$; $h=(\sum_{j<32}\kappa_{32,j})^{-1}$, or $h\langle x_{32},f_{32}\rangle\in\{1,3\}$ for the step-size check; tolerance $10^{-12}$; random seed $20261230$. Decreases between successive gates at $h\langle x_{32},f_{32}\rangle=1$ and $3$: $0$ and $9{,}880$ of $20{,}000$ comparisons for $S=I_{64}$; $0$ and $25$ of $19{,}828$ for the projection, using the $4{,}957$ sequences with $\langle x_{32},f_{32}\rangle>0$. \\
\bottomrule
\end{tabular}
\end{table}

\FloatBarrier

\section*{Declaration of generative AI and AI-assisted technologies in the manuscript preparation process}

During the preparation of this work, the authors used ChatGPT (OpenAI) and
Claude (Anthropic) to assist with editing and revising the manuscript,
drafting and formatting pseudocode, exploring, checking, and verifying mathematical derivations,
and drafting experimental protocols, based on analyses, designs, and
decisions made by the authors. After using these tools, the authors
reviewed and edited the content as needed and take full responsibility
for the content of this manuscript.

\printbibliography

\end{document}

%% file: D_tan_overview_figure.tex
\definecolor{bluebg}{HTML}{ECF5FF}%
\definecolor{bluehdr}{HTML}{A9D5FF}%
\definecolor{blueedge}{HTML}{337EC4}%
\definecolor{purplebg}{HTML}{F1EEFF}%
\definecolor{purpleedge}{HTML}{8177C4}%
\definecolor{orangebg}{HTML}{FFF1E3}%
\definecolor{orangeedge}{HTML}{EA8A35}%
\definecolor{greenbg}{HTML}{F1F8E8}%
\definecolor{greenedge}{HTML}{67A43D}%
\definecolor{graybg}{HTML}{F7F8FB}%
\definecolor{grayedge}{HTML}{828B9A}%
\begin{tikzpicture}[x=1cm,y=1cm,>=Stealth,
  every node/.style={font=\sffamily\fontsize{9.0}{10.5}\selectfont},
  flow/.style={-Stealth,black!75,line width=.9pt},
  sig/.style={-Stealth,blueedge!80,densely dashed,line width=.75pt},
  panel/.style={draw=blueedge,fill=bluebg,rounded corners=7pt,line width=.95pt},
  card/.style={rounded corners=5pt,line width=.9pt},
  head/.style={font=\sffamily\bfseries\fontsize{10.2}{11.8}\selectfont},
  mathbox/.style={font=\fontsize{10.5}{12.3}\selectfont},
  mini/.style={font=\sffamily\fontsize{9.0}{10.2}\selectfont},
  mm/.style={font=\fontsize{9.4}{11.2}\selectfont}]

\draw[card,draw=grayedge,fill=graybg] (.12,3.13) rectangle (3.32,11.38);
\draw[panel] (3.52,3.13) rectangle (17.88,11.38);
\fill[grayedge!20,rounded corners=5pt] (.14,10.70) rectangle (3.30,11.36);
\fill[bluehdr!72,rounded corners=5pt] (3.54,10.70) rectangle (17.86,11.36);
\node[font=\sffamily\bfseries\fontsize{9}{11}\selectfont] at (1.72,11.02) {Standard Mamba};
\node[head] at (10.70,11.02) {D-tan-controlled Mamba layer (inference time)};

\node[mathbox] at (1.61,9.95) {$z_i^{(k)}$};
\draw[flow] (1.61,9.70)--(1.61,9.18);
\node[draw=purpleedge,fill=purplebg,rounded corners=4pt,minimum width=2.27cm,minimum height=.62cm] (normbase) at (1.61,8.83) {RMSNorm};
\draw[flow] (1.61,8.51)--(1.61,7.95);
\node[draw=blueedge,fill=bluebg,rounded corners=5pt,align=center,minimum width=2.40cm,minimum height=1.12cm] (mixbase) at (1.61,7.32) {Mamba mixing\\branch};
\draw[flow] (1.61,6.76)--(1.61,6.16);
\node[draw=black!70,circle,minimum size=.49cm,inner sep=0pt,font=\bfseries\fontsize{12}{14}\selectfont,fill=white] (addbase) at (1.61,5.85) {$+$};
\draw[flow] (1.61,5.60)--(1.61,4.95);
\node[mathbox] at (1.61,4.69) {$z_i^{(k+1)}$};
\draw[flow] (1.61,9.65)--(.27,9.65)--(.27,5.85)--(1.36,5.85);
\node[mini,align=center,text=black!65] at (1.61,3.74) {Original branch and\\residual addition};

\node[mathbox] (z) at (4.35,9.83) {$z_i^{(k)}$};
\node[draw=purpleedge,fill=purplebg,rounded corners=4pt,minimum width=1.45cm,minimum height=.60cm] (norm) at (6.05,9.83) {RMSNorm};
\node[draw=blueedge,fill=bluebg,rounded corners=5pt,align=center,minimum width=2.42cm,minimum height=.77cm] (mix) at (8.53,9.83) {Mamba mixing\\branch};
\node[mm] at (10.25,10.13) {$y_i^{(k)}$};
\node[draw=orangeedge,fill=orangebg,rounded corners=4pt,minimum height=.61cm,minimum width=2.26cm,mathbox] (scale) at (11.97,9.83) {$h_k g_i^{(k)}y_i^{(k)}$};
\node[draw=black!70,circle,minimum size=.52cm,inner sep=0pt,font=\bfseries\fontsize{12}{14}\selectfont,fill=white] (add) at (14.86,9.83) {$+$};
\draw[flow] (4.76,9.83)--(norm.west);
\draw[flow] (norm.east)--(mix.west);
\draw[flow] (mix.east)--(scale.west);
\draw[flow] (scale.east)--(add.west);
\draw[flow] (add.east)--(16.25,9.83);
\node[mathbox] at (16.96,9.83) {$z_i^{(k+1)}$};
\draw[flow] (4.35,10.03)--(4.35,10.37)--(14.86,10.37)--(14.86,10.11);
\draw[panel,fill=bluehdr!13] (3.83,3.43) rectangle (17.57,8.96);
\fill[bluehdr!73,rounded corners=3pt] (3.86,8.40) rectangle (17.54,8.92);
\node[head] at (10.7,8.67) {Delayed tangent-step controller};

\draw[card,draw=purpleedge,fill=purplebg] (4.06,5.52) rectangle (9.22,8.17);
\fill[purpleedge!17,rounded corners=3pt] (4.07,7.71) rectangle (9.21,8.15);
\node[head] at (6.64,7.93) {Residual geometry};
\node[mm] at (6.65,7.28) {$\bar z_i^{(k)}=z_i^{(k)}/\|z_i^{(k)}\|_2$};
\node[font=\fontsize{9}{11}\selectfont] at (6.65,6.49) {$\displaystyle b_i^{(k)}=\frac{h_k}{\|z_i^{(k)}\|_2}\,\|P_{\bar z_i^{(k)}}y_i^{(k)}\|_2$};
\node[mini,text=black!65] at (6.65,5.85) {Inputs: $z_i^{(k)}$ and ungated $y_i^{(k)}$};
\draw[sig] (4.35,9.52)--(4.35,8.18);
\draw[sig] (10.08,9.79)--(10.08,9.27)--(8.88,9.27)--(8.88,8.18);
\node[mini,text=blueedge,inner sep=1pt] at (4.72,9.20) {$z_i^{(k)}$};
\node[mini,text=blueedge,inner sep=1pt] at (8.52,9.20) {$y_i^{(k)}$};

\draw[card,draw=orangeedge,fill=orangebg] (9.73,5.52) rectangle (17.30,8.17);
\fill[orangeedge!19,rounded corners=3pt] (9.74,7.71) rectangle (17.29,8.15);
\node[head] at (13.52,7.93) {D-tan gate};
\node[font=\fontsize{9.2}{10.6}\selectfont] at (13.55,6.85) {$\displaystyle g_i^{(k)}=\begin{cases}
 1,&i\le L_0,\\[-1pt]
 \min\!\left\{1,\dfrac{H_k}{b_i^{(k)}}\right\},&i>L_0,\ b_i^{(k)}>0,\\[-1pt]
 1,&i>L_0,\ b_i^{(k)}=0.
\end{cases}$};
\node[mini,text=black!65] at (13.52,5.73) {Scales the \emph{entire} branch output; scan unchanged};
\draw[flow] (9.24,6.79)--(9.69,6.79);
\draw[flow] (15.95,8.17)--(15.95,9.20)--(11.97,9.20)--(11.97,9.51);

\draw[card,draw=blueedge,fill=bluebg] (4.10,3.49) rectangle (10.43,5.28);
\node[head] at (7.26,5.05) {Offline threshold calibration};
\node[mm] at (7.26,4.55) {$H_k=Q_q\bigl(\{b_{n,i}^{(k)}:(n,i)\in\mathcal I_{\mathrm{cal}}\}\bigr)$};
\node[mini,align=center,text=black!70] at (7.26,3.90) {Calibrated once per checkpoint; gates off\\Windows: $L_{\mathrm{cal}}\le L_0$};
\draw[card,draw=greenedge,fill=greenbg] (10.69,3.49) rectangle (17.30,5.28);
\node[head] at (14.00,5.05) {Delayed activation};
\node[mm] at (14.00,4.52) {$i\le L_0:\ g_i^{(k)}=1\qquad i>L_0:\ \text{adaptive}$};
\node[mini,align=center,text=black!70] at (14.00,3.92) {Causal prefix unchanged (in exact arithmetic)};
\draw[sig,-{Stealth[length=4pt]}] (9.95,5.28)--(11.68,5.51);
\draw[flow,-{Stealth[length=4pt]}] (14.10,5.28)--(14.10,5.51);

\draw[card,draw=blueedge,fill=bluebg] (.12,-.37) rectangle (12.98,2.91);
\fill[bluehdr!72,rounded corners=4pt] (.14,2.39) rectangle (12.96,2.89);
\node[head] at (6.53,2.65) {Surrogate analysis --- motivation (normalized spherical model)};
\draw[card,draw=orangeedge,fill=orangebg] (13.17,-.37) rectangle (17.88,2.91);
\fill[orangeedge!22,rounded corners=4pt] (13.19,2.39) rectangle (17.86,2.89);
\node[head] at (15.52,2.65) {Exact D-tan properties};

\draw[card,draw=blueedge!45,fill=white] (.32,-.15) rectangle (4.28,2.19);
\draw[card,draw=greenedge!75,fill=white] (4.46,-.15) rectangle (8.42,2.19);
\draw[card,draw=purpleedge!70,fill=white] (8.61,-.15) rectangle (12.77,2.19);
\node[head] at (2.30,1.95) {Theorem~\ref{thm:context_alignment}};
\node[mini,align=center] at (2.30,1.37) {Context alignment and\\tangent-step gating};
\node[mini,align=center,text=black!68] at (2.30,.40) {One-layer alignment with\\a fixed context; smaller\\gates limit the rise};
\node[head] at (6.44,1.95) {Theorem~\ref{thm:multihop_attraction}};
\node[mini,align=center] at (6.44,1.37) {Multi-hop first-token\\attraction};
\node[mini,align=center,text=black!68] at (6.44,.40) {Conditional attraction\\bounds via multi-hop\\causal paths};
\node[head] at (10.69,1.95) {Theorem~\ref{thm:dtan_surrogate}};
\node[mini,align=center] at (10.69,1.37) {Tangent-step capping in\\spherical surrogate};
\node[mini,align=center,text=black!68] at (10.69,.40) {Bounds rotation and\\retains a conditional\\multi-hop attraction bound};

\draw[card,draw=orangeedge!70,fill=white] (13.38,-.15) rectangle (17.68,2.19);
\node[head] at (15.53,1.95) {Proposition~\ref{prop:dtan_real}};
\node[mini,align=center] at (15.53,1.37) {Geometric control and\\prefix preservation};
\node[mini,align=center,text=black!68] at (15.53,.43) {Tangent-step cap; exact\\causal-prefix preservation};
\end{tikzpicture}%